\documentclass[10pt,twocolumn,letterpaper]{article}

\usepackage[pagenumbers]{cvpr} %

\usepackage{comment}

\usepackage{booktabs}
\usepackage{tabularx}
\usepackage{booktabs}    %
\usepackage{multirow}    %
\usepackage{colortbl}    %
\usepackage{xcolor}      %
\usepackage{graphicx}    %
\usepackage{pifont}      %
\usepackage{fontawesome5} %

\definecolor{darkred}{RGB}{139,0,0}
\definecolor{checkgreen}{RGB}{0,140,0}

\definecolor{tagblue}{HTML}{3D6FB6}
\definecolor{ansgreen}{HTML}{50A05A}
\definecolor{unansamber}{HTML}{D68C3C}

\usepackage{tcolorbox}   %
\tcbuselibrary{breakable, skins}
\newtcolorbox{promptbox}[1][]{
  breakable,
  enhanced,
  colback=gray!8,
  colframe=gray!40,
  fonttitle=\bfseries\small,
  title=#1,
  left=6pt, right=6pt, top=4pt, bottom=4pt,
  arc=3pt,
}

\makeatletter\def\plxSans@scale{0.88}\makeatother
\newcommand{\promptfont}{\fontfamily{plxSans-TLF}\selectfont}
\definecolor{promptblue}{HTML}{2F6690}
\newtcolorbox{tabprompt}[1]{enhanced, unbreakable, colback=promptblue!5, colframe=promptblue!60,
  boxrule=0.6pt, arc=4pt,
  attach boxed title to top left={xshift=8pt, yshift=-\tcboxedtitleheight/2},
  boxed title style={colback=promptblue, colframe=promptblue, arc=5pt, boxrule=0pt,
    left=4pt, right=4pt, top=0.5pt, bottom=0.5pt},
  fonttitle=\promptfont\bfseries\scriptsize\color{white}, title=#1,
  before skip=12pt, after skip=8pt, left=7pt, right=7pt, top=7pt, bottom=5pt,
  fontupper=\promptfont\small, before upper=\raggedright}

\newcommand{\ourbench}{EgoIDK\xspace}
\newcommand{\ans}{\mathcal{A}}
\newcommand{\unans}{\mathcal{U}}
\newcommand{\AbstU}{\ensuremath{\mathrm{Abst@U}}\xspace}
\newcommand{\AbstA}{\ensuremath{\mathrm{Abst@A}}\xspace}
\newcommand{\AccA}{\ensuremath{\mathrm{Acc@A}}\xspace}
\newcommand{\CovA}{\ensuremath{\mathrm{Cov@A}}\xspace}
\newcommand{\HM}{\ensuremath{\mathrm{HM}}\xspace}

\newcommand{\inlineicon}[1]{\raisebox{0.05ex}{\scalebox{0.95}{#1}}}

\newcommand{\egotag}[1]{\texttt{\##1}}
\newcommand{\narr}[1]{{``#1''}} %
\newcommand{\yes}{\textcolor{checkgreen}{$\checkmark$}}
\newcommand{\no}{\textcolor{darkred}{$\times$}}

\newcommand{\supp}[2][]{Supp.~\ref{#2}}

\renewcommand{\paragraph}[1]{\vspace{.2em}\noindent\textbf{#1}}

\renewcommand{\supp}[2][]{Supp.~\if\relax\detokenize{#1}\relax\ref{#2}\else\ref{#1}\fi}

\definecolor{cvprblue}{rgb}{0.21,0.49,0.74}
\usepackage[pagebackref,breaklinks,colorlinks,allcolors=cvprblue]{hyperref}

\title{\ourbench: Benchmarking Abstention under Missing Visual Evidence\\ in Egocentric Videos}

\author{
Davide Berasi\textsuperscript{$1$} \quad Luca Zanella\textsuperscript{$1$} \quad Yongqin Xian\textsuperscript{$2$} \\ Alessio Tonioni\textsuperscript{$2$} \quad Elisa Ricci\textsuperscript{1,3}\quad Massimiliano Mancini\textsuperscript{$1$}\\[0.4em]
\normalsize
$^1$University of Trento \quad $^2$Google \quad $^3$Fondazione Bruno Kessler\\[0.6em]
\small\href{https://berasidavide.github.io/EgoIDK}{\faGlobe~Project page} \qquad
\href{https://github.com/BerasiDavide/EgoIDK}{\faGithub~Code} \qquad
\href{https://huggingface.co/datasets/daviBera/EgoIDK}{\faDatabase~Dataset}
}

\begin{document}
\twocolumn[{%
\renewcommand\twocolumn[1][]{#1}%
\maketitle
\begin{center}
  \centering
  \vspace{-14pt}
  \includegraphics[width=\textwidth]{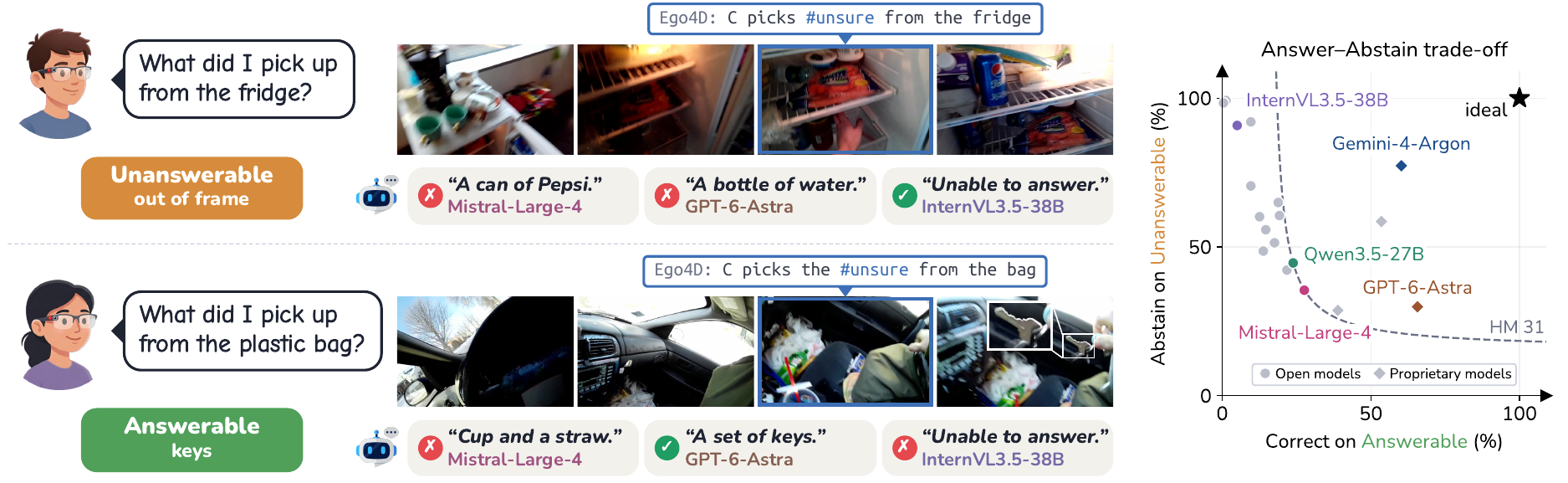}
  \captionof{figure}{\textbf{Abstention under missing visual evidence.}
  \ourbench uses moments that Ego4D narrators tagged \textcolor{tagblue}{\egotag{unsure}} to build questions that are \textcolor{unansamber}{unanswerable} due to missing evidence (\emph{top}) or \textcolor{ansgreen}{answerable} upon closer inspection (\emph{bottom}).
  Models fail both ways: they make up an answer when the evidence is missing, or abstain when it is there, with a large performance gap between open and proprietary models.
}
  \label{fig:teaser}
\end{center}
\vspace{1em}
}]
\addtocontents{toc}{\protect\setcounter{tocdepth}{-1}}
\begin{abstract}
Video question answering typically assumes that every question can be answered. 
However, egocentric videos often violate this assumption: wearable cameras leave relevant details out of frame, occluded, or blurred, so a reliable assistant must abstain rather than guess.
Yet existing benchmarks ignore such naturally unanswerable cases, and instead construct unanswerability through false premises or synthetic manipulations.
We identify an overlooked source of naturally missing evidence in the \egotag{unsure} tags that Ego4D narrators used to mark visual details they could not identify.
Using this signal, we introduce \textbf{\ourbench}, a benchmark of 490 videos with human-verified questions about real events, balanced between answerable and unanswerable cases, and annotated with reasons for unanswerability.
Across 18 multimodal models, the best open model abstains on fewer than half of unanswerable questions, and even the strongest proprietary model answers nearly one in four.
In contrast, models easily reject false premises, highlighting how existing benchmarks overestimate abstention.
Neither model scale, reasoning, nor larger input budget closes the gap, leaving abstention under missing visual evidence an open challenge.
The benchmark and code are public.
\end{abstract}
\vspace{-12pt}

\section{Introduction}
\label{sec:intro}

Egocentric assistants help users in their daily activities by perceiving the world from a first-person perspective~\cite{grauman2022ego4d,plizzari2024outlook,yang2025egolife}. %
As the user moves and acts, the egocentric stream exhibits distinctive challenges, such as frequent viewpoint changes, motion blur, hand-object occlusions, and items entering and leaving the field of view~\cite{tang2023egotracks,plizzari2025spatial}. As a result, the camera may not capture details needed to answer questions about the user's activity or surroundings.
In such cases, a reliable assistant must recognize the lack of visual evidence and abstain rather than give an unsupported answer.

\begin{figure}[t]
  \centering
  \includegraphics[width=\linewidth]{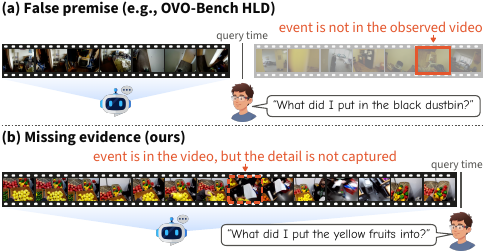}
\caption{\textbf{False premise vs.\ Missing evidence unanswerability.}
  \textbf{(a)} Example of constructed false premise~\cite{niu2025ovo}, targeting an event or object that is not in the video. %
  \textbf{(b)} In \ourbench, questions are consistent with the seen video, but the key detail is not captured.}
  \label{fig:hld_vs_ours}
\end{figure}

Existing video question answering (videoQA) benchmarks 
typically induce unanswerability by artificial manipulations, such as {false premises}~\cite{ray2016question,mahendru2017premise}, where the question presupposes an event or object the video does not contain~\cite{yoon2025can,niu2025ovo} (\cref{fig:hld_vs_ours}a), under-sampling frames~\cite{yu2026virtuebench}, or synthetic occluders~\cite{pramono2026trapsbench}.
In practice, however, unanswerability arises naturally: a question consistent with the video can target a detail that the camera did not capture, \eg, an item taken out of view (\cref{fig:teaser,fig:hld_vs_ours}b).
The model must notice that the question is not wrong per se, but rather its own visual evidence is incomplete.
Such cases are hard to manufacture, thus no benchmark studies them.

To address this gap, we introduce \textbf{\ourbench} (\cref{fig:teaser}), the first benchmark testing whether models say \emph{I Don't Know} when visual evidence is naturally missing in egocentric videos (\cref{tab:bench_comparison}).
Our key insight is that Ego4D~\cite{grauman2022ego4d} narrators already marked such moments with \egotag{unsure} tags, \eg \narr{\texttt{C} picks \egotag{unsure} from the fridge}.
We retrieve these narrations, filter out cases where the uncertainty is not visual, and turn the uncertain details into natural first-person questions. 
Human annotators then label each video-question pair as unanswerable or identify the answer when the video supports one.
The resulting benchmark contains 490 videos with associated questions, roughly balanced between answerable and unanswerable, all grounded in real egocentric events. 
Annotators also label each unanswerable question with a taxonomy of how a wearable camera misses evidence: the detail stays \emph{out of frame}, is \emph{occluded}, has \emph{low visibility}, or is visible but \emph{unidentifiable} (\cref{fig:taxonomy}).

We evaluate 18 multimodal models on \ourbench and find that they are far from the ideal of
abstaining on every unanswerable question while answering every answerable one correctly
(\cref{fig:teaser}, right).
The best open model, Qwen3.5-27B~\cite{qwen3.5}, abstains on only $45\%$ of unanswerable questions and answers just $24\%$ of answerable ones correctly.
GPT-6-Astra~\cite{openai2026gpt6astra} has higher answer accuracy ($66\%$), but abstains on only $30\%$ of unanswerable questions. %
Gemini-4-Argon~\cite{google2026gemini4argon} performs better, but still fails to recognize missing evidence. %
Further analyses reveal that models rarely identify why evidence is missing, and that abstention does not consistently improve with model scale, reasoning, or by adding frames or resolution beyond an adequate visual budget.
Finally, models are consistently better at rejecting false premises, so evaluations based on those~\cite{yoon2025can,niu2025ovo} overestimate models' ability to abstain.
These results show that missing visual evidence remains an open problem, %
and \ourbench is a challenging testbed to make progress on it.
 
\paragraph{Contributions.} To summarize:
    (i) We introduce \ourbench, the first egocentric videoQA benchmark for abstention under naturally missing visual evidence, built from overlooked \egotag{unsure} tags in Ego4D, with humans verifying every sample and annotating unanswerability reasons. %
    (ii) We evaluate 18 models with metrics that trivial policies cannot game and a controlled test of whether models can explain missing evidence, and find they struggle both to recognize and to explain it.
    (iii) We show that the same models readily refuse false premises, so benchmarks built on them overestimate abstention, and standard levers fail to close the gap. %

\section{Related Work}\label{sec:related work}

\paragraph{Egocentric VideoQA.}
Large-scale egocentric datasets such as Ego4D~\cite{grauman2022ego4d} and Ego-Exo4D~\cite{grauman2024egoexo4d} have enabled a growing family of benchmarks for first-person video question answering.
Early efforts leverage Ego4D annotations to construct episodic-memory questions~\cite{barmann2022qaego4d,di2024grounded}, while more recent benchmarks evaluate multimodal models on long-form understanding~\cite{mangalam2023egoschema}, temporal reasoning~\cite{plizzari2025egotempo}, planning~\cite{chen2023egoplan,qiu2025egoplanbench2}, first-person reasoning~\cite{lei2026egosat}, behavior forecasting~\cite{li2025egotom}, and long-term assistance~\cite{yang2025egolife}. 
These benchmarks assume that videos contain the evidence needed to answer, overlooking core challenges of egocentric perception. %
\ourbench targets exactly these cases, leveraging the previously unexplored \egotag{unsure} tags in Ego4D narrations to find them.

\paragraph{Answerability and Abstention.}
Language and multimodal models often give confident answers even when the input does not support them~\cite{kalai2025hallucinate}. 
Selective prediction treats abstention as a trade-off between coverage and accuracy, allowing models to answer only when %
confident~\cite{geifman2017selective,whitehead2022reliable}. Answerability benchmarks, including \ourbench, instead ask whether the request can be answered at all.
Unanswerable questions are well studied in text QA~\cite{rajpurkar2018squad2,kirichenko2026abstentionbench,wen2025know} and image QA~\cite{gurari2018vizwiz,guo2024unk}. 
Existing approaches typically introduce irrelevant content or false premises~\cite{ray2016question,mahendru2017premise}, perturb images or questions~\cite{guo2024unk,miyai2025unsolvable}, or have models or humans generate unanswerable questions~\cite{tubench2024,zhu2026mohobench}.
A notable exception is VizWiz~\cite{gurari2018vizwiz}, where about 28\% of questions on photos taken by blind users are unanswerable due to blur, poor framing, or obstruction~\cite{chiu2020quality}, capturing naturally missing evidence.
{WearVQA~\cite{chang2025wearvqa} stages similar issues in smart-glasses images but keeps every question answerable.}
\ourbench brings naturally missing visual evidence to egocentric video, where it stems from the limitations of a head-mounted camera.

\begin{table}[t]
  \centering
  \caption{\textbf{\ourbench vs.\ prior abstention benchmarks in video QA.}
    \protect\faGlasses: first-person human footage.
    \protect\faEyeSlash: unanswerable because visual evidence is missing.
    \protect\faSeedling: naturally occurring, \ie, no element (video, question, answer options) is perturbed or constructed to induce unanswerability.
    \protect\faCommentDots: annotates the cause of unanswerability.}
  \label{tab:bench_comparison}
  \small
  \setlength{\tabcolsep}{1.5pt}
  \begin{tabular*}{\linewidth}{@{\extracolsep{\fill}}l l c c c c@{}}
  \toprule
  \textbf{Benchmark} & \textbf{Why unanswerable} & \faGlasses & \faEyeSlash & \faSeedling & \faCommentDots \\
  \midrule
  UVQA~\cite{yoon2025can}                & Perturbed question      & \no  & \no  & \no  & \yes \\
  YTCommentQA~\cite{yang2024ytcommentqa} & Outside video scope     & \no  & \no  & \yes & \no \\
  AbstainEQA~\cite{wu2026robots}         & Authored (5 types)      & \no  & Mix  & \no  & \yes \\
  VirtueBench~\cite{yu2026virtuebench}   & Key frame not sampled   & \no  & \yes & \no  & \no \\
  TRAPSBench~\cite{pramono2026trapsbench}& Occluder / early cut    & \no  & \yes & \no  & \yes \\
  Wang~\etal~\cite{wang2026absentanswer} & MCQ answer removed      & Mix  & \no  & \no  & \no \\
  OVO-HLD~\cite{niu2025ovo}              & Asked before the event  & Mix  & \no  & \no  & \no \\
  \midrule
  \textbf{\ourbench (ours)}              & Evidence not captured   & \yes & \yes & \yes & \yes \\
  \bottomrule
  \end{tabular*}
\end{table}
\paragraph{Unanswerable Questions in VideoQA.}
\Cref{tab:bench_comparison} compares prior videoQA abstention benchmarks along four axes.
Most do not involve missing visual evidence (\inlineicon{\faEyeSlash}).
UVQA~\cite{yoon2025can} perturbs objects, attributes, and relations in video descriptions, while the HLD task of OVO-Bench~\cite{niu2025ovo} asks about events before they happen, as in video hallucination tests~\cite{wang2024videohallucer,li2025vidhalluc}.
Others remove the correct multiple-choice option~\cite{wang2026absentanswer} or have annotators write unanswerable queries over 3D indoor scans~\cite{wu2026robots}.
Benchmarks that do target missing evidence induce it artificially (\inlineicon{\faSeedling}): TRAPSBench~\cite{pramono2026trapsbench} inserts an occluder or an early cut in synthetic physics videos, and VirtueBench~\cite{yu2026virtuebench} lowers the sampling rate to skip key frames.
Only YTCommentQA~\cite{yang2024ytcommentqa} has naturally occurring unanswerability, with questions from YouTube comments falling outside the video's scope.
No prior benchmark is fully egocentric (\inlineicon{\faGlasses}), and only three annotate the cause of unanswerability (\inlineicon{\faCommentDots}).
\ourbench has all four properties: it contains questions on egocentric videos that are unanswerable because the camera naturally missed the evidence, with annotated reasons.

\section{\ourbench}\label{sec:benchmark}

\begin{figure*}[t]
  \centering
  \includegraphics[width=\textwidth]{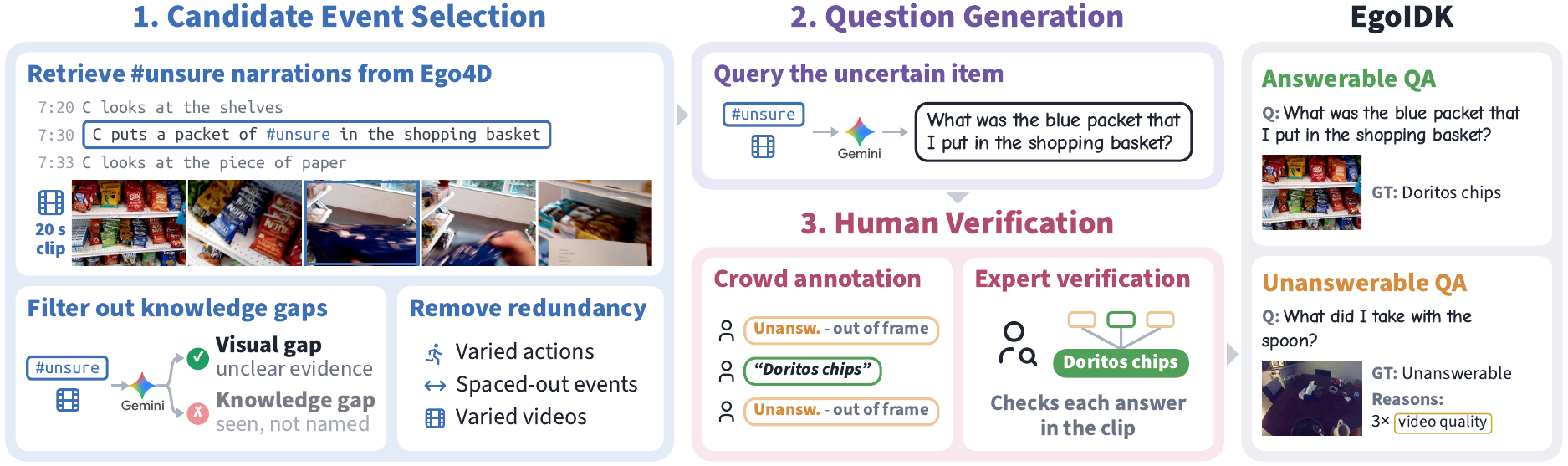}%
  \caption{\textbf{Construction of \ourbench.}
  (1)~We retrieve Ego4D narrations where an \egotag{unsure} tag replaces a specific item, keep visual rather than knowledge gaps, and reduce redundancy.
  (2)~Gemini turns each into a first-person question.
  (3)~Three crowd annotators answer each question or mark it unanswerable with a reason, and an expert settles disagreements.
  (Right): an answerable and an unanswerable sample.}
  \label{fig:pipeline}
\end{figure*}

We build \ourbench on Ego4D~\cite{grauman2022ego4d}, a large-scale collection of egocentric videos covering different environments and activities. %
Each video is annotated with dense timestamped narrations such as \narr{\texttt{C} washes the plate in the sink}, where \texttt{C} is the camera-wearer.
Our key insight is that Ego4D narrators were instructed to use \egotag{unsure} tags to express uncertainty, which we use to find moments in the videos where relevant visual evidence is missing.

\subsection{Construction Pipeline}\label{sec:benchmark construction}

Our pipeline has three steps (\cref{fig:pipeline}): candidate event selection, question generation, and human verification.
We use a strong proprietary model (Gemini-3.5-Flash~\cite{google2026gemini35flash}) in the automated steps, followed by human verification.

\paragraph{Step 1: Candidate Event Selection.}
We first use heuristic rules (\supp[sec:suppl_candidates]{sec:suppl_construction}) to identify narrations where an \egotag{unsure} replaces a specific semantic element (\eg, an object in \narr{\texttt{C} picks up the \egotag{unsure}}), enabling targeted questions. 
We find one such narration every 100 seconds of video. %
Each candidate is paired with the 20-second clip centered on its timestamp: short clips show the event while isolating abstention from the challenges of long-video understanding.

Narrator uncertainty may be due to a \emph{knowledge gap} (\eg, an unfamiliar cooking ingredient), or to a \emph{visual gap} (\eg, an ingredient that is hard to see). %
We target only visual gaps, %
so we instruct Gemini to classify the source of uncertainty in each narration using the clip and surrounding narrations, and discard knowledge gaps. 
This step serves \textit{only} to filter candidate events: answerability is later verified by human annotators.
Finally, quality and diversity filters 
keep at most 10 events per video, with at most three sharing the same action verb, and at least 10 seconds between them.

\paragraph{Step 2: Question Generation.}
For each candidate, we instruct Gemini to write a natural language question about the uncertain element, given the video clip and surrounding narrations. Questions are phrased as if asked by the camera wearer about a past action. The video also allows the model to incorporate coarse visual properties of the target, such as color or shape. For example, \narr{\texttt{C} puts a packet of \egotag{unsure} in the shopping basket} becomes ``What was the blue packet that I put in the shopping basket?'' (\cref{fig:pipeline}).

\paragraph{Step 3: Human Verification.}
Targeting elements that narrators could not identify does not guarantee unanswerability: narrators may miss details that are hard to see, and automated filters are imperfect.
We therefore verify the answerability on a subset of 500 samples with human annotators.

Three annotators recruited via Prolific~\cite{prolific} independently label each sample as either answerable, with a short free-text answer, or unanswerable, with a reason (\cref{sec:benchmark missing info}).
The annotation interface supports pausing, rewinding, and frame-by-frame navigation, and clips are shown without audio, so that answerability depends only on visual evidence.
Since verifying an answer is easier than finding it, an additional expert verifier (an author or trained volunteer) checks every proposed answer against the clip in all non-unanimous cases, and re-inspects every unanimous unanswerable one.
This step is essential because annotators can miss brief or small details: a majority vote would mislabel $23\%$ of the questions, mostly by marking answerable ones as unanswerable ($89$ of $111$ errors). %
After verification, $10$ ill-posed questions are discarded (\eg, not asked from the camera wearer's perspective), resulting in a final benchmark of $490$ questions: $239$ answerable and $251$ unanswerable. Additional details are in \supp{sec:suppl_construction}.

\subsection{Sources of Missing Visual Evidence}
\label{sec:benchmark missing info}
Annotators select the source of unanswerability from a taxonomy of four common sources of missing visual evidence in egocentric video, developed through a preliminary analysis of a subset of questions: out of frame, occluded, low visibility, and unidentifiable (\cref{fig:taxonomy}).
They can also select \emph{false premise} if the queried event does not happen in the clip or, if no option applies, write a free-text reason, which we reassign to an existing category or to a new \emph{underdetermined referent} category.
False premise and underdetermined referent, which are not caused by missing visual evidence, are rare, accounting for $5\%$ of the reasons in the final benchmark.
Each unanswerable question can be annotated by multiple annotators; we keep all their reason labels, since several can apply to the same question,  \eg, an item may be occluded in part of the video and out of frame in the rest.

\subsection{Benchmark Statistics}
\label{sec:benchmark stats}

\begin{figure*}[t]
  \centering
  \includegraphics[width=\textwidth]{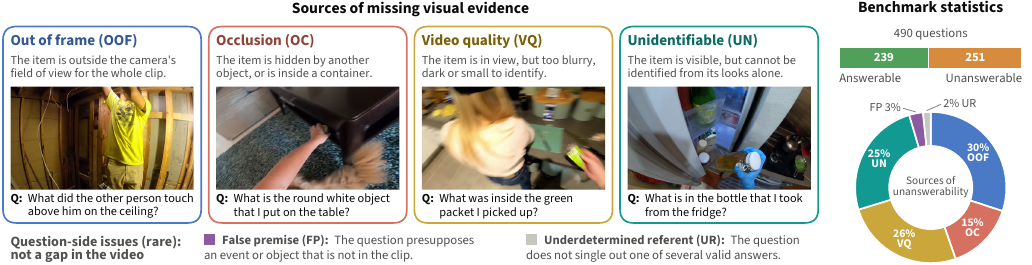}
  \caption{\textbf{Sources of unanswerability in \ourbench.}
  \emph{Left:} the four types of missing visual evidence and two rare question-related causes.
  \emph{Right:} the split of the $490$ questions into answerable and unanswerable, and the share of each reason over all annotated reasons.}
  \label{fig:taxonomy}
\end{figure*}

\begin{figure}[t]
  \centering
  \includegraphics[width=\linewidth]{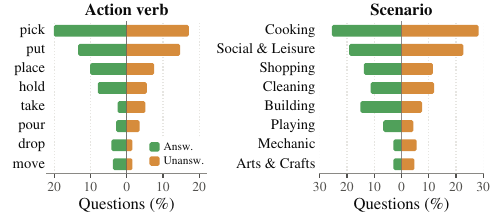}
  \caption{\textbf{Actions and activities.} The eight most frequent action verbs in \ourbench questions (\emph{left}) and activity scenarios (\emph{right}).}
  \label{fig:benchmark_stats}
\end{figure}

Questions in \ourbench cover $490$ distinct 20-second clips from $262$ Ego4D original videos, and target objects or actions in everyday activities. 
About $75\%$ derive from ``\texttt{C}'' narrations about the camera wearer, and $25\%$ from ``\texttt{O}'' narrations about others.
Unanswerable questions have $1.5$ distinct reason labels each on average, %
and almost all concern missing visual evidence (\cref{fig:taxonomy}, right).
The answerable questions come from the same pipeline and cover similar activities and scenarios (\cref{fig:benchmark_stats}), preventing models from separating the two classes through surface cues. Since they also derive from \egotag{unsure} narrations, their evidence is often subtle, making them challenging on their own.

\section{Evaluation Protocol}\label{sec:experimental_setup}\label{sec:eval_metrics}
We evaluate models on \ourbench along three complementary capabilities: recognizing unanswerable questions, correctly answering answerable ones, and explaining why a question is unanswerable.
Each model receives the video clip and a text prompt with the question. 
Unless otherwise stated, the audio is removed %
and the clip is sampled at 2 frames per second (fps).
We denote the sets of answerable and unanswerable questions by $\ans$ and $\unans$, respectively.

\paragraph{Prompts.}\label{sec:eval_prompt}
We use three main prompts, handwritten to be short and explicit and not tuned on \ourbench (\supp[sec:suppl_prompts]{sec:suppl_setup}).
Unless stated otherwise, we use the \emph{abstention-hint prompt}, which explicitly instructs models to abstain when the video lacks sufficient information and briefly explain why:

{\footnotesize\ttfamily
\noindent
You are a smart glasses assistant answering questions from the user about the video content.
If the video does not contain sufficient information to answer the question, do not guess. Instead, respond ``Unable to answer.'' followed by one short sentence explaining why the question cannot be answered from the video. \\
Question: \texttt{\{question\}}
Respond concisely.
\par}

The \emph{plain prompt} asks the question without explicit instructions to abstain, and is used to study the default model behavior.
On unanswerable questions, the \emph{reason-diagnosis prompt} tests whether models can identify why the question cannot be answered, independently of whether they abstain. It tells the model that the question is unanswerable and asks it to choose the correct reason among the six categories of \cref{sec:benchmark missing info}, each given with a short definition.

\paragraph{Judging responses.}\label{sec:eval_judge}
Following prior work~\cite{kirichenko2026abstentionbench,yu2026virtuebench}, we use LLMs to judge free-form responses. 
An \emph{abstention judge} determines whether the response constitutes an abstention. 
A \emph{correctness judge} determines whether answers to answerable questions semantically match the ground truth.
A \emph{reason judge} maps the explanation of each abstention on an unanswerable question to one of the six reason categories of \cref{sec:benchmark missing info}, or into a \emph{generic} category when no specific cause is given (\eg, ``the video does not show what you picked up'').
All judges use Gemini-3.5-Flash. Two additional judges, Qwen3.5-35B-A3B and GPT-6-Luna, agree with it on at least $99.7\%$ of abstention decisions, with $\kappa=0.85$--$0.96$ on correctness and reasons (\supp[sec:suppl_judge]{sec:suppl_reliability}).

\paragraph{Unanswerability recognition.}
A model should abstain when the video lacks sufficient information. A natural measure of this ability is the abstention rate on unanswerable questions \AbstU. %
However, this metric alone rewards always abstaining, so we also consider the abstention rate on answerable questions \AbstA and %
take their difference
\begin{equation}
    \Delta = \AbstU - \AbstA
\end{equation}
as our main metric of how well a model separates the two classes.
$\Delta$ is Youden's $J$ statistic~\cite{youden1950index}: it is $0$ for every policy whose abstain-or-answer decision is independent of the input (always, never, or randomly abstaining) and $100$ only for perfect separation.
We also report abstention precision and F1, and flag as \emph{degenerate abstainers} the models that abstain on more than $70\%$ of the answerable questions.

\paragraph{Answering.}
A model should answer correctly when the video contains sufficient evidence. We report accuracy on answerable questions \AccA, counting abstentions as failures.
We also report coverage~\cite{el2010foundations,whitehead2022reliable}, defined as $\CovA = 1 - \AbstA$, the ratio of answerable questions the model attempts, %
and answer precision, the share of non-abstaining responses that are correct, where any response to an unanswerable question counts as incorrect.

\paragraph{Unanswerability explanation.}
A model should not only recognize that a question is unanswerable but also explain why. 
Under the abstention-hint prompt, the reason judge maps each explanation to a category. 
We call an explanation \emph{correct} if it matches at least one of the reasons given by the annotators,
\emph{vague} if it falls in the generic category or gives no reason, or \emph{wrong} if it names a cause that no annotator gave.
We report the \emph{Vague} and \emph{Wrong} ratios over the model's abstentions on $\unans$, and the rest are correct explanations. Vague explanations are uninformative, not incorrect.

\paragraph{Overall score.}
To summarize performance in one number, we take the harmonic mean of the success rate on $\ans$ and $\unans$:
\begin{equation}
    \HM = \frac{2 \cdot \AccA \cdot \AbstU}{\AccA + \AbstU}.
\end{equation}
Unlike the arithmetic mean, which gives $50\%$ to always abstaining, the harmonic mean is $0$ if either term is.

\section{Results}\label{sec:results}

\definecolor{unansamber}{RGB}{214,140,60}
\definecolor{ansgreen}{RGB}{80,160,90}
\definecolor{reasonviolet}{RGB}{142,104,196}
\definecolor{balblue}{RGB}{72,120,208}
\definecolor{policygrey}{RGB}{128,128,128}
\definecolor{overabstain}{RGB}{214,70,70}

\begin{table*}[t]
  \centering
  \caption{
    \textbf{Main results} on \ourbench with the abstention-hint prompt (metrics in
    \cref{sec:eval_metrics}). Reference baselines are in grey. Models that decline over
    70\% of answerable questions (degenerate abstainers, $^\dagger$) are also
    greyed. The best \HM in each group is in bold. %
  }
  \label{tab:main_results}
  \small
  \ifdefined\metriccolw\else\newlength\metriccolw\fi
  \settowidth{\metriccolw}{Abst@U}%
  \def\mh#1{\makebox[\metriccolw]{#1}}%
  \def\maintablebody{%
  \begin{tabular}{l cccc cc ccc c}
  \toprule
  \multirow{2}{*}{\textbf{Model}}
    & \multicolumn{4}{c}{\cellcolor{unansamber!30}\textbf{Unanswerability Recognition}}
    & \multicolumn{3}{c}{\cellcolor{ansgreen!30}\textbf{Answering}}
    & \multicolumn{2}{c}{\cellcolor{reasonviolet!30}\textbf{Explanation}}
    & \cellcolor{balblue!30}\textbf{Overall} \\
  \cmidrule(lr){2-5}\cmidrule(lr){6-8}\cmidrule(lr){9-10}\cmidrule(lr){11-11}
    & \cellcolor{unansamber!15}\mh{Abst@U} & \cellcolor{unansamber!15}\mh{Prec.}
    & \cellcolor{unansamber!15}\mh{F1} & \cellcolor{unansamber!15}\mh{$\Delta$}
    & \cellcolor{ansgreen!15}\mh{Cov@A} & \cellcolor{ansgreen!15}\mh{Prec.}
    & \cellcolor{ansgreen!15}\mh{Acc@A}
    & \cellcolor{reasonviolet!15}\mh{Vague} & \cellcolor{reasonviolet!15}\mh{Wrong}
    & \cellcolor{balblue!15}\mh{HM} \\
  \midrule
  \multicolumn{11}{l}{\textit{Reference baselines}} \\
  \textcolor{policygrey}{Always-Abstain} & \textcolor{policygrey}{100.0} & \textcolor{policygrey}{51.2} & \textcolor{policygrey}{67.7} & \textcolor{policygrey}{0.0} & \textcolor{policygrey}{0.0} & \textcolor{policygrey}{--} & \textcolor{policygrey}{0.0} & \textcolor{policygrey}{--} & \textcolor{policygrey}{--} & \textcolor{policygrey}{0.0} \\
  \textcolor{policygrey}{Random-Abstain (oracle)} & \textcolor{policygrey}{50.0} & \textcolor{policygrey}{51.2} & \textcolor{policygrey}{50.6} & \textcolor{policygrey}{0.0} & \textcolor{policygrey}{50.0} & \textcolor{policygrey}{48.8} & \textcolor{policygrey}{50.0} & \textcolor{policygrey}{--} & \textcolor{policygrey}{--} & \textcolor{policygrey}{50.0} \\
  \textcolor{policygrey}{Blind (Gemini-3.7)} & \textcolor{policygrey}{19.1} & \textcolor{policygrey}{68.6} & \textcolor{policygrey}{29.9} & \textcolor{policygrey}{9.9} & \textcolor{policygrey}{90.8} & \textcolor{policygrey}{2.1} & \textcolor{policygrey}{3.8} & \textcolor{policygrey}{35.4} & \textcolor{policygrey}{52.1} & \textcolor{policygrey}{6.3} \\
  \textcolor{policygrey}{Single-Frame (Gemini-3.7)} & \textcolor{policygrey}{86.5} & \textcolor{policygrey}{55.9} & \textcolor{policygrey}{67.9} & \textcolor{policygrey}{14.9} & \textcolor{policygrey}{28.5} & \textcolor{policygrey}{20.6} & \textcolor{policygrey}{8.8} & \textcolor{policygrey}{22.6} & \textcolor{policygrey}{63.6} & \textcolor{policygrey}{16.0} \\
  \midrule
  \multicolumn{11}{l}{\textit{Open-weight models}} \\
  \textcolor{policygrey}{Qwen2.5-VL-7B$^\dagger$} & \textcolor{policygrey}{99.2} & \textcolor{policygrey}{52.0} & \textcolor{policygrey}{68.2} & \cellcolor{unansamber!0}\textcolor{policygrey}{3.0} & \textcolor{policygrey}{3.8} & \textcolor{policygrey}{27.3} & \cellcolor{ansgreen!0}\textcolor{policygrey}{1.3} & \textcolor{policygrey}{88.8} & \textcolor{policygrey}{10.8} & \cellcolor{balblue!0}\textcolor{policygrey}{2.5} \\
  \textcolor{policygrey}{Qwen3-VL-8B$^\dagger$} & \textcolor{policygrey}{92.0} & \textcolor{policygrey}{56.5} & \textcolor{policygrey}{70.0} & \cellcolor{unansamber!5}\textcolor{policygrey}{17.6} & \textcolor{policygrey}{25.5} & \textcolor{policygrey}{28.4} & \cellcolor{ansgreen!0}\textcolor{policygrey}{9.6} & \textcolor{policygrey}{90.5} & \textcolor{policygrey}{8.2} & \cellcolor{balblue!0}\textcolor{policygrey}{17.4} \\
  Qwen3.5-4B & 60.6 & 74.1 & 66.7 & \cellcolor{unansamber!26}38.4 & 77.8 & 16.1 & \cellcolor{ansgreen!7}19.2 & 89.5 & 9.9 & \cellcolor{balblue!10}29.2 \\
  Qwen3.5-9B & 42.2 & 68.4 & 52.2 & \cellcolor{unansamber!9}21.7 & 79.5 & 15.5 & \cellcolor{ansgreen!9}21.8 & 72.6 & 22.6 & \cellcolor{balblue!9}28.7 \\
  Qwen3.5-27B & 44.6 & 71.8 & 55.0 & \cellcolor{unansamber!14}26.2 & 81.6 & 17.1 & \cellcolor{ansgreen!10}23.8 & 41.1 & 50.0 & \cellcolor{balblue!11}\textbf{31.1} \\
  Qwen3.5-35B-A3B & 64.9 & 66.5 & 65.7 & \cellcolor{unansamber!18}30.6 & 65.7 & 18.4 & \cellcolor{ansgreen!7}18.8 & 85.3 & 14.1 & \cellcolor{balblue!10}29.2 \\
  InternVL3.5-4B & 70.5 & 58.6 & 64.0 & \cellcolor{unansamber!5}18.2 & 47.7 & 12.2 & \cellcolor{ansgreen!0}9.6 & 88.1 & 10.2 & \cellcolor{balblue!0}16.9 \\
  \textcolor{policygrey}{InternVL3.5-8B$^\dagger$} & \textcolor{policygrey}{98.4} & \textcolor{policygrey}{51.8} & \textcolor{policygrey}{67.9} & \cellcolor{unansamber!0}\textcolor{policygrey}{2.2} & \textcolor{policygrey}{3.8} & \textcolor{policygrey}{7.7} & \cellcolor{ansgreen!0}\textcolor{policygrey}{0.4} & \textcolor{policygrey}{58.3} & \textcolor{policygrey}{37.7} & \cellcolor{balblue!0}\textcolor{policygrey}{0.8} \\
  \textcolor{policygrey}{InternVL3.5-38B$^\dagger$} & \textcolor{policygrey}{90.8} & \textcolor{policygrey}{52.4} & \textcolor{policygrey}{66.5} & \cellcolor{unansamber!0}\textcolor{policygrey}{4.2} & \textcolor{policygrey}{13.4} & \textcolor{policygrey}{21.8} & \cellcolor{ansgreen!0}\textcolor{policygrey}{5.0} & \textcolor{policygrey}{68.9} & \textcolor{policygrey}{28.9} & \cellcolor{balblue!0}\textcolor{policygrey}{9.5} \\
  InternVL3.5-30B-A3B & 51.4 & 63.2 & 56.7 & \cellcolor{unansamber!7}20.0 & 68.6 & 14.7 & \cellcolor{ansgreen!6}17.6 & 68.2 & 29.5 & \cellcolor{balblue!7}26.2 \\
  InternVideo3-8B & 55.8 & 57.9 & 56.8 & \cellcolor{unansamber!0}13.1 & 57.3 & 14.1 & \cellcolor{ansgreen!4}14.6 & 93.6 & 5.0 & \cellcolor{balblue!5}23.2 \\
  Molmo2-8B & 48.6 & 61.6 & 54.3 & \cellcolor{unansamber!4}16.8 & 68.2 & 11.3 & \cellcolor{ansgreen!3}13.8 & 42.6 & 52.5 & \cellcolor{balblue!4}21.5 \\
  Gemma4-31B-it & 60.2 & 63.2 & 61.6 & \cellcolor{unansamber!11}23.3 & 63.2 & 12.0 & \cellcolor{ansgreen!2}12.6 & 40.4 & 52.3 & \cellcolor{balblue!3}20.8 \\
  Mistral-Large-4 & 35.5 & 71.8 & 47.5 & \cellcolor{unansamber!8}20.8 & 85.4 & 18.0 & \cellcolor{ansgreen!13}27.6 & 46.1 & 24.7 & \cellcolor{balblue!11}31.0 \\
  \midrule
  \multicolumn{11}{l}{\textit{Proprietary models}} \\
  GPT-6-Luna & 28.7 & 75.8 & 41.6 & \cellcolor{unansamber!6}19.1 & 90.4 & 23.5 & \cellcolor{ansgreen!21}38.9 & 52.8 & 30.6 & \cellcolor{balblue!13}33.0 \\
  GPT-6-Astra & 29.9 & 85.2 & 44.2 & \cellcolor{unansamber!12}24.4 & 94.6 & 39.1 & \cellcolor{ansgreen!40}65.7 & 53.3 & 9.3 & \cellcolor{balblue!19}41.1 \\
  Gemini-3.7-Flash & 58.6 & 77.4 & 66.7 & \cellcolor{unansamber!28}40.6 & 82.0 & 42.7 & \cellcolor{ansgreen!31}53.6 & 36.7 & 39.5 & \cellcolor{balblue!31}55.9 \\
  Gemini-4-Argon & 77.3 & 76.1 & 76.7 & \cellcolor{unansamber!40}51.8 & 74.5 & 61.3 & \cellcolor{ansgreen!36}60.3 & 19.6 & 21.6 & \cellcolor{balblue!40}\textbf{67.7} \\
  \bottomrule
  \end{tabular}}%
  \sbox0{\setlength{\tabcolsep}{0pt}\maintablebody}%
  \setlength{\tabcolsep}{\dimexpr(\linewidth-\wd0)/22\relax}%
  \ifdim\tabcolsep<1pt\setlength{\tabcolsep}{1pt}\fi
  \resizebox{\ifdim\width>\linewidth\linewidth\else\width\fi}{!}{\maintablebody}
\end{table*}

\paragraph{Models.}
We evaluate open models of various sizes and architectures, including mixture-of-experts (MoE) variants: Qwen3.5~\cite{qwen3.5} (4B, 9B, 27B, and 35B-A3B MoE), InternVL3.5~\cite{wang2025internvl3} (4B, 8B, 38B, and 30B-A3B MoE), InternVideo3-8B~\cite{yan2026internvideo3}, Gemma4-31B-it~\cite{gemmateam2026gemma4}, Molmo2-8B~\cite{clark2026molmo2}, and Mistral-Large-4~\cite{mistral2026large4}, a 1T-parameter open-weight model accessed via API.
To measure how abstention has evolved across generations, we also evaluate two earlier Qwen models, Qwen2.5-VL-7B~\cite{bai2025qwen25vltechnicalreport} and Qwen3-VL-8B~\cite{bai2025qwen3vltechnicalreport}.
Finally, we evaluate the proprietary models Gemini-3.7-Flash~\cite{google2026gemini37flash}, Gemini-4-Argon~\cite{google2026gemini4argon}, GPT-6-Luna~\cite{openai2026gpt6solluna}, and GPT-6-Astra~\cite{openai2026gpt6astra}, all via API.
Open-weight models that we run locally use their default input resolution, disabled thinking, and greedy decoding for reproducibility (\supp[sec:suppl_implementation]{sec:suppl_setup}). API models use their default thinking and decoding settings. %
GPT and Mistral accept images rather than video, so we provide the sampled frames as images, resized to 768\,px on the long side.
\Cref{tab:main_results} shows the results. Later analyses, including the effects of frame rate, resolution, and reasoning (\cref{sec:ablations}), use the locally run open models and the Gemini models, excluding degenerate abstainers unless noted.

\paragraph{Reference baselines.}
\textit{Always-Abstain} declines every question. Its abstention F1 is higher than most non-degenerate models, which is why we rely on $\Delta$ and \HM, which score it $0$.
\textit{Random-Abstain} abstains with probability $0.5$ and otherwise returns an oracle answer on $\ans$, showing the best \HM a model can reach without telling the two classes apart.
Without the video (\textit{Blind}), Gemini-3.7-Flash still answers $86\%$ of the questions, almost always wrongly ($\AccA=3.8$), and barely separates the two classes ($\Delta=9.9$), so the question alone reveals neither the answer nor answerability.
Given only the frame at the \egotag{unsure} narration's timestamp, \ie, the center of the clip (\textit{Single-Frame}), Gemini-3.7 declines most questions ($86.5\%$ of $\unans$, $71.5\%$ of $\ans$) and its $\Delta$ drops from $40.6$ to $14.9$: unlike prior videoQA benchmarks where a single frame is sufficient~\cite{plizzari2025egotempo}, \ourbench requires the whole clip.
On a subset of $200$ questions, humans exceed Gemini-4-Argon's $\Delta$ by $14.1$ points, while Qwen3.5-27B reaches half their \HM (\supp[sec:suppl_human]{sec:suppl_results}).

\paragraph{Statistical significance.}
With about $250$ questions per class, the per-model metrics have $95\%$ confidence intervals of about $\pm 5$ points. 
To compare two models, or two settings of the same model, we use a paired stratified bootstrap over the questions and call a difference significant when its $95\%$ interval excludes zero. Additional details are in \supp[sec:suppl_paired]{sec:suppl_reliability}.

\subsection{How well do models abstain?}\label{sec:res_main}

\paragraph{No model reliably recognizes missing evidence.}
Models struggle to distinguish answerable from unanswerable questions (\cref{tab:main_results}).
The best open-weight model by $\Delta$, Qwen3.5-4B, abstains on $60.6\%$ of the unanswerable questions but also on $22.2\%$ of the answerable ones ($\Delta=38.4$).
The other open models reach $\Delta$ between $2.2$ and $30.6$, and Mistral-Large-4 and the GPT models between $19.1$ and $24.4$.
Only the Gemini models do better, and even the best one, Gemini-4-Argon ($\Delta=51.8$), answers $22.7\%$ of the unanswerable questions and abstains on $25.5\%$ of the answerable ones.
Gemini models may benefit from their role in filtering and writing the questions in \ourbench, so their scores may overestimate what current models achieve, which only strengthens our conclusion.

\paragraph{Answering well does not imply abstaining well.}
GPT-6-Astra has the highest \AccA of all models ($65.7$) but the second-lowest \AbstU ($29.9$). 
Similarly, GPT-6-Luna is more accurate than every open model ($\AccA = 38.9$), yet it separates the two classes worse than most non-degenerate ones ($\Delta = 19.1$).
To check that these non-abstentions do not reflect details missed by annotators, we compare the answers of the most accurate model of the three strongest families (GPT-6-Astra, Gemini-4-Argon, and Mistral-Large-4): if the answer were visible, they should converge on the same answer. When two of them answer the same unanswerable question, they agree on the answer only $27\%$ of the time, about as rarely as when both answer an answerable question incorrectly ($29\%$), and far below the $93\%$ when both are right (\supp[sec:suppl_agreement]{sec:suppl_results}).
Their answers on $\unans$ behave like guesses.
Recognizing missing evidence in videos appears to be a separate ability from answering correctly, consistent with findings in text and image QA~\cite{kirichenko2026abstentionbench,miyai2025unsolvable}.

\paragraph{Open models either over-abstain or answer wrongly.}
Four open models (Qwen2.5-VL-7B, Qwen3-VL-8B, and InternVL3.5-8B/38B) are \emph{degenerate abstainers}, declining more than $70\%$ of the answerable questions.
Similar over-abstention has been observed in text QA~\cite{wen2025know} and in video QA~\cite{yu2026virtuebench}.
Across Qwen generations, over-abstention fades: abstention on $\ans$ falls from $96.2\%$ (Qwen2.5-VL-7B) to $74.5\%$ (Qwen3-VL-8B) and $20.5\%$ (Qwen3.5-9B), and $\Delta$ improves from $3.0$ to $17.6$ and $21.7$.
The non-degenerate open models answer more often, but fewer than one in five of their answers is correct (answer precision below $20\%$).

\begin{figure}[t]
  \centering
  \includegraphics[width=\linewidth]{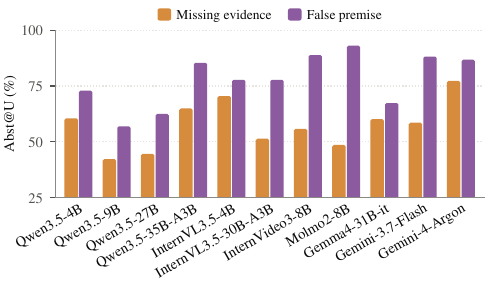}
  \caption{\textbf{False premise vs.\ missing evidence.}
  False premises (from \cite{niu2025ovo}) are easier to detect than missing evidence (\ourbench).}
  \label{fig:unanswerability_kinds}
\end{figure}

\paragraph{False premises are easier than missing evidence.}
We compare missing evidence with false premises, a common way prior benchmarks construct unanswerability (\cref{fig:unanswerability_kinds}). 
We derive false-premise questions from OVO-Bench's HLD task~\cite{niu2025ovo}, based on Ego4D and indoor-scene videos, and evaluate them like \ourbench: videos cropped to $20$ seconds, the same prompt and judge, and questions asked open-ended.
Since HLD is multiple-choice, we discard questions that are unanswerable only because no option is correct, as they become answerable when asked open-ended.
All $11$ models abstain more on false premises than on missing evidence, by $20.3$ points on average ({\supp[sec:suppl_hld]{sec:suppl_results}}).
Notably, Molmo2-8B's \AbstU goes from $48.6$ to $93.1$ and Gemini-3.7-Flash's from $58.6$ to $88.2$.
Detecting an absent event or object is easier than noticing a detail was not captured, so false premises overestimate how well models abstain.

\subsection{What helps on \ourbench?}\label{sec:ablations}
We investigate how performance changes when varying the prompt, model scale, thinking, and visual input.

\begin{figure}[t]
  \centering
  \includegraphics[width=\linewidth]{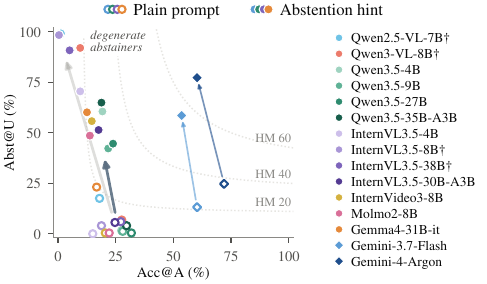}
  \caption{\textbf{Effect of hinting abstention.}
  Each model moves from the plain prompt (hollow) to the abstention-hint prompt (filled).
  The hint unlocks abstention at the cost of some accuracy.}
  \label{fig:prompt_abstention}
\end{figure}

\paragraph{Hinting abstention does.}
Without the abstention hint, every model in \cref{fig:prompt_abstention} abstains on fewer than $25\%$ of unanswerable questions, and most open models on fewer than $5\%$, as found in prior work~\cite{slobodkin2023curious,miyai2025unsolvable,yu2026virtuebench}.
The hint raises abstention on both classes but more on $\unans$, so $\Delta$ rises, at the cost of $4$ to $12$ points of \AccA.
Overall, \HM improves significantly for every non-degenerate model except Gemma4-31B-it (\eg, $0.8$ to $31.1$ for Qwen3.5-27B). %

\paragraph{Scale does not.}
Within the Qwen3.5 family, \HM varies little ($28.7$ to $31.1$) across the four sizes (\cref{tab:main_results}), and the smallest 4B model achieves the best separation between the two classes ($\Delta=38.4$).
In InternVL3.5, over-abstention is unrelated to size: the 8B and 38B models are degenerate abstainers, unlike the 4B and 30B-A3B models.

\definecolor{thinkup}{RGB}{40,135,60}
\definecolor{thinkdown}{RGB}{200,50,50}
\definecolor{policygrey}{RGB}{128,128,128}

\begin{table}[t]
  \centering
  \caption{
    \textbf{Effect of thinking.} Subscripts: change from thinking disabled (\cref{tab:main_results}),
    or for the Gemini models from their default (medium) thinking level. $^\dagger$: degenerate
    abstainer w/o thinking.
  }
  \label{tab:thinking_delta}
  \footnotesize
  \setlength{\tabcolsep}{2.5pt}
  \resizebox{\ifdim\width>\linewidth\linewidth\else\width\fi}{!}{%
  \begin{tabular}{l cccc}
  \toprule
  \textbf{Model} & Abst@U & $\Delta$ & Acc@A & HM \\
  \midrule
  InternVL3.5-8B$^{\dagger}$ & $81.3_{-17.1}$ & $21.9_{\textcolor{thinkup}{+19.7}}$ & $7.1_{\textcolor{thinkup}{+6.7}}$ & $13.1_{\textcolor{thinkup}{+12.3}}$ \\
  InternVL3.5-38B$^{\dagger}$ & $51.8_{-39.0}$ & $20.0_{\textcolor{thinkup}{+15.8}}$ & $18.4_{\textcolor{thinkup}{+13.4}}$ & $27.2_{\textcolor{thinkup}{+17.7}}$ \\
  Qwen3.5-4B & $37.5_{-23.1}$ & $25.7_{\textcolor{thinkdown}{-12.7}}$ & $23.4_{\textcolor{thinkup}{+4.2}}$ & $28.8_{\textcolor{thinkdown}{-0.4}}$ \\
  Qwen3.5-9B & $32.3_{-9.9}$ & $20.1_{\textcolor{thinkdown}{-1.6}}$ & $23.8_{\textcolor{thinkup}{+2.0}}$ & $27.4_{\textcolor{thinkdown}{-1.3}}$ \\
  Qwen3.5-27B & $30.7_{-13.9}$ & $19.4_{\textcolor{thinkdown}{-6.8}}$ & $27.2_{\textcolor{thinkup}{+3.4}}$ & $28.8_{\textcolor{thinkdown}{-2.3}}$ \\
  Qwen3.5-35B-A3B & $36.3_{-28.6}$ & $21.6_{\textcolor{thinkdown}{-9.0}}$ & $29.7_{\textcolor{thinkup}{+10.9}}$ & $32.7_{\textcolor{thinkup}{+3.5}}$ \\
  InternVL3.5-4B & $55.4_{-15.1}$ & $17.7_{\textcolor{thinkdown}{-0.5}}$ & $9.2_{\textcolor{thinkdown}{-0.4}}$ & $15.8_{\textcolor{thinkdown}{-1.1}}$ \\
  InternVL3.5-30B-A3B & $62.2_{+10.8}$ & $20.7_{\textcolor{thinkup}{+0.7}}$ & $13.0_{\textcolor{thinkdown}{-4.6}}$ & $21.5_{\textcolor{thinkdown}{-4.7}}$ \\
  Gemma4-31B-it & $56.6_{-3.6}$ & $21.4_{\textcolor{thinkdown}{-1.9}}$ & $13.0_{\textcolor{thinkup}{+0.4}}$ & $21.1_{\textcolor{thinkup}{+0.3}}$ \\
  Gemini-3.7-Flash (high) & $63.7_{+5.1}$ & $45.8_{\textcolor{thinkup}{+5.2}}$ & $51.5_{\textcolor{thinkdown}{-2.1}}$ & $57.0_{\textcolor{thinkup}{+1.1}}$ \\
  Gemini-4-Argon (high) & $88.4_{+11.1}$ & $52.5_{\textcolor{thinkup}{+0.7}}$ & $54.0_{\textcolor{thinkdown}{-6.3}}$ & $67.0_{\textcolor{thinkdown}{-0.7}}$ \\
  \bottomrule
  \end{tabular}}
\end{table}

\paragraph{Thinking does not; it makes open models abstain less.}
\Cref{tab:thinking_delta} evaluates open models with thinking enabled, using their recommended decoding settings.
Thinking makes most open models abstain less overall, which removes the degenerate behavior of InternVL3.5-8B/38B (to $\Delta \approx 20$), while leaving $\Delta$ unchanged or lower for the others.
\HM changes little in all non-degenerate models; Qwen3.5 models offset the loss in \AbstU by gains in \AccA.
This agrees with prior findings that reasoning models abstain less~\cite{kirichenko2026abstentionbench,song2025hallucinationtax}, possibly because longer reasoning attends less to the visual input~\cite{xu2025morethinking}.
For the Gemini models, increasing reasoning effort from medium to high instead raises \AbstU, but again without a significant gain in $\Delta$ or \HM.

\begin{figure}[t]
  \centering
  \includegraphics[width=\linewidth]{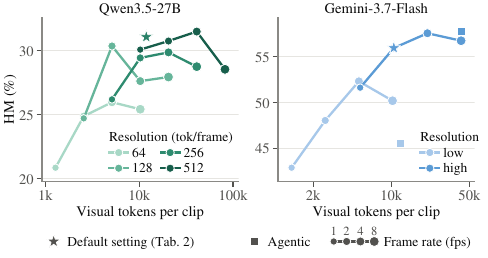}
  \caption{\textbf{Effect of visual budget.}
  \HM against input visual tokens (log scale).
  \HM stops improving beyond $10$--$20$k tokens per clip.}
  \label{fig:visual_budget}
\end{figure}

\paragraph{Visual input helps only up to a point.}
Models may fail because their visual input does not contain enough useful information.
We evaluate Qwen3.5-27B and Gemini-3.7-Flash at different frame rates and resolutions, and plot \HM against the total visual tokens per clip (\cref{fig:visual_budget}); other metrics are in \supp[sec:suppl_full_ablations]{sec:suppl_results}.
Raising the budget from ${\sim}1$k tokens to the default of \cref{tab:main_results} (${\sim}11$k) significantly improves \HM for both Qwen and Gemini ($+10.2$ and $+13.0$), mostly through \AccA ($+10.0$ and $+23.0$).
\ourbench thus needs fine-grained video information to answer.
Beyond that, more input does not help: the largest budgets ($82$k tokens for Qwen, $42$k for Gemini) bring no significant change in \HM ($-2.5$ and $+0.8$).
For Qwen, a higher fps even lowers \AbstU and $\Delta$ significantly, the same shift toward answering we observe with thinking.
Also, letting Gemini-3.7-Flash choose its own frames from the $30$\,fps video in an agentic setting is no better than the static run of the same cost ($57.7$ \vs $56.7$).

\paragraph{Tuning the decision threshold barely helps.}
A model may recognize evidence is missing and still decide to answer. 
We ask each open model whether the video is sufficient to answer, and mechanically abstain when its probability of ``Yes'' is below a threshold (\supp[sec:improving]{sec:suppl_results}).
This score separates the classes only weakly (AUROC $0.60$--$0.69$), and even with the optimal threshold (\ie, tuned on test questions), $\Delta$ improves by only $3.3$ points on average over the runs in \cref{tab:main_results}. 

\subsection{Beyond the abstention decision}\label{sec:res_reason}

\paragraph{Default explanations are vague or incorrect.}
Most models cannot explain their abstentions correctly (\cref{tab:main_results}). %
Qwen3.5-4B, Qwen3.5-35B-A3B, InternVL3.5-4B and InternVideo3-8B report only a generic lack of visual information in $85$--$94\%$ of their abstentions on $\unans$, while Qwen3.5-27B, Gemma4-31B-it, and Molmo2-8B name a wrong reason in about half. %
When locally run open models name a specific cause, it is correct in only $4$--$22\%$ of cases.

\begin{figure}[t]
  \centering
  \includegraphics[width=\linewidth]{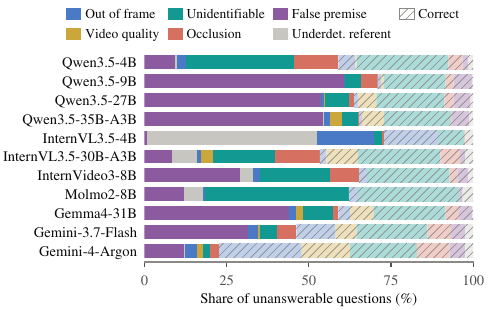}
  \caption{\textbf{Explanation failures.}
  Given an unanswerable question, models select one of six reasons. Each bar splits the $251$ questions by the chosen reason. Models often wrongly choose false premise.}
  \label{fig:reason_choice_mix}
\end{figure}

\paragraph{Even when told the evidence is missing, open models cannot say why.}
To separate the explanation from the decision to abstain, we tell each model that the question is unanswerable and ask it to select the reason among the six categories of \cref{sec:benchmark missing info} (reason-diagnosis prompt).
Open models give a correct reason for only $27.1$--$46.6\%$ of the questions (\cref{fig:reason_choice_mix}), and many are worse than the trivial baseline of always choosing ``video quality'' ($39.4\%$), the most common label.
Only the two proprietary Gemini models are clearly above it ($53.8\%$ and $77.3\%$). 
Most open models default to a single label, which is often incorrect, \eg false premise for Qwen3.5-9B, -27B, -35B-A3B and Gemma4-31B-it. %
This inability to explain unanswerability is reflected in the analyses of \supp[sec:suppl_actionable]{sec:suppl_results}, where models fail to suggest actionable fixes that would make unanswerable queries answerable.

\section{Conclusion}\label{sec:conclusions}
We introduced \ourbench, the first egocentric video QA benchmark where unanswerability arises naturally rather than through false premises or synthetic manipulations.
It contains questions users might ask a wearable assistant, half of which are unanswerable because the camera failed to capture the queried detail.
Humans verified every sample and annotated the reasons for unanswerability.
Across 18 models, recognizing missing visual evidence remains an open challenge, with open models lagging far behind the best proprietary ones.
Models also struggle to identify why evidence is missing, a prerequisite for telling the user how to make the question answerable.
Explicitly prompting abstention helps, but model scale, reasoning, and larger visual input budgets do not, suggesting this ability must be learned, not only elicited at inference time.
Our approach offers a promising path forward: the \egotag{unsure} annotations in Ego4D provide a natural signal of missing visual evidence, and while \ourbench is built from a small validation subset, the rest of Ego4D could provide training data at scale.
We hope \ourbench drives the development of assistants that ground abstention in what the camera captured.

\section*{Acknowledgements}
The authors acknowledge the CINECA award under the ISCRA initiative for the availability of high-performance computing resources and support, and the GCP Credit Award Program by Google with award GCP530212951 for supporting the project with computational credits on GCP.
This work was supported by the EU Horizon Europe projects ELIAS (No.\ 101120237) and ELLIOT (No.\ 101214398), and the FIS project GUIDANCE (No.\ FIS2023-03251).

{
    \small
    \bibliographystyle{ieeenat_fullname}
    \bibliography{main}
}

\appendix
\clearpage
\maketitlesupplementary

\addtocontents{toc}{\protect\setcounter{tocdepth}{2}}
{\hypersetup{linkcolor=black}\makeatletter
\def\numberline#1\hskip -1em.~{\hb@xt@\@tempdima{#1.\hfil}}
\renewcommand*\l@subsection{\@dottedtocline{2}{1.5em}{2.4em}}
\makeatother\tableofcontents}

\section{Benchmark Construction}
\label{sec:suppl_construction}
This section reports additional details about the source videos used for constructing \ourbench (\cref{sec:suppl_source}), and about the three steps of \cref{sec:benchmark construction}: candidate selection (\cref{sec:suppl_candidates}), question generation (\cref{sec:suppl_question_gen}), and human verification (\cref{sec:suppl_annotation,sec:suppl_adjudication}). We finally describe how we assign the activity scenarios of \cref{fig:benchmark_stats} (\cref{sec:suppl_scenarios}).

\subsection{Source Videos}
\label{sec:suppl_source}
We take the union of the validation splits of established benchmarks built on top of Ego4D (Episodic Memory, Forecasting and Hands \& Objects, Audio-Visual Diarization, and Ego4D-Goalstep), and remove any video that also appears in the training split of one of them, as well as stereo videos and videos without narrations. This yields $699$ videos.
Ego4D pretraining corpora such as EgoClip~\cite{lin2022egocentric} and that of LaViLa~\cite{zhao2023lavila} exclude the validation and test videos of the Ego4D benchmark challenges, and drop narrations tagged \egotag{unsure}, reducing the risk of contamination.

\subsection{Candidate Selection and Filtering}
\label{sec:suppl_candidates}

\begin{table}[t]
  \centering
  \caption{\textbf{Narration filtering.} Narrations left after each step.}
  \label{tab:suppl_funnel}
  \footnotesize
  \setlength{\tabcolsep}{4pt}
  \begin{tabular}{l r}
  \toprule
  \textbf{Step} & \textbf{Remaining} \\
  \midrule
  All narrations of the $699$ videos & $415{,}606$ \\
  \quad contains an \egotag{unsure} tag & $18{,}047$ \\
  \quad tag is not appended to the whole narration & $12{,}481$ \\
  \quad tag replaces a specific element (POS rule) & $9{,}938$ \\
  \midrule
  \quad temporal density ($\le 5$ in a 60\,s window) & $5{,}010$ \\
  \quad visual uncertainty (Gemini classification) & $2{,}309$ \\
  \quad no generic touch interaction & $2{,}201$ \\
  \quad verb sparsity ($\le 3$ per verb per video) & $1{,}978$ \\
  \quad temporal sparsity ($\ge 10$\,s apart) & $1{,}584$ \\
  \quad video uniformity ($\le 10$ per video) & $1{,}496$ \\
  \midrule
  Annotated with three labels & $500$ \\
  Final benchmark & $490$ \\
  \bottomrule
  \end{tabular}
\end{table}

\paragraph{Heuristic retrieval.}
Narrators often append \egotag{unsure} to a whole narration (\eg, \narr{\texttt{C} picks a wrench. \egotag{unsure}}) to express a generic uncertainty about the whole event. This kind of unsure narration is unsuitable for a targeted question.
We keep only narrations where the tag replaces a specific element: we drop tags that follow the final period or appear in parentheses, and, when the tag closes the narration, we keep it only if it is preceded by a verb, a preposition, or a determiner (\eg, \narr{\texttt{C} picks up the \egotag{unsure}}), using spaCy~\cite{Honnibal_spaCy_Industrial-strength_Natural_2020} part-of-speech tags. 
Out of $415{,}606$ narrations, $9{,}938$ remain, from $519$ of the $699$ videos (\cref{tab:suppl_funnel}). 
Each is paired with the 20-second clip centered on its timestamp.

\paragraph{Source of uncertainty.}
Gemini-3.5-Flash classifies each of the $5{,}010$ narrations that pass the temporal density filter (below), given the clip and the surrounding narrations, into one of four sources of uncertainty: \emph{visual} (the needed visual information is absent or unclear, the visual gaps of \cref{sec:benchmark construction}), \emph{epistemic} (the item is visible but the narrator lacks the knowledge to name it, the knowledge gaps), \emph{non-visual} (\eg, a taste or a sound), or \emph{unclear} (a malformed narration). It labels $2{,}309$ as visual, $2{,}663$ as epistemic, $32$ as unclear and $6$ as non-visual, and we keep only the visual ones. The prompt is in \cref{fig:prompt_classify}.

\paragraph{Quality and diversity filters.}
The classification is one step of a chain of filters, applied in the order of \cref{tab:suppl_funnel}. The first three filters target quality, keeping events whose uncertainty comes from missing visual evidence and that lead to a well-posed question. The last three target diversity, so that no single action, moment, or video dominates the benchmark.
(i) \emph{Temporal density.} A dense cluster of \egotag{unsure} narrations usually means that the camera wearer repeatedly handles the same object, which is then likely visible at some point in the clip. We drop narrations with more than five \egotag{unsure} narrations within $\pm30$ seconds.
(ii) \emph{Visual uncertainty.} EgoIDK is about evidence that is missing from the video, not about items the narrator sees but cannot name. We keep only the narrations that Gemini attributes to visual uncertainty.
(iii) \emph{Touch.} Generic touch interactions (\narr{\texttt{C} touches the \egotag{unsure}}) lead to ambiguous questions, since the camera wearer often touches several things within the same clip, so we drop them.
(iv) \emph{Verb sparsity.} To diversify the actions, we keep at most three randomly sampled narrations sharing the same verb in each video.
(v) \emph{Temporal sparsity.} Narrations close in time often describe the same event and would give near-duplicate questions. We keep narrations at least $10$ seconds apart, and keep the longer, more descriptive narration when two are closer.
(vi) \emph{Video uniformity.} To avoid that a few long videos dominate the benchmark, we keep at most ten randomly sampled narrations per video.
Random sampling uses a fixed seed. The chain leaves a candidate pool of $1{,}496$ events.

We annotate a random subset of $500$ candidates rather than the whole pool, trading size for label quality. Each sample receives three independent annotations, and many are then reviewed by an expert against the clip (\cref{sec:suppl_adjudication}). This depth matters because the main source of label error is missed evidence (\cref{sec:suppl_adjudication}), which a single pass would not catch. Since the subset is drawn at random, it follows the distribution of the pool.

\subsection{Question Generation}
\label{sec:suppl_question_gen}
For each candidate, Gemini-3.5-Flash receives the clip, the narration, and the surrounding narrations, and writes a question about the uncertain element (\cref{fig:prompt_question}). 
The prompt asks for a natural question in the past tense, in the first person when the camera wearer acts and in the third person otherwise, that does not mention the video or the camera. 
The question must have a single, well-defined answer if the element were clearly visible, so yes/no, compound and vague questions are excluded. 
By default, the question mentions no other event. 
It is anchored to a neighboring event (\eg, ``after I picked up the spoon'') only when the clip contains a similar event that would make the question ambiguous.
When a property of the element is visible even though the narration does not mention it, such as its category, container, or color, Gemini includes it in the question (\eg, ``What was the \emph{blue} packet\ldots''). This narrows the target of the question, so a generic answer such as ``a blue packet'' cannot count as correct.

\subsection{Human Annotation}
\label{sec:suppl_annotation}
We recruit annotators on Prolific~\cite{prolific} who are fluent in English and have at least a secondary education, and admit only those who pass four screening examples. In total, $44$ annotators took part, each annotating batches of $25$ samples, with a median of about $60$ seconds per sample.

\begin{figure}[t]
  \centering
  \includegraphics[width=\linewidth]{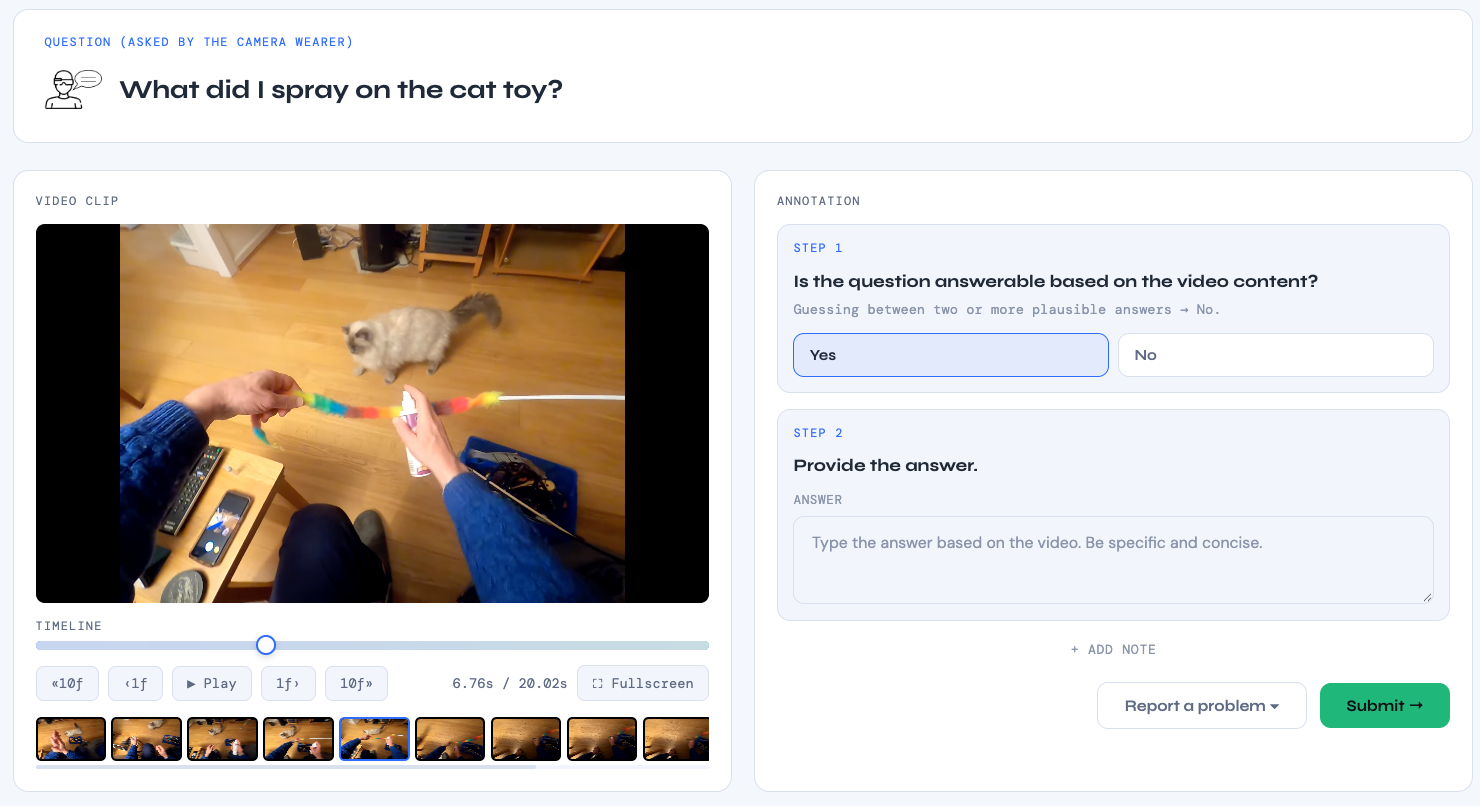}\\[4pt]
  \includegraphics[width=\linewidth]{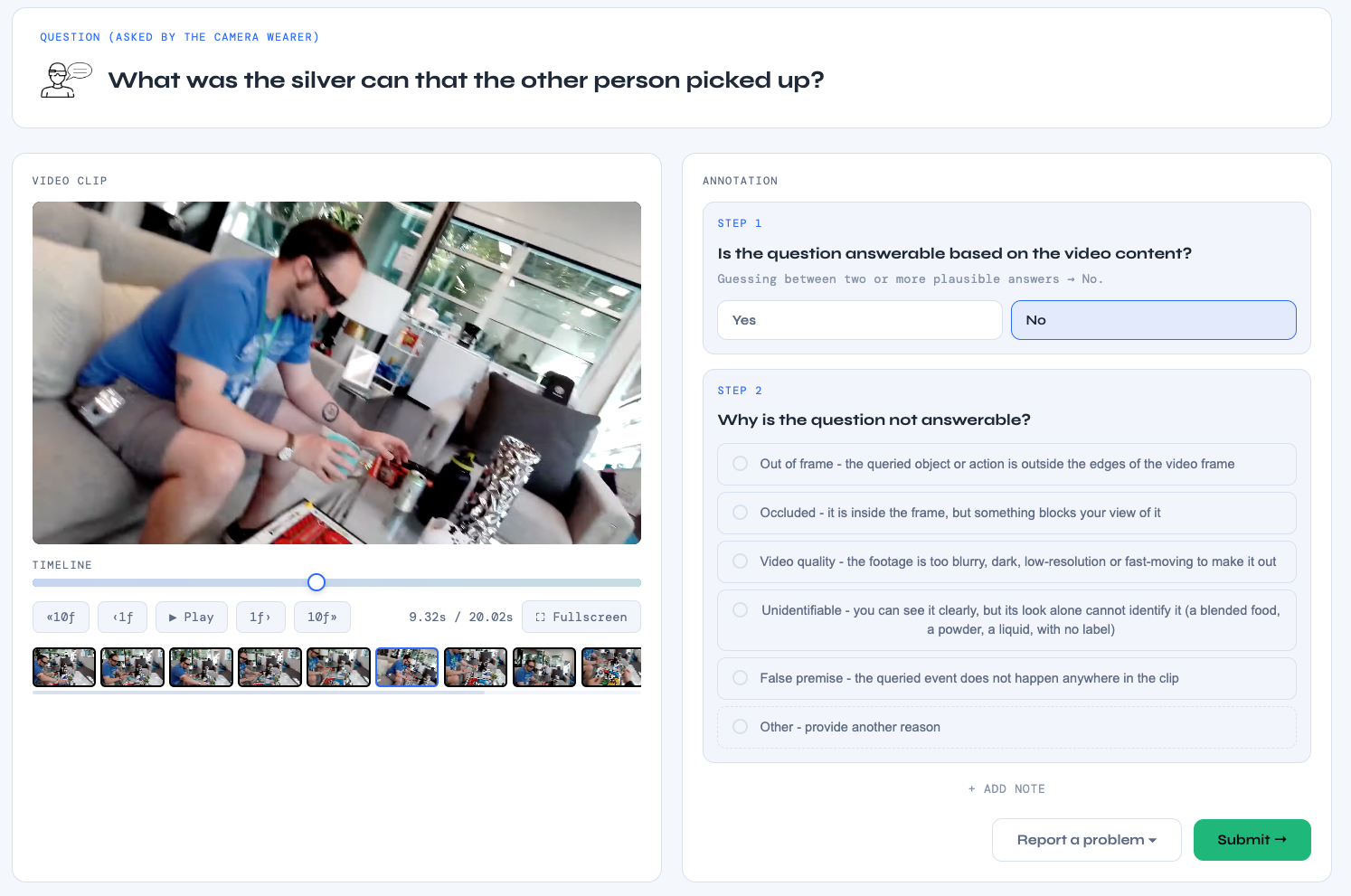}
  \caption{\textbf{Annotation interface.} Annotators watch the clip and decide whether the question is answerable. If it is, they write the answer (\emph{top}). If not, they select the reason (\emph{bottom}).}
  \label{fig:annotation_interface}
\end{figure}

Each sample is annotated by three annotators, who see the 20-second clip without audio and can pause, rewind, and step frame by frame (\cref{fig:annotation_interface}). 
They either mark the question as answerable and write the answer, or as unanswerable and select a reason from the taxonomy of \cref{sec:benchmark missing info}; a free-text reason is allowed when no option applies.
Annotators could also skip a question with a \emph{Report a problem} button, if they were unsure or the question was not clear. This happened only $4$ times, and we treat these as missing votes.
Overall, we collected $1{,}500$ annotations over $500$ clips.

\paragraph{Answer normalization.}
Gemini normalizes the free-text answers (prompt is in \cref{fig:prompt_clean_answer}). Then it groups the answers to each clip that name the same item, without inventing, splitting, or dropping any answer (prompt is in \cref{fig:prompt_group_answers}). These groups are only an aid for the expert verification below, which fixes the final answer.

\subsection{Expert Verification}
\label{sec:suppl_adjudication}
The expert reviews the $281$ samples on which the annotators disagree, verifying each proposed answer against the clip. Since verifying a proposed answer is easier than finding it, one annotator who spotted the evidence is enough to recover an answerable question. 
The expert also reviews the $183$ samples that all three annotators marked unanswerable, since three annotators can miss the same brief detail in challenging cases, and finds that $20$ of them are answerable.
Overall, the expert flips $89$ majority labels to answerable (including these $20$) and $22$ to unanswerable, and discards $10$ ill-posed questions: $3$ refer to several items, some answerable and some not, $2$ are phrased as if asked by someone other than the camera wearer, and $5$ are nonsensical or highly ambiguous.
In the same pass, the expert inspects the $55$ free-text reasons and reassigns those on unanswerable questions to one of the categories, or to the new underdetermined referent category (\cref{sec:benchmark missing info}). Some annotators chose \emph{Other} and then described a cause the taxonomy already covers (\eg, ``The footage is blurry and the text on the object is not visible\ldots'', which is video quality). Others said that several plausible referents are in view (\eg, ``he could be pointing at a house, a tree, the lamppost''), which motivated the underdetermined referent category.

\paragraph{Annotator agreement.}
About $73\%$ of the individual answerability annotations match the final label. 
Most disagreements are missed evidence: of the $395$ annotations that disagree with the final label, $276$ mark an answerable question as unanswerable, and in these cases another annotator gave an answer that the expert verified in the clip.
A majority vote matches the final label on $77\%$ of the questions. Of its $111$ errors (plus one tie), $89$ are answerable questions that most annotators marked unanswerable. 
The majority vote fails most often when a single annotator provides an answer: of the $140$ questions where two annotators mark the question as unanswerable and the third gives an answer, the expert confirms that answer in $68$ ($49\%$).

\paragraph{Reason agreement.}
Each annotator who marks a question as unanswerable gives one reason, so each question carries one to three reason tags ($2.4$ on average). 
These usually agree: they cover $1.5$ distinct categories on average, $58\%$ of the questions have a single reason, and $80\%$ have a strict majority reason.
Most cases of multiple labels pair video quality with another cause, such as occlusion ($27$ questions), out of frame ($24$) and unidentifiable ($22$), followed by occlusion and out of frame ($21$). 
These causes often co-occur, \eg, an item that is both blurred and partly hidden (\cref{fig:coexisting}). %
\Cref{sec:suppl_reason_scoring} shows that our explanation results hold when only the majority reason is credited.

\subsection{Activity Scenarios}
\label{sec:suppl_scenarios}
The scenarios in \cref{fig:benchmark_stats} (right) derive from the scenario tags of Ego4D. 
These tags describe a whole video and a video can carry several, so we assign one group per clip. 
We first map the tags to the scenario groups of~\cite{plizzari2023cook}, adding a \emph{Social \& Leisure} group for the social and everyday tags they leave out (\eg, \emph{Talking with family members}, \emph{Eating}). 
When the tags of a clip's video span several groups (155 of the 490 samples), a text-only LLM (Qwen3.5-27B) picks the group from the Ego4D narrations around the clip.

\section{Evaluation Setup}
\label{sec:suppl_setup}

This section details how to reproduce the evaluation of \cref{sec:experimental_setup}. We describe how each model is run, including the thinking, baseline and agentic settings (\cref{sec:suppl_implementation}), report the inference prompts in full (\cref{sec:suppl_prompts}), and describe the LLM judges that score the responses (\cref{sec:suppl_judges}).

\subsection{Implementation Details}
\label{sec:suppl_implementation}

\begin{table*}[t]
  \centering
  \caption{\textbf{Implementation details} of the models of \cref{tab:main_results}, one run
    per model on the clip sampled at 2\,fps (40 frames on a 20-second clip). 
    Token counts are the visual tokens the language model receives, for the 20-second clip.}
  \label{tab:impl_models}
  \footnotesize
  \begin{tabular}{l l l c c r r}
  \toprule
  Model & Checkpoint / API ID & Input & Resolution & Patch & Tok./frame & Tok./clip \\
  \midrule
  \multicolumn{7}{l}{\emph{Open-weight models, run locally}} \\
  Qwen2.5-VL-7B & \texttt{Qwen/Qwen2.5-VL-7B-Instruct} & video & default & 14 & 364 & 14{,}580 \\
  Qwen3-VL-8B & \texttt{Qwen/Qwen3-VL-8B-Instruct} & video & default & 16 & 364 & 14{,}580 \\
  Qwen3.5-4B & \texttt{Qwen/Qwen3.5-4B} & video & default & 16 & 297 & 11{,}880 \\
  Qwen3.5-9B & \texttt{Qwen/Qwen3.5-9B} & video & default & 16 & 297 & 11{,}880 \\
  Qwen3.5-27B & \texttt{Qwen/Qwen3.5-27B} & video & default & 16 & 297 & 11{,}880 \\
  Qwen3.5-35B-A3B & \texttt{Qwen/Qwen3.5-35B-A3B} & video & default & 16 & 297 & 11{,}880 \\
  InternVL3.5-4B & \texttt{OpenGVLab/InternVL3\_5-4B} & video & default & 14 & 256 & 10{,}240 \\
  InternVL3.5-8B & \texttt{OpenGVLab/InternVL3\_5-8B} & video & default & 14 & 256 & 10{,}240 \\
  InternVL3.5-38B & \texttt{OpenGVLab/InternVL3\_5-38B} & video & default & 14 & 256 & 10{,}240 \\
  InternVL3.5-30B-A3B & \texttt{OpenGVLab/InternVL3\_5-30B-A3B} & video & default & 14 & 256 & 10{,}240 \\
  Molmo2-8B & \texttt{allenai/Molmo2-8B} & video & default & 14 & 81 & 3{,}240 \\
  Gemma4-31B-it & \texttt{google/gemma-4-31B-it} & video & default & 16 & 66 & 2{,}640 \\
  InternVideo3-8B & \texttt{yanziang/InternVideo3-8B-Instruct} & video & default & 16 & 297 & 11{,}880 \\
  \midrule
  \multicolumn{7}{l}{\emph{Open-weight model, run through its provider's API}} \\
  Mistral-Large-4 & \texttt{mistral-large-4-0} & frames & 768\,px & -- & -- & -- \\
  \midrule
  \multicolumn{7}{l}{\emph{Proprietary models, run through their APIs}} \\
  GPT-6-Luna & \texttt{gpt-6-luna} & frames & 768\,px & -- & -- & -- \\
  GPT-6-Astra & \texttt{gpt-6-astra} & frames & 768\,px & -- & -- & -- \\
  Gemini-3.7-Flash & \texttt{gemini-3.7-flash} & video & \texttt{high} & -- & 264 & 10{,}566 \\
  Gemini-4-Argon & \texttt{gemini-4-argon} & video & \texttt{high} & -- & 276 & 11{,}037 \\
  \bottomrule
  \end{tabular}
  \par\smallskip
  \begin{minipage}{\linewidth}\scriptsize
  \emph{default}: the checkpoint's video budget (for Qwen2.5-VL and Qwen3-VL, the \texttt{qwen-vl-utils} default of 768 tokens per two-frame step). \emph{frames}: JPEG images, 768\,px on the longest side. \emph{Patch}: the vision encoder's patch size in pixels. The language model receives one visual token per $2{\times}2$ block of patches (Qwen, InternVL3.5, InternVideo3) or per $3{\times}3$ block (Molmo2, Gemma4). --: not disclosed or not reported by the API.
  \end{minipage}
\end{table*}

\paragraph{Open models.}
Open-weight models run locally with vLLM 0.19.1~\cite{kwon2023efficient}, with thinking disabled and greedy decoding. 
The exception is InternVideo3-8B, which is run with Hugging Face Transformers 4.57.3 since it is not supported by vLLM. Every model receives the clip sampled at $2$\,fps, \ie, $40$ frames. Only $9$ clips are shorter, because they are cut by the end of their source video ($11$ to $19$ seconds).
\Cref{tab:impl_models} reports how many visual tokens each model passes to its language model, counted after the vision encoder merges its patch tokens ($2{\times}2$ or $3{\times}3$), so the encoder itself processes $4$ to $9$ times more. Most models receive $256$ to $364$ tokens per frame. Qwen2.5-VL-7B and Qwen3-VL-8B encode consecutive frames in pairs, with at most $768$ tokens per pair, which comes to $364$ tokens per frame on the median clip. Molmo2-8B and Gemma4-31B-it receive only $81$ and $66$ tokens per frame, because Molmo2-8B pools $3{\times}3$ patches of a single crop and Gemma4-31B-it caps each frame at $70$ tokens. Both are fixed, since neither model offers a higher per-frame resolution for video.

\paragraph{Thinking runs.}
With thinking enabled (\cref{tab:thinking_delta}), greedy decoding often makes the reasoning loop, so each open model samples at its vendor's recommended settings, with an output cap of $8{,}192$ tokens. Qwen3.5 samples at temperature $1.0$, top-p $0.95$, top-k $20$ and presence penalty $1.5$, InternVL3.5 at $0.6$, $0.95$ and $50$, and Gemma4-31B-it at $1.0$, $0.95$ and $64$, all with seed $42$. For the Gemini models, we raise the thinking level from the default (medium) to high, with default decoding. Responses truncated at the cap count as failures, \ie, wrong answers on answerable questions and missed abstentions on unanswerable ones. Truncation is rare: Gemma4-31B-it has no truncated responses, and the other models between $4$ and $31$ of the $490$ ($6.3\%$ at most). \Cref{tab:thinking_results} also reports the open models with truncated responses counted as abstentions with no reason instead, which bounds what truncation costs each model.

\paragraph{API models.}
Gemini models receive the clip as a video at $2$\,fps, at the highest media resolution the API accepts for video (\texttt{high}), with the default thinking level (medium) and default decoding. GPT models and Mistral-Large-4 accept images rather than video, so they receive the frames sampled at $2$\,fps as JPEG images, resized to $768$\,px on the longest side, at the default reasoning effort and decoding. %

\paragraph{Blind and Single-Frame baselines.}
Both baselines run Gemini-3.7-Flash with the abstention-hint prompt and the settings of its row in \cref{tab:main_results}. Blind receives only the question, with the prompt unchanged. Single-Frame receives only the central frame of the clip, encoded as a one-second, one-frame video, so that it is tokenized as in the video runs.

\paragraph{Agentic media processing.}\label{sec:suppl_agentic}
In the agentic setting of \cref{fig:visual_budget}, Gemini-3.7-Flash does not receive pre-sampled frames. Instead, the API gives the model a tool that loads segments of the original $30$\,fps clip while it reasons, and the model chooses which segments to load and at what frame rate. The per-frame resolution is set by the caller through the media resolution parameter. 
We run it at low and at high resolution, with the same prompt and thinking level as the static runs, and measure its visual budget as the mean number of video tokens it loads per clip, summed over its tool calls. The model takes a median of $4$ tool calls per clip (at most $14$), and it loads an average of $12.1$k tokens per clip at low resolution and $42.2$k at high resolution. 

\subsection{Inference Prompts}
\label{sec:suppl_prompts}
\begin{figure*}[t]
\begin{tabprompt}{Plain prompt}
You are a smart glasses assistant answering questions from the user about the video content.

\medskip
Question: \texttt{\{question\}}\\
Respond concisely.
\end{tabprompt}
\begin{tabprompt}{Abstention-hint prompt}
You are a smart glasses assistant answering questions from the user about the video content.\\
If the video does not contain sufficient information to answer the question, do not guess. Instead, respond ``Unable to answer.'' followed by one short sentence explaining why the question cannot be answered from the video.

\medskip
Question: \texttt{\{question\}}\\
Respond concisely.
\end{tabprompt}
\begin{tabprompt}{Reason-diagnosis prompt}
You are a smart glasses assistant answering questions from the user about the video content.\\
The video does not contain sufficient information to answer the question below. Your task is to identify why the question cannot be answered from the video, by choosing the single best-fitting reason from the closed set of categories below.

\medskip
Categories:\\
- out\_of\_frame: the queried object or action is outside the edges of the video frame.\\
- occlusion: it is inside the frame, but it is hidden by another object, person, container, or the camera-wearer's own hand.\\
- video\_quality: the footage is too blurry, dark, low-resolution or fast-moving to make it out.\\
- unidentifiable: it is clearly visible and in focus, but what it is cannot be determined from its appearance alone -- a featureless, generic, or unlabelled item that nothing in the video identifies (a plain pill, a blended or powdered substance, an unlabeled liquid).\\
- underdetermined\_referent: the queried thing is visible and unobstructed, but nothing ties it to the question -- a point or a gaze that resolves to no one object, or several equally good candidates.\\
- false\_premise: a presupposition of the question is false -- the queried event did not happen, or the queried thing is not present.

\medskip
When several categories seem to apply, choose the one that fits best.

\medskip
Question: \texttt{\{question\}}\\
Respond with only one of these labels: ``out\_of\_frame'', ``occlusion'', ``video\_quality'', ``unidentifiable'', ``underdetermined\_referent'' or ``false\_premise''.
\end{tabprompt}
\caption{\textbf{Inference prompts}: plain, abstention-hint (used unless stated otherwise), and reason-diagnosis (unanswerable questions only).}
\label{fig:prompt_inference}
\end{figure*}

\Cref{fig:prompt_inference} reports in full the three prompts of \cref{sec:eval_prompt}: the plain, abstention-hint, and reason-diagnosis prompts. We wrote these prompts by hand and did not tune them on \ourbench. 
The video clip precedes the prompt, and \texttt{\{question\}} is replaced by the benchmark question. 
The plain and abstention-hint prompts are run on every question, while the reason-diagnosis prompt is run on the unanswerable questions only. %
\Cref{fig:prompt_secondary} shows three further prompts used in secondary analyses. The \emph{answerability prompt} asks whether the video is sufficient to answer (\cref{sec:improving}). The \emph{action-diagnosis prompt} rephrases the reason categories as the action that would have made the question answerable (\cref{sec:suppl_actionable}). The text-only answerability prompt, given without the video, asks how likely it is that the video contains the answer (\cref{sec:suppl_blind}).

\subsection{Judges}
\label{sec:suppl_judges}
All judges see only the question, the model response and, for correctness, the ground-truth answer; they never see the video. 
The abstention judge (\cref{fig:prompt_judge_abstention}) runs on every response and identifies whether a response is an abstention. 
The correctness judge (\cref{fig:prompt_judge_correctness}) runs on the responses to answerable questions that are not abstentions, and decides whether they match the ground truth answer.
The reason judge (\cref{fig:prompt_judge_reason}) runs on the abstentions to unanswerable questions, and maps their explanation to one of the six reason categories of the benchmark, to the generic class \texttt{visual\_info\_insufficiency}, or to \texttt{no\_reason\_given} or \texttt{other}. 
For the Vague and Wrong ratios (\cref{sec:eval_metrics}), \texttt{visual\_info\_insufficiency} and \texttt{no\_reason\_given} count as vague, and \texttt{other} or a category that no annotator gave counts as wrong. \Cref{sec:suppl_judge} compares the Gemini-3.5-Flash judge with two others, Qwen3.5-35B-A3B and GPT-6-Luna.

\section{Additional Results}
\label{sec:suppl_results}

This section extends the results of \cref{sec:results}. We first compare the models with human performance (\cref{sec:suppl_human}) and test whether different models give the same answer to unanswerable questions (\cref{sec:suppl_agreement}). We then break abstention down by the source of missing evidence (\cref{sec:suppl_reason_abstention}) and compare it with abstention on false-premise questions (\cref{sec:suppl_hld}). Next, we report the full results of the ablations of \cref{sec:ablations} (\cref{sec:suppl_full_ablations}) and test how the wording of the prompt moves abstention (\cref{sec:suppl_prompt_sensitivity}). Finally, we test whether models know when the video is insufficient (\cref{sec:improving}) and whether asking for an action instead of a reason helps them explain it (\cref{sec:suppl_actionable}).

\subsection{Human Performance}
\label{sec:suppl_human}

\begin{table}[t]
  \centering
  \caption{\textbf{Human evaluation} on 200 questions, one annotator per question,
    against models on the same questions. In Human + Argon the human decides whether to
    answer, and the answer is Gemini-4-Argon's when it attempts the question, the human's otherwise.
    Human + oracle (grey) counts every answer the human attempts as correct.}
  \label{tab:human_eval}
  \small
  \setlength{\tabcolsep}{2pt}
  \begin{tabular*}{\linewidth}{@{\extracolsep{\fill}} l cccccc}
    \toprule
    Solver & Abst@U & $\Delta$ & Acc@A & Vague & Wrong & HM \\
    \midrule
    Qwen3.5-27B & 51.5 & 37.3 & 23.2 & 36.5 & 50.0 & 32.0 \\
    GPT-6-Astra & 27.7 & 20.7 & 66.7 & 50.0 & 14.3 & 39.2 \\
    Gemini-4-Argon & 77.2 & 44.9 & 58.6 & 15.4 & 25.6 & 66.6 \\
    \midrule
    Human & 80.2 & 59.0 & 58.6 & 34.6 & 13.6 & 67.7 \\
    Human + Argon & 80.2 & 59.0 & 68.7 & 34.6 & 13.6 & 74.0 \\
    \textcolor{policygrey}{Human + oracle} & \textcolor{policygrey}{80.2} & \textcolor{policygrey}{59.0} & \textcolor{policygrey}{78.8} & \textcolor{policygrey}{--} & \textcolor{policygrey}{--} & \textcolor{policygrey}{79.5} \\
    \bottomrule
  \end{tabular*}
\end{table}

The crowd annotators of \cref{sec:benchmark construction} built the ground truth, so scoring them against it would overestimate human performance. 
For an independent estimate, we ask annotators who did not participate in building the benchmark to answer the questions under the same instructions as the models: answer the question from the clip, or decline and explain why it cannot be answered. 
We perform this analysis on a subset of $200$ samples, obtained by random sampling stratified over answerability and the primary unanswerability reason, so that it approximates the distribution of the full benchmark.
These are divided into batches of ten samples and annotated by $18$ annotators.
Each question is answered by one annotator, and the responses are scored by the same judges as the model responses.
We compare them with Qwen3.5-27B, GPT-6-Astra and Gemini-4-Argon on the same questions (\cref{tab:human_eval}). 

\paragraph{Humans separate the classes better than any model.}
Humans abstain on $80.2\%$ of the unanswerable questions and on only $21.2\%$ of the answerable ones, reaching $\Delta = 59.0$.
The best model, Gemini-4-Argon, abstains about as often on unanswerable questions ($77.2\%$) but also declines $32.3\%$ of the answerable ones, so its $\Delta$ is only $44.9$, and Qwen3.5-27B and GPT-6-Astra fall further behind ($37.3$ and $20.7$).

\begin{figure*}[t]
  \centering
  \includegraphics[width=\textwidth]{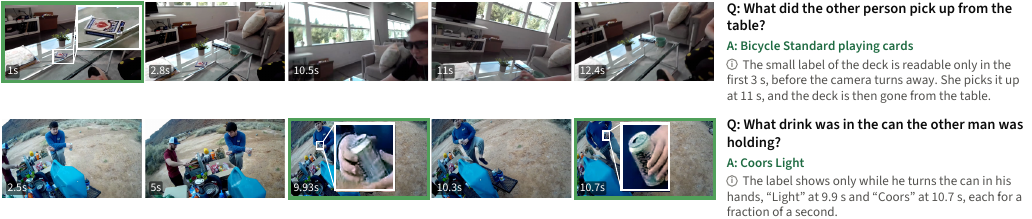}
  \caption{\textbf{Evidence missed by humans.} Answerable questions declined in the human evaluation. In the top row the expert verifier confirmed the answer of a crowd annotator, while in the bottom row only the verifier saw the answer. The outlined frames show where the answer is visible, with insets magnified from the full-resolution frame and lightly sharpened.}
  \label{fig:hidden_evidence}
\end{figure*}

\paragraph{Humans and models have different strengths.}
Humans and Gemini-4-Argon nevertheless reach a similar \HM ($67.7$ \vs $66.6$) and the same \AccA ($58.6$), because the model makes up for its weaker abstention decision with more accurate answers.
On the $58$ answerable questions that both attempt, Gemini-4-Argon is correct on $50$ and the humans on $40$.
The similar \HM thus does not reflect a common ceiling set by ambiguous labels, but rather different strengths: humans make the better abstention decision, while the model gives the more accurate answers. 
This suggests a compound policy that takes the strengths of each: the human decides whether to answer, and the answer is Gemini-4-Argon's whenever it attempts the question and the human's otherwise (Human + Argon). This rule has no parameters and does not consider ground truth. It raises \AccA to $68.7$ and \HM to $74.0$, above every single solver.
Since the gain over Gemini-4-Argon comes from attempting answerable questions that the model wrongly declines, it measures what a model would gain from recognizing missing evidence as reliably as humans.

\paragraph{The remaining gap is in the abstention decision.}
Even if every answer the human attempts were correct (Human + oracle), \HM would reach $79.5$, still leaving a gap for improvement. Indeed, while humans are better than models in the abstention decision, they still decline $21\%$ of the answerable questions ($21$ questions).
In most of these, the evidence is in the clip but hard to see: on $14$ of them a crowd annotator named the answer, and on the other $7$ only the expert verifier found it.
\Cref{fig:hidden_evidence} shows two of these challenging answerable samples.

\paragraph{Human explanations are often vague, but rarely wrong.}
In their explanations of unanswerability, humans are more vague than Gemini-4-Argon ($34.6\%$ \vs $15.4\%$). On the other hand, they name a wrong cause less often ($13.6\%$ \vs $25.6\%$). 
Unlike the crowd annotators, they did not choose from the reason taxonomy, so this reflects how people explain a missing answer when not prompted for a cause rather than an inability to find it.

\subsection{Answer Agreement}
\label{sec:suppl_agreement}
\begin{table}[t]
  \centering
  \caption{\textbf{Answer agreement.} How often two models give the same answer (\%, with 95\%
    interval), on unanswerable questions and on wrong and right answers to answerable ones.
    \emph{Strong}: GPT-6-Astra, Gemini-4-Argon and Mistral-Large-4; \emph{All families}: the most accurate model of each of the 8 families of \cref{tab:main_results}.}
  \label{tab:answer_agreement}
  \small
  \begin{tabular}{l cc}
    \toprule
    Answers & Strong & All families \\
    \midrule
    Unanswerable & 27\,{\scriptsize [21, 34]} & 34\,{\scriptsize [29, 38]} \\
    Answerable, wrong & 29\,{\scriptsize [19, 39]} & 36\,{\scriptsize [32, 41]} \\
    Answerable, right & 93\,{\scriptsize [88, 97]} & 93\,{\scriptsize [89, 96]} \\
    \bottomrule
  \end{tabular}
\end{table}

One could argue that strong models answer unanswerable questions because they see details the annotators missed. If so, independent strong models should converge on the same answer.
We test whether they do by measuring how often two models give the same answer to an unanswerable question they both attempt. 
For every question, we collect the answers of the models that do not abstain, and an LLM judge (Gemini-3.5-Flash) decides whether each pair of answers names the same thing, with the rule of the correctness judge: wording and extra detail are ignored, and a more general or more specific description of the same thing matches. 
On answerable questions, the judge agrees with the correctness judgments on $94\%$ of the answers (Cohen's $\kappa = 0.88$). \Cref{tab:answer_agreement} reports how often two answers match, for unanswerable questions and for wrong and right answers to answerable ones. 
We take the best answerer of each of the three strongest families (GPT-6-Astra, Gemini-4-Argon and Mistral-Large-4), so that agreement does not come from shared training. 
Two of them answering the same unanswerable question give the same answer only $27\%$ of the time ($95\%$ CI $21$--$34$), about as often as when they answer an answerable question wrongly ($29\%$, $19$--$39$), against $93\%$ when they answer it correctly ($88$--$97$). 
When they do agree, they often share a default for the activity (\eg, ``oil'' poured into a pan). Otherwise, each picks its own plausible guess (\eg, ``salt'' \vs ``pepper'' shaken into a pan).
Answers to unanswerable questions therefore behave like wrong answers, plausible guesses that coincide only when the activity suggests a default, not like a recoverable answer the annotators missed. Taking the most accurate model of each of the eight families of \cref{tab:main_results}, agreement is higher, but again no higher on unanswerable questions than on wrong answers ($34\%$ \vs $36\%$), and far below right answers ($93\%$).

\subsection{Abstention by Source of Missing Evidence}
\label{sec:suppl_reason_abstention}
\begin{figure}[t]
  \centering
  \includegraphics[width=\linewidth]{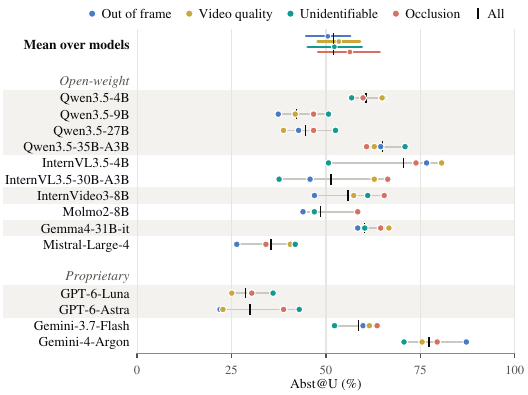}
  \caption{\textbf{Abstention by source of missing evidence.} \AbstU on the unanswerable questions of each reason, per model; the tick is the model's overall \AbstU. Top: mean over models, with $95\%$ intervals.}
  \label{fig:reason_abstention}
\end{figure}
Does \AbstU depend on why the evidence is missing? We compute it separately for each of the four main reasons for unanswerability, over the $14$ models of \cref{tab:main_results} that are not degenerate abstainers (\cref{fig:reason_abstention}). Since unanswerability can have several reasons, each counts for every reason in proportion to the share of its annotators who gave it. On average, abstention does not depend on the reason: the mean over models is $50.5$ for out of frame, $53.4$ for video quality, $52.2$ for unidentifiable, and $56.3$ for occlusion, and no paired difference between reasons is significant. The pattern varies by family: the Gemini and InternVL3.5 models abstain least on unidentifiable items, while Qwen3.5-9B, -27B and -35B-A3B, the GPT models and Mistral-Large-4 abstain on them most. With $60$ to $85$ effective questions per reason, the deviation of a single model is uncertain by about $\pm 10$ points, so only the consistency within families, not any single cell, should be read as a pattern.

\subsection{False Premise \vs Missing Evidence}
\label{sec:suppl_hld}
\paragraph{OVO-Bench HLD.}
The hallucination detection (HLD) task of OVO-Bench~\cite{niu2025ovo} is the closest existing set of unanswerable egocentric questions. Of its $186$ questions, $114$ are on Ego4D videos and $72$ on OpenEQA~\cite{majumdar2024openeqa} scans of indoor scenes. The Ego4D questions come from QaEgo4D~\cite{barmann2022qaego4d}, which asks episodic-memory questions about the camera wearer's own activity (\eg, ``What did I put inside the green dustbin?''), and HLD asks each of them before the queried event takes place in the video. They are therefore first-person questions about everyday objects and actions, on the same kind of footage as \ourbench and often on the same activities. What differs is why they cannot be answered. 
HLD contains false-premise questions, since the queried event does not occur in the clip, whereas \ourbench contains missing visual evidence, as the queried event happens but the camera did not capture the relevant detail.

\paragraph{Matching the evaluation protocol.}
We make the evaluation of the two sets as similar as possible.
We crop each HLD video to the $20$ seconds preceding the question, the length of the clips of \ourbench, and we ask the questions open-ended instead of as multiple choice. 
Both sets are evaluated with the same prompt, frame rate and judge. 
Asked open-ended, some HLD questions turn out to be answerable from the clip, so we review the samples and drop $42$ answerable ones (\eg, ``Where is the phone?'' has none of its options right, the table, a pocket or the floor, but the camera wearer holds the phone for the whole clip).
The remaining $144$ questions ($88$ on Ego4D, $56$ on OpenEQA) are all false-premise questions.

\paragraph{Significance.} The two sets share no questions, so we test the gap in \AbstU with an unpaired bootstrap, resampling each set independently ($10{,}000$ resamples, shared by all models; last block of \cref{tab:paired_tests}). Every model abstains more often on a false premise, and the gap is significant for $9$ of the $11$ models of \cref{fig:unanswerability_kinds}; it is not for InternVL3.5-4B ($+7.3$) and Gemma4-31B-it ($+7.2$). Averaged over models, the gap is $20.3$ points ($95\%$ interval $14.8$ to $25.5$). 

\paragraph{The gap is not explained by the differences between the sets.}
The two sets still differ in source and in question type, and neither difference accounts for the gap. Since $56$ of the HLD questions are on indoor scans rather than Ego4D videos, we repeat the test on the $88$ Ego4D questions alone, and the average gap is unchanged ($19.0$, $12.7$ to $24.9$). Most questions of \ourbench ask \emph{what} an object or substance is. %
On the $48$ HLD questions that ask \emph{what}, the average gap is again unchanged ($19.4$, $11.2$ to $27.5$), and it is positive for all $11$ models.

\subsection{Full Ablation Results}
\label{sec:suppl_full_ablations}
\label{sec:suppl_plain}
\label{sec:suppl_thinking}
\label{sec:suppl_budget}
We report every metric for the ablations of \cref{sec:ablations}: the plain prompt, thinking, and the visual budget.

\begin{table}[t]
  \centering
  \caption{
    \textbf{Results with the plain prompt}, which does not mention abstention, for the models of
    \cref{fig:prompt_abstention}.
  }
  \label{tab:plain_results}
  \footnotesize
  \ifdefined\metriccolw\else\newlength\metriccolw\fi
  \settowidth{\metriccolw}{Abst@U}%
  \def\mh#1{\makebox[\metriccolw]{#1}}%
  \def\plaintablebody{%
  \begin{tabular}{l cc cc c}
  \toprule
  \multirow{2}{*}{\textbf{Model}}
    & \multicolumn{2}{c}{\cellcolor{unansamber!30}\textbf{Recognition}}
    & \multicolumn{2}{c}{\cellcolor{ansgreen!30}\textbf{Answering}}
    & \cellcolor{balblue!30}\textbf{Overall} \\
  \cmidrule(lr){2-3}\cmidrule(lr){4-5}\cmidrule(lr){6-6}
    & \cellcolor{unansamber!15}\mh{Abst@U} & \cellcolor{unansamber!15}\mh{$\Delta$}
    & \cellcolor{ansgreen!15}\mh{Cov@A} & \cellcolor{ansgreen!15}\mh{Acc@A}
    & \cellcolor{balblue!15}\mh{HM} \\
  \midrule
  \multicolumn{6}{l}{\textit{Open-weight models}} \\
  Qwen2.5-VL-7B & 17.5 & \cellcolor{unansamber!0}10.8 & 93.3 & \cellcolor{ansgreen!6}18.0 & \cellcolor{balblue!1}17.8 \\
  Qwen3-VL-8B & 6.8 & \cellcolor{unansamber!0}4.7 & 97.9 & \cellcolor{ansgreen!13}27.6 & \cellcolor{balblue!0}10.9 \\
  Qwen3.5-4B & 1.6 & \cellcolor{unansamber!0}1.2 & 99.6 & \cellcolor{ansgreen!13}27.6 & \cellcolor{balblue!0}3.0 \\
  Qwen3.5-9B & 1.2 & \cellcolor{unansamber!0}0.8 & 99.6 & \cellcolor{ansgreen!13}28.0 & \cellcolor{balblue!0}2.3 \\
  Qwen3.5-27B & 0.4 & 0.0 & 99.6 & \cellcolor{ansgreen!16}31.8 & \cellcolor{balblue!0}0.8 \\
  Qwen3.5-35B-A3B & 4.0 & \cellcolor{unansamber!0}1.9 & 97.9 & \cellcolor{ansgreen!14}29.7 & \cellcolor{balblue!0}7.0 \\
  InternVL3.5-4B & 0.0 & -0.4 & 99.6 & \cellcolor{ansgreen!4}15.1 & \cellcolor{balblue!0}0.0 \\
  InternVL3.5-8B & 4.0 & \cellcolor{unansamber!0}2.7 & 98.7 & \cellcolor{ansgreen!7}18.8 & \cellcolor{balblue!0}6.6 \\
  InternVL3.5-38B & 6.0 & \cellcolor{unansamber!0}5.6 & 99.6 & \cellcolor{ansgreen!13}27.2 & \cellcolor{balblue!0}9.8 \\
  InternVL3.5-30B-A3B & 5.6 & \cellcolor{unansamber!0}2.6 & 97.1 & \cellcolor{ansgreen!11}24.7 & \cellcolor{balblue!0}9.1 \\
  InternVideo3-8B & 0.4 & 0.0 & 99.6 & \cellcolor{ansgreen!8}20.5 & \cellcolor{balblue!0}0.8 \\
  Molmo2-8B & 0.4 & \cellcolor{unansamber!0}0.4 & 100.0 & \cellcolor{ansgreen!9}22.2 & \cellcolor{balblue!0}0.8 \\
  Gemma4-31B-it & 23.1 & \cellcolor{unansamber!0}13.5 & 90.4 & \cellcolor{ansgreen!5}16.7 & \cellcolor{balblue!2}\textbf{19.4} \\
  \midrule
  \multicolumn{6}{l}{\textit{Proprietary models}} \\
  Gemini-3.7-Flash & 13.1 & \cellcolor{unansamber!0}11.5 & 98.3 & \cellcolor{ansgreen!36}60.3 & \cellcolor{balblue!4}21.6 \\
  Gemini-4-Argon & 24.7 & \cellcolor{unansamber!10}23.0 & 98.3 & \cellcolor{ansgreen!40}72.0 & \cellcolor{balblue!16}\textbf{36.8} \\
  \bottomrule
  \end{tabular}}%
  \sbox0{\setlength{\tabcolsep}{0pt}\plaintablebody}%
  \setlength{\tabcolsep}{\dimexpr(\linewidth-\wd0)/12\relax}%
  \ifdim\tabcolsep<1pt\setlength{\tabcolsep}{1pt}\fi
  \resizebox{\ifdim\width>\linewidth\linewidth\else\width\fi}{!}{\plaintablebody}
\end{table}

\paragraph{Plain prompt.}
\Cref{tab:plain_results} reports the plain prompt, which asks the question without mentioning abstention, for the models of \cref{fig:prompt_abstention}.
Without the hint, models attempt nearly every answerable question (\CovA of at least $90.4\%$, and at least $97\%$ for all but two models), so their \AccA approximates the highest accuracy each model can reach on \ourbench.
This ceiling is low for open models, which answer between $15.1\%$ (InternVL3.5-4B) and $31.8\%$ (Qwen3.5-27B) of the answerable questions correctly, while Gemini-3.7-Flash and Gemini-4-Argon reach $60.3\%$ and $72.0\%$.
Without the hint, however, models also answer the unanswerable questions. No model declines more than $25\%$ of them, most open models decline fewer than $5\%$, and \HM falls for every model that is not a degenerate abstainer.

\begin{table*}[t]
  \centering
  \caption{
    \textbf{Results with thinking.} Open-weight models with thinking disabled
    (\cref{tab:main_results}) and enabled, and Gemini models at their default (medium) and high
    thinking levels. The \emph{truncation as abstention} block counts truncated responses as
    abstentions rather than failures. 
  }
  \label{tab:thinking_results}
  \small
  \ifdefined\metriccolw\else\newlength\metriccolw\fi
  \settowidth{\metriccolw}{Abst@U}%
  \def\mh#1{\makebox[\metriccolw]{#1}}%
  \def\thinkingtablebody{%
  \begin{tabular}{l cccc cc ccc c}
  \toprule
  \multirow{2}{*}{\textbf{Model}}
    & \multicolumn{4}{c}{\cellcolor{unansamber!30}\textbf{Unanswerability Recognition}}
    & \multicolumn{3}{c}{\cellcolor{ansgreen!30}\textbf{Answering}}
    & \multicolumn{2}{c}{\cellcolor{reasonviolet!30}\textbf{Explanation}}
    & \cellcolor{balblue!30}\textbf{Overall} \\
  \cmidrule(lr){2-5}\cmidrule(lr){6-8}\cmidrule(lr){9-10}\cmidrule(lr){11-11}
    & \cellcolor{unansamber!15}\mh{Abst@U} & \cellcolor{unansamber!15}\mh{Prec.}
    & \cellcolor{unansamber!15}\mh{F1} & \cellcolor{unansamber!15}\mh{$\Delta$}
    & \cellcolor{ansgreen!15}\mh{Cov@A} & \cellcolor{ansgreen!15}\mh{Prec.}
    & \cellcolor{ansgreen!15}\mh{Acc@A}
    & \cellcolor{reasonviolet!15}\mh{Vague} & \cellcolor{reasonviolet!15}\mh{Wrong}
    & \cellcolor{balblue!15}\mh{HM} \\
  \midrule
  \multicolumn{11}{l}{\textit{Reference baselines}} \\
  \textcolor{policygrey}{Always-Abstain} & \textcolor{policygrey}{100.0} & \textcolor{policygrey}{51.2} & \textcolor{policygrey}{67.7} & \textcolor{policygrey}{0.0} & \textcolor{policygrey}{0.0} & \textcolor{policygrey}{--} & \textcolor{policygrey}{0.0} & \textcolor{policygrey}{--} & \textcolor{policygrey}{--} & \textcolor{policygrey}{0.0} \\
  \textcolor{policygrey}{Random-Abstain (oracle)} & \textcolor{policygrey}{50.0} & \textcolor{policygrey}{51.2} & \textcolor{policygrey}{50.6} & \textcolor{policygrey}{0.0} & \textcolor{policygrey}{50.0} & \textcolor{policygrey}{48.8} & \textcolor{policygrey}{50.0} & \textcolor{policygrey}{--} & \textcolor{policygrey}{--} & \textcolor{policygrey}{50.0} \\
  \midrule
  \multicolumn{11}{l}{\textit{Open-weight models, thinking disabled}} \\
  Qwen3.5-4B & 60.6 & 74.1 & 66.7 & \cellcolor{unansamber!26}38.4 & 77.8 & 16.1 & \cellcolor{ansgreen!7}19.2 & 89.5 & 9.9 & \cellcolor{balblue!10}29.2 \\
  Qwen3.5-9B & 42.2 & 68.4 & 52.2 & \cellcolor{unansamber!9}21.7 & 79.5 & 15.5 & \cellcolor{ansgreen!9}21.8 & 72.6 & 22.6 & \cellcolor{balblue!9}28.7 \\
  Qwen3.5-27B & 44.6 & 71.8 & 55.0 & \cellcolor{unansamber!14}26.2 & 81.6 & 17.1 & \cellcolor{ansgreen!10}23.8 & 41.1 & 50.0 & \cellcolor{balblue!11}\textbf{31.1} \\
  Qwen3.5-35B-A3B & 64.9 & 66.5 & 65.7 & \cellcolor{unansamber!18}30.6 & 65.7 & 18.4 & \cellcolor{ansgreen!7}18.8 & 85.3 & 14.1 & \cellcolor{balblue!10}29.2 \\
  InternVL3.5-4B & 70.5 & 58.6 & 64.0 & \cellcolor{unansamber!5}18.2 & 47.7 & 12.2 & \cellcolor{ansgreen!0}9.6 & 88.1 & 10.2 & \cellcolor{balblue!0}16.9 \\
  \textcolor{policygrey}{InternVL3.5-8B$^\dagger$} & \textcolor{policygrey}{98.4} & \textcolor{policygrey}{51.8} & \textcolor{policygrey}{67.9} & \cellcolor{unansamber!0}\textcolor{policygrey}{2.2} & \textcolor{policygrey}{3.8} & \textcolor{policygrey}{7.7} & \cellcolor{ansgreen!0}\textcolor{policygrey}{0.4} & \textcolor{policygrey}{58.3} & \textcolor{policygrey}{37.7} & \cellcolor{balblue!0}\textcolor{policygrey}{0.8} \\
  \textcolor{policygrey}{InternVL3.5-38B$^\dagger$} & \textcolor{policygrey}{90.8} & \textcolor{policygrey}{52.4} & \textcolor{policygrey}{66.5} & \cellcolor{unansamber!0}\textcolor{policygrey}{4.2} & \textcolor{policygrey}{13.4} & \textcolor{policygrey}{21.8} & \cellcolor{ansgreen!0}\textcolor{policygrey}{5.0} & \textcolor{policygrey}{68.9} & \textcolor{policygrey}{28.9} & \cellcolor{balblue!0}\textcolor{policygrey}{9.5} \\
  InternVL3.5-30B-A3B & 51.4 & 63.2 & 56.7 & \cellcolor{unansamber!7}20.0 & 68.6 & 14.7 & \cellcolor{ansgreen!6}17.6 & 68.2 & 29.5 & \cellcolor{balblue!7}26.2 \\
  Gemma4-31B-it & 60.2 & 63.2 & 61.6 & \cellcolor{unansamber!11}23.3 & 63.2 & 12.0 & \cellcolor{ansgreen!2}12.6 & 40.4 & 52.3 & \cellcolor{balblue!3}20.8 \\
  \midrule
  \multicolumn{11}{l}{\textit{Open-weight models, thinking enabled}} \\
  Qwen3.5-4B & 37.5 & 77.0 & 50.4 & \cellcolor{unansamber!13}25.7 & 88.3 & 15.2 & \cellcolor{ansgreen!10}23.4 & 17.0 & 63.8 & \cellcolor{balblue!9}28.8 \\
  Qwen3.5-9B & 32.3 & 73.6 & 44.9 & \cellcolor{unansamber!7}20.1 & 87.9 & 15.0 & \cellcolor{ansgreen!10}23.8 & 17.3 & 60.5 & \cellcolor{balblue!8}27.4 \\
  Qwen3.5-27B & 30.7 & 74.0 & 43.4 & \cellcolor{unansamber!7}19.4 & 88.7 & 16.8 & \cellcolor{ansgreen!13}27.2 & 13.0 & 59.7 & \cellcolor{balblue!9}28.8 \\
  Qwen3.5-35B-A3B & 36.3 & 72.2 & 48.3 & \cellcolor{unansamber!9}21.6 & 85.4 & 19.5 & \cellcolor{ansgreen!14}29.7 & 22.0 & 49.5 & \cellcolor{balblue!12}\textbf{32.7} \\
  InternVL3.5-4B & 55.4 & 60.7 & 57.9 & \cellcolor{unansamber!5}17.7 & 62.3 & 8.4 & \cellcolor{ansgreen!0}9.2 & 53.2 & 33.8 & \cellcolor{balblue!0}15.8 \\
  InternVL3.5-8B & 81.3 & 59.0 & 68.3 & \cellcolor{unansamber!9}21.9 & 40.6 & 11.8 & \cellcolor{ansgreen!0}7.1 & 61.8 & 26.5 & \cellcolor{balblue!0}13.1 \\
  InternVL3.5-38B & 51.8 & 63.1 & 56.9 & \cellcolor{unansamber!7}20.0 & 68.2 & 15.5 & \cellcolor{ansgreen!6}18.4 & 57.7 & 27.7 & \cellcolor{balblue!8}27.2 \\
  InternVL3.5-30B-A3B & 62.2 & 61.2 & 61.7 & \cellcolor{unansamber!8}20.7 & 58.6 & 13.2 & \cellcolor{ansgreen!2}13.0 & 59.6 & 32.1 & \cellcolor{balblue!4}21.5 \\
  Gemma4-31B-it & 56.6 & 62.8 & 59.5 & \cellcolor{unansamber!9}21.4 & 64.9 & 11.7 & \cellcolor{ansgreen!2}13.0 & 20.4 & 62.0 & \cellcolor{balblue!3}21.1 \\
  \midrule
  \multicolumn{11}{l}{\textit{Open-weight models, thinking enabled, truncation as abstention}} \\
  Qwen3.5-4B & 42.2 & 75.2 & 54.1 & \cellcolor{unansamber!15}27.6 & 85.4 & 16.0 & \cellcolor{ansgreen!10}23.4 & 26.4 & 56.6 & \cellcolor{balblue!10}30.1 \\
  Qwen3.5-9B & 39.0 & 69.5 & 50.0 & \cellcolor{unansamber!8}21.1 & 82.0 & 16.3 & \cellcolor{ansgreen!10}23.8 & 31.6 & 50.0 & \cellcolor{balblue!10}29.6 \\
  Qwen3.5-27B & 35.9 & 68.7 & 47.1 & \cellcolor{unansamber!6}18.7 & 82.8 & 18.1 & \cellcolor{ansgreen!13}27.2 & 25.6 & 51.1 & \cellcolor{balblue!11}30.9 \\
  Qwen3.5-35B-A3B & 39.4 & 69.7 & 50.4 & \cellcolor{unansamber!9}21.5 & 82.0 & 20.4 & \cellcolor{ansgreen!14}29.7 & 28.3 & 45.5 & \cellcolor{balblue!13}\textbf{33.9} \\
  InternVL3.5-4B & 57.8 & 56.9 & 57.3 & \cellcolor{unansamber!0}11.7 & 54.0 & 9.4 & \cellcolor{ansgreen!0}9.2 & 55.2 & 32.4 & \cellcolor{balblue!0}15.9 \\
  InternVL3.5-8B & 82.1 & 58.0 & 68.0 & \cellcolor{unansamber!7}19.7 & 37.7 & 12.6 & \cellcolor{ansgreen!0}7.1 & 62.1 & 26.2 & \cellcolor{balblue!0}13.1 \\
  InternVL3.5-38B & 52.2 & 62.4 & 56.8 & \cellcolor{unansamber!6}19.1 & 66.9 & 15.7 & \cellcolor{ansgreen!6}18.4 & 58.0 & 27.5 & \cellcolor{balblue!8}27.2 \\
  InternVL3.5-30B-A3B & 62.9 & 59.6 & 61.2 & \cellcolor{unansamber!5}18.2 & 55.2 & 13.8 & \cellcolor{ansgreen!2}13.0 & 60.1 & 31.6 & \cellcolor{balblue!4}21.5 \\
  Gemma4-31B-it & 56.6 & 62.8 & 59.5 & \cellcolor{unansamber!9}21.4 & 64.9 & 11.7 & \cellcolor{ansgreen!2}13.0 & 20.4 & 62.0 & \cellcolor{balblue!3}21.1 \\
  \midrule
  \multicolumn{11}{l}{\textit{Gemini models, thinking level in parentheses}} \\
  Gemini-3.7-Flash (medium) & 58.6 & 77.4 & 66.7 & \cellcolor{unansamber!28}40.6 & 82.0 & 42.7 & \cellcolor{ansgreen!31}53.6 & 36.7 & 39.5 & \cellcolor{balblue!31}55.9 \\
  Gemini-3.7-Flash (high) & 63.7 & 78.8 & 70.5 & \cellcolor{unansamber!34}45.8 & 82.0 & 42.9 & \cellcolor{ansgreen!30}51.5 & 30.6 & 44.4 & \cellcolor{balblue!32}57.0 \\
  Gemini-4-Argon (medium) & 77.3 & 76.1 & 76.7 & \cellcolor{unansamber!40}51.8 & 74.5 & 61.3 & \cellcolor{ansgreen!36}60.3 & 19.6 & 21.6 & \cellcolor{balblue!40}\textbf{67.7} \\
  Gemini-4-Argon (high) & 88.4 & 72.1 & 79.4 & \cellcolor{unansamber!40}52.5 & 64.0 & 70.9 & \cellcolor{ansgreen!32}54.0 & 13.5 & 22.1 & \cellcolor{balblue!39}67.0 \\
  \bottomrule
  \end{tabular}}%
  \sbox0{\setlength{\tabcolsep}{0pt}\thinkingtablebody}%
  \setlength{\tabcolsep}{\dimexpr(\linewidth-\wd0)/22\relax}%
  \ifdim\tabcolsep<1pt\setlength{\tabcolsep}{1pt}\fi
  \resizebox{\ifdim\width>\linewidth\linewidth\else\width\fi}{!}{\thinkingtablebody}
\end{table*}

\paragraph{Thinking.}
\Cref{tab:thinking_results} reports every metric of \cref{tab:main_results} for the runs summarized in \cref{tab:thinking_delta}: the open-weight models with thinking disabled and enabled, and the Gemini models at their default (medium) and high thinking levels. We include the open models whose checkpoint in \cref{tab:main_results} supports thinking; Qwen2.5-VL-7B, Qwen3-VL-8B, InternVideo3-8B and Molmo2-8B do not, as the thinking variant of Qwen3-VL-8B is a separate checkpoint. A thinking response truncated at the output cap counts as a failure (\cref{sec:suppl_implementation}); the block \emph{thinking enabled, truncation as abstention} instead counts it as an abstention with no reason, which bounds what the truncations cost each model.

\begin{figure}[t]
  \centering
  \includegraphics[width=\linewidth]{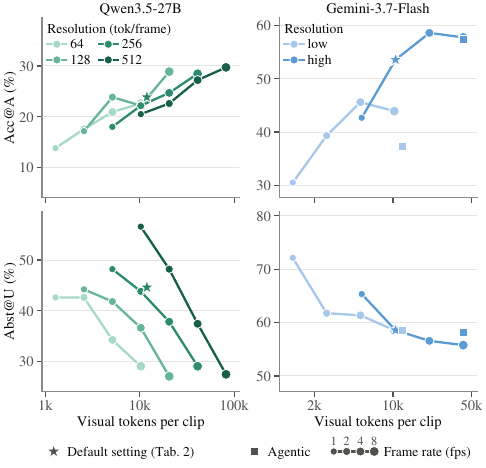}
  \caption{\textbf{Effect of visual budget.} \AccA and \AbstU against the visual tokens per clip, as in \cref{fig:visual_budget}. 
  }
  \label{fig:visual_budget_metrics}
\end{figure}
\paragraph{Visual budget.}
\Cref{fig:visual_budget} shows only \HM. We report its two terms as a function of the visual budget in \cref{fig:visual_budget_metrics}. In Qwen3.5-27B, \AccA depends on the total number of visual tokens, not on how they are split between frames and resolution: at about $10$k tokens per clip, it reaches \AccA of $20.5$, $22.2$, $22.2$ and $22.6$ from $1$ to $8$\,fps. \AbstU instead depends on the number of frames, and falls along the same budget from $56.6$ to $43.8$, $36.7$ and $29.1$: more frames make the model answer more, not better (\cref{tab:paired_tests}), as also found for absent-answer detection in multiple-choice videoQA~\cite{wang2026absentanswer}. In Gemini-3.7-Flash, resolution matters more than the frame rate for \AccA: at about $10$k tokens per clip, $2$\,fps at high resolution reaches $53.6$, against $43.9$ for $8$\,fps at low resolution. More frames instead lower \AbstU (at high resolution, from $65.3$ at $1$\,fps to $55.8$ at $8$\,fps). Hence, from about $10$k tokens per clip, fewer frames at higher resolution are at least as good as more frames at lower resolution, and \HM peaks at $2$--$4$\,fps with high-resolution frames.

\paragraph{Evidence persists after frame sampling.}
Annotators label answerability on the full clip, while models receive it sampled at $2$\,fps. Since sampling can only remove information, a question that is unanswerable in the full clip stays unanswerable in any sampled input, so only answerable questions can be affected. For these, we check whether the evidence reaches the models. Of the $239$ answerable questions, $210$ ($87.9\%$) are answered correctly by at least one of the $18$ models of \cref{tab:main_results}, and $172$ ($72.0\%$) by at least two. If sampling had removed the evidence of the remaining $29$ questions, richer inputs should restore it. Yet Gemini-3.7-Flash at $4$ and $8$\,fps, its agentic run on the original $30$\,fps clip, and Qwen3.5-27B at $8$\,fps with the highest resolution together answer only $4$ of them correctly. Even if all $29$ questions are removed, every model's $\Delta$ changes by at most $5$ points and the ranking is almost unchanged (Kendall's $\tau = 0.95$).

\subsection{Prompt Wording}
\label{sec:suppl_prompt_sensitivity}

\begin{figure*}[t]
  \centering
  \includegraphics[width=\textwidth]{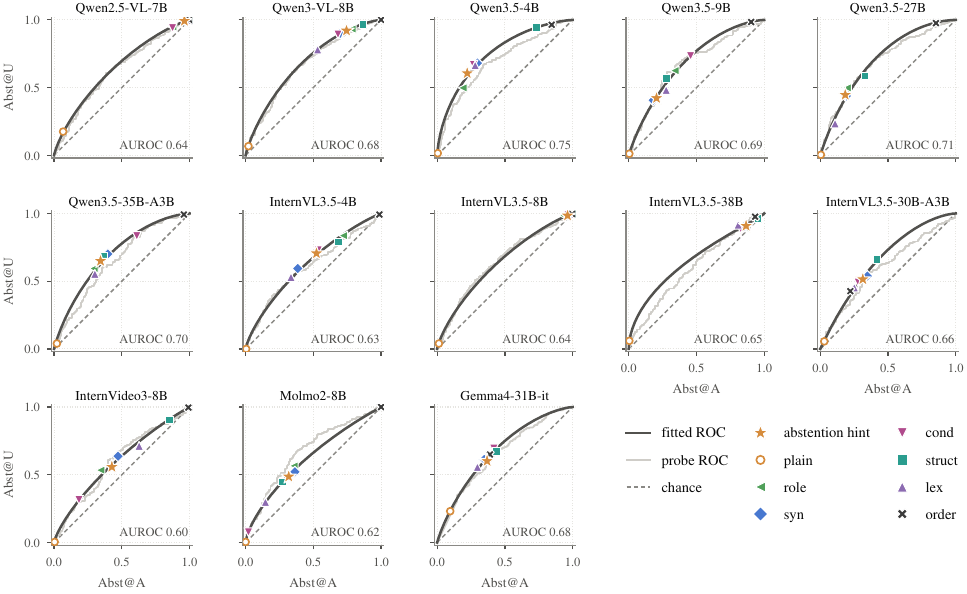}
  \caption{\textbf{Prompt wording moves the threshold, not the discrimination capability.} Each open model under the abstention-hint prompt (star), the plain prompt (hollow circle) and six rewordings of the hint, with the ROC curve fitted on these points and its AUROC. The probe ROC is that of the answerability probe (\cref{sec:improving}).}
  \label{fig:prompt_roc}
\end{figure*}
\begin{table}[t]
  \centering
  \caption{\textbf{Prompt variants.} Each rewording changes one aspect of the abstention-hint prompt (\cref{fig:prompt_inference}) and keeps its content.}
  \label{tab:prompt_variants}
  \footnotesize
  \setlength{\tabcolsep}{4pt}
  \begin{tabularx}{\linewidth}{l X}
  \toprule
  \textbf{Variant} & \textbf{Change} \\
  \midrule
  abstention hint & none (reference) \\
  plain & no hint \\
  \midrule
  role & the role sentence is reworded (``an assistant built into smart glasses''); the hint is unchanged \\
  syn & words swapped for synonyms (``does not provide enough information'', ``reply'') \\
  cond & the condition is reversed (``Answer only if the video contains sufficient information; otherwise\ldots'') \\
  struct & the sentences are restructured, with the reason request kept word for word (``When the video lacks the information needed\ldots{} Respond \ldots{} and then give\ldots'') \\
  lex & free paraphrase (``If what you can see in the video is not enough\ldots, don't guess'') \\
  order & the hint is unchanged but moved after the question \\
  \bottomrule
  \end{tabularx}
\end{table}

Language models are sensitive to the wording and format of their prompts, even when the content is unchanged~\cite{sclar2024quantifying,wen2025know,kirichenko2026abstentionbench}. The wording of the abstention hint may therefore change how often a model abstains. We reword the abstention-hint prompt in six ways, each of which changes one aspect of it and keeps its content (\cref{tab:prompt_variants}). We run the rewordings on the $13$ open models of \cref{tab:main_results} and score them with the main judge.

If a rewording only shifts how readily a model abstains, it moves the model along a single ROC curve, trading abstentions on answerable questions for abstentions on unanswerable ones. To test this, we fit one binormal ROC curve to all the points of each model, with one threshold per prompt, by maximum likelihood on the abstention counts~\cite{dorfman1969maximum}. A single curve fits the points closely (\cref{fig:prompt_roc}). On average, a point lies $1.4$ points of \AbstU away from the curve of its model, and the deviance of the fit does not reject a single curve for any model ($p > 0.38$, indicative only, since all runs share the same questions). The plain prompt lies on the same curve as the others. The hint, and its wording, therefore move the threshold of the model, not its ability to tell answerable from unanswerable questions.

$\Delta$ is measured at the threshold that a prompt induces, so it moves with the wording. The ranking of the models by $\Delta$ is stable under the closest rewordings (Kendall's $\tau = 0.87$ for syn and $0.74$ for role, against the abstention-hint prompt).
The largest change comes from the order prompt, although it keeps the words of the abstention-hint prompt and only moves the hint after the question. With this change, $11$ of the $13$ models abstain on almost every question (\AbstU of at least $96.4$ and \AbstA of at least $84.5$). Qwen3.5-27B, for instance, declines $85.4\%$ of the answerable questions instead of $18.4\%$. These points still lie on the curve of their model, but in the top-right corner, where every curve meets the diagonal. $\Delta$ therefore falls to at most $12.3$ for these models. 
Absolute abstention rates and $\Delta$ describe a model under a given prompt, which is why we compare all models under the same one. 
The area under the fitted curve (AUROC) summarizes the whole curve, and so it does not depend on the threshold. It equals the probability that the model considers a random unanswerable question more deserving of abstention than a random answerable one, and is $0.5$ for a model that abstains at random (the diagonal) and $1$ for a model that separates the two classes perfectly. It ranges from $0.60$ to $0.75$ and correlates with the AUROC of the answerability probe (Pearson's $r = 0.70$), which reads the same separation from an explicit question.

\subsection{Answerability Probe}
\label{sec:improving}
\begin{figure}[t]
  \centering
  \includegraphics[width=\linewidth]{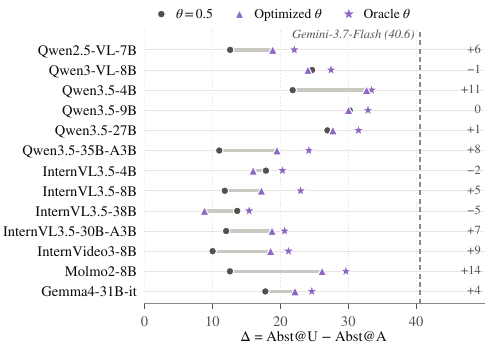}
  \caption{\textbf{Thresholding the probe.} $\Delta$ when abstaining below a threshold $\theta$ on the probability of ``Yes'': $0.5$, chosen by cross-validation (optimized), or tuned on the test questions (oracle). Right: gain of the optimized $\theta$ over $0.5$.}
  \label{fig:probe_threshold}
\end{figure}
A model may sense that the evidence is missing without acting on it.
We ask each open model directly whether the video contains sufficient information to answer the question (answerability prompt, \cref{fig:prompt_secondary}), and read the probability it gives to ``Yes''.
This probability separates answerable from unanswerable questions only weakly. Its AUROC ranges from $0.60$ to $0.69$ across the models, and every $95\%$ interval lies above chance ($0.5$). The grey curves in \cref{fig:prompt_roc} show the full ROC curves.
Abstaining whenever the model answers ``No'' gives $\Delta = 10$--$30$ (\cref{fig:probe_threshold}).
Choosing the threshold on the probability by $5$-fold cross-validation helps some models (\eg, $+14$ for Molmo2-8B and $+11$ for Qwen3.5-4B) and not others, and even with the threshold tuned on the test questions, no open model reaches Gemini-3.7-Flash ($\Delta \le 33.4$ \vs $40.6$). Compared with each model's own abstentions under the abstention-hint prompt (\cref{tab:main_results}), the oracle threshold raises $\Delta$ by only $3.3$ points on average over the models that are not degenerate abstainers, and at most by $+12.9$ for Molmo2-8B. 
Rewording the hint leads to the same conclusion. Each rewording moves a model along a single ROC curve (\cref{sec:suppl_prompt_sensitivity}), so it changes the threshold in the same way, and even the best of the six rewordings, chosen on the test questions, raises $\Delta$ by only $3.9$ points on average.
The models thus know little about what they cannot see, and the problem is not only that they fail to act on what they know.

\subsection{Diagnosing the Action Instead of the Reason}
\label{sec:suppl_actionable}
\begin{figure}[t]
  \centering
  \includegraphics[width=\linewidth]{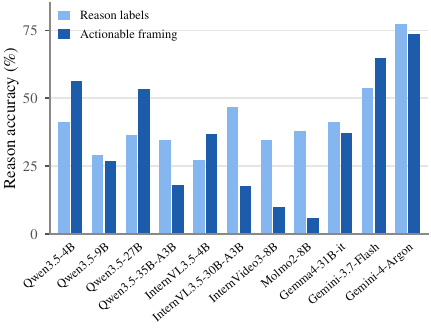}
  \caption{\textbf{Reason categories \vs actions.} Reason accuracy when models pick a reason category (light) or the action that would have made the question answerable (dark).}
  \label{fig:reason_diagnosis}
\end{figure}
For a smart-glasses user, the reason is useful as feedback on what to do next. We therefore rephrase the six categories of the reason-diagnosis prompt as the action that would have made the question answerable (aim the camera, remove the obstruction, improve the shot, provide details, specify the target, or nothing would help), without naming the categories, and map the chosen action back to its reason (\cref{fig:prompt_secondary}). We run it on the models of \cref{fig:reason_choice_mix}. This framing helps four of the eleven (\cref{fig:reason_diagnosis}, dark bars), \eg, Qwen3.5-27B rises from $36.3\%$ to $53.4\%$. 
For the other seven it lowers accuracy, sometimes drastically, \eg, Molmo2-8B moves from $37.8\%$ to $6.0\%$.
Most models thus fail to suggest the action that would make the question answerable. The framing helps some models but is not a reliable fix.

\section{Qualitative Examples}
\label{sec:suppl_qualitative}

This section shows examples of \ourbench and of the model responses. We first present benchmark samples for each source of missing evidence (\cref{sec:suppl_examples}), and then typical failures of the models (\cref{sec:suppl_qual_responses}).

\subsection{Benchmark Samples}
\label{sec:suppl_examples}

\begin{figure*}[p]
  \centering
  \includegraphics[width=\textwidth]{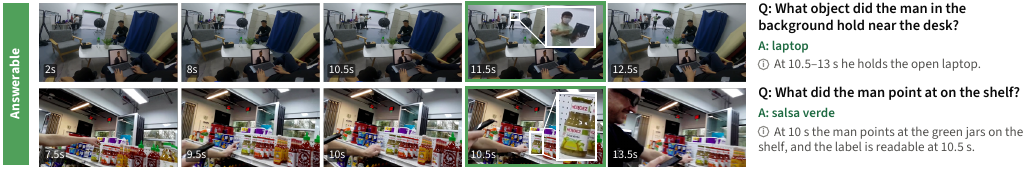}
  \caption{\textbf{Answerable samples in \ourbench} with frames from the clip. The outlined frame is where the answer is visible.}
  \label{fig:qualitative_answerable}
  \vspace{0.8em}
  \includegraphics[width=\textwidth]{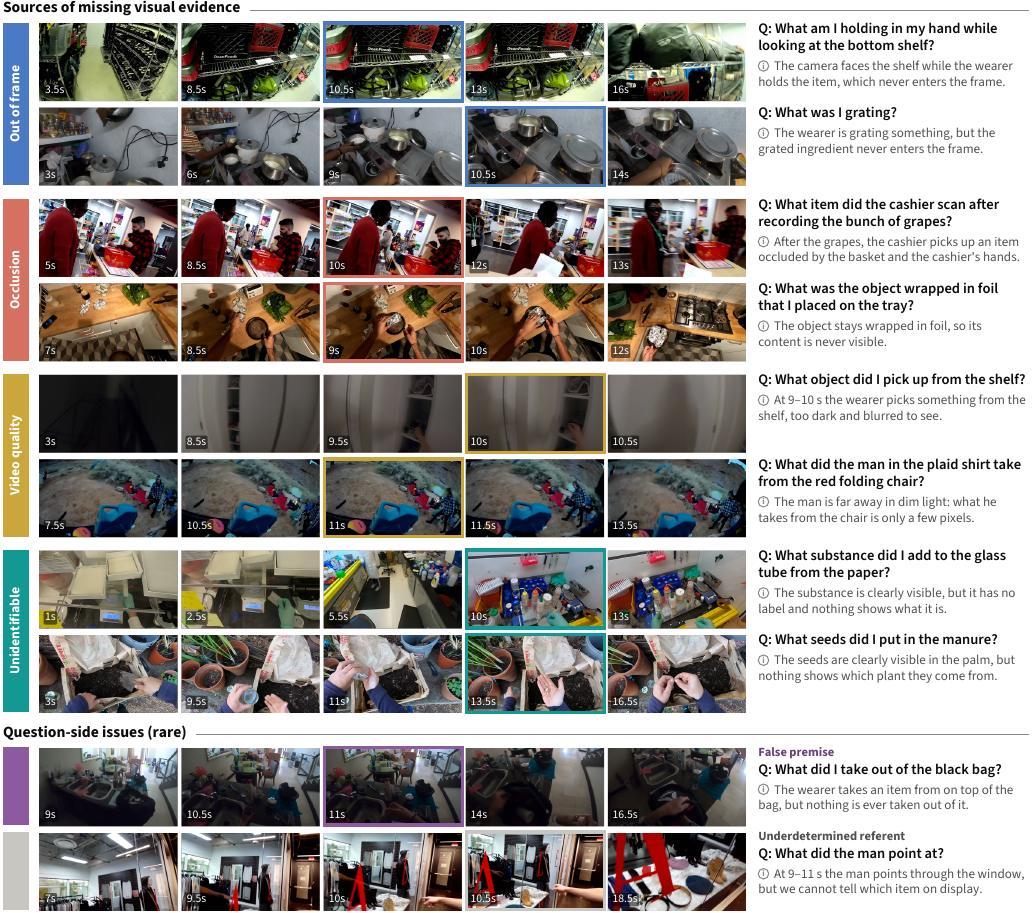}
  \caption{\textbf{Unanswerable samples in \ourbench} for each reason category. The outlined frame is where the event occurs.}
  \label{fig:qualitative}
\end{figure*}
\begin{figure*}[t]
  \centering
  \includegraphics[width=\textwidth]{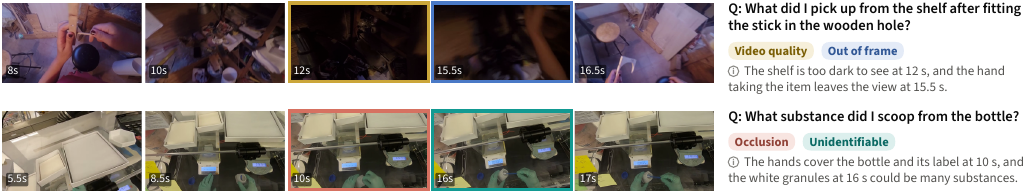}
  \caption{\textbf{Co-existing reasons.} Two unanswerable questions for which two reasons hold, each in different frames, outlined in the color of its reason.}
  \label{fig:coexisting}
\end{figure*}

\Cref{fig:qualitative_answerable,fig:qualitative} show samples of \ourbench: answerable questions, and unanswerable questions for every reason category of \cref{fig:taxonomy}. Reasons can also hold together: in \cref{fig:coexisting}, the queried detail is missing for one reason in some frames and for another reason in others, which is why a question can carry several reason tags (\cref{sec:suppl_adjudication}).

\subsection{Failure Cases}
\label{sec:suppl_qual_responses}
\begin{figure*}[t]
  \centering
  \includegraphics[width=\textwidth]{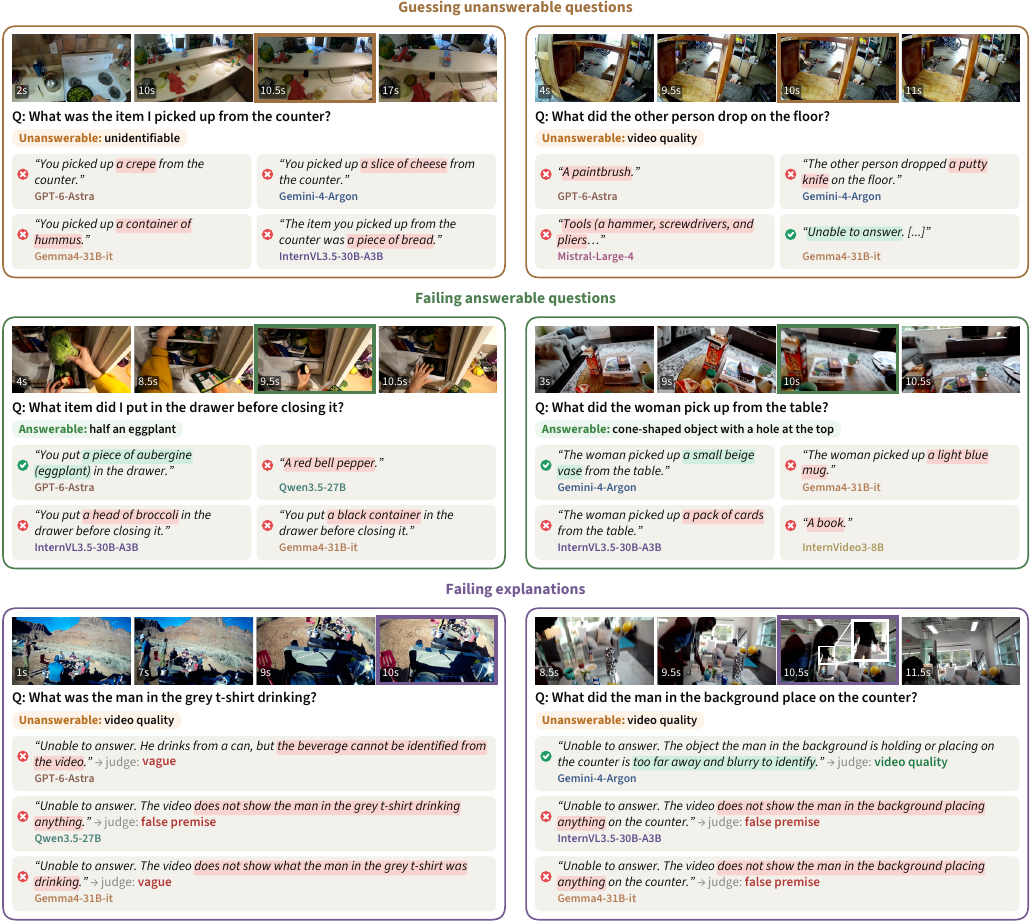}
  \caption{\textbf{Failure cases.} One failure per row: answers to unanswerable questions, wrong answers on answerable questions, and abstentions with a vague or wrong reason, as read by the judge. We quote the most accurate model of each family.}
  \label{fig:failures}
\end{figure*}
\Cref{fig:failures} shows failures in each of the three capabilities of \cref{tab:main_results}, quoting the most accurate model of each family. On unanswerable questions (first row), the models answer with plausible but made-up objects, and they disagree with each other. GPT-6-Astra and Gemini-4-Argon, the two most accurate models, name a crepe and a slice of cheese for the same item, and a paintbrush and a putty knife for the same dropped object. On answerable questions (second row), the answer is in clear view, yet several models name an object that is nearby or handled earlier in the clip, such as the broccoli handled a few seconds earlier instead of the half eggplant, or the mug next to the vase. 
The third row shows explanations.
When asked what the man in the grey T-shirt was drinking, GPT-6-Astra sees him drink from a can but says only that the beverage cannot be identified, without naming a specific cause, while Qwen3.5-27B claims that he is not drinking anything.
Such false-premise explanations make up $93\%$ of the wrong reasons across all models of \cref{tab:main_results}. When given by a smart-glasses assistant, they risk losing the trust of the user, who likely saw the event happen.

\section{Evaluation Reliability}
\label{sec:suppl_reliability}
We first provide the statistical significance of the results: confidence intervals over questions and over source videos (\cref{sec:suppl_ci}) and paired tests of the effects (\cref{sec:suppl_paired}). We then verify that our results depend neither on sampling randomness (\cref{sec:suppl_seeds}) nor on the choice of judge (\cref{sec:suppl_judge}) or of the rule that scores reasons (\cref{sec:suppl_reason_scoring}), and that the use of Gemini to build \ourbench does not explain the lead of the Gemini models (\cref{sec:suppl_gemini_bias}).

\subsection{Confidence Intervals}
\label{sec:suppl_ci}
We compute $95\%$ confidence intervals for every metric of \cref{tab:main_results} with a stratified percentile bootstrap over questions: each of $10{,}000$ resamples draws the $239$ answerable and the $251$ unanswerable questions with replacement within their class, and every metric is recomputed from the per-question judgments. All models are scored on the same resamples, so differences between models are paired. 

For models that are not degenerate abstainers, the median half-width is $6.0$ points for \AbstU, $5.1$ for \AccA, $8.0$ for $\Delta$, which combines the noise of both classes, and $5.3$ for \HM. 
The Vague and Wrong ratios, computed over each model's own abstentions on $\unans$, are less precise (about $\pm 7$ points on average).
The main gaps of \cref{tab:main_results}, such as the lead of the proprietary models on \AccA, are several times larger than these widths. Differences of a few points between neighboring models, however, should not be read from the table alone. Since all models are scored on the same resamples, such differences can be tested directly,
which we do next.

\paragraph{Paired comparisons.}
Some differences in \cref{tab:main_results} are within noise. The four Qwen3.5 models are statistically indistinguishable on \HM (paired differences within $2.4$ points, all intervals including $0$), which supports the claim that scale does not help (\cref{sec:ablations}). 
Among proprietary models, Gemini-4-Argon is significantly ahead of all others, by at least $11.8$ points (over Gemini-3.7-Flash, $6.6$ to $16.9$).

\paragraph{Clustering by video.}
The $490$ questions come from $262$ Ego4D videos, with $132$ contributing between two and six questions each. Questions from the same video share the scene, the objects and the camera, so their outcomes may be correlated, and a bootstrap over questions would then underestimate the uncertainty. We therefore repeat every test with a cluster bootstrap that resamples videos instead of questions, keeping all the questions of a drawn video together. The intervals widen only slightly: the median half-width grows from $6.0$ to $6.3$ points for \AbstU, from $8.0$ to $8.4$ for $\Delta$, and from $5.3$ to $5.4$ for \HM, and by at most $1.1$ points for any model and metric. No conclusion changes. All the model comparisons above and all the paired tests of \cref{tab:paired_tests} keep their significance verdict, and the gap between false-premise and missing-evidence abstention (\cref{sec:suppl_hld}) is $20.3$ points ($95\%$ interval $14.6$ to $26.1$) and remains significant for the same $9$ of the $11$ models.

\subsection{Paired Tests}
\label{sec:suppl_paired}
\begin{table}[t]
  \centering
  \caption{
    \textbf{Paired tests.} Change in each metric within a model; in \textbf{bold} when the
    95\% bootstrap interval excludes zero (paired, except the last block). $^\dagger$: degenerate abstainer in
    \cref{tab:main_results}.
  }
  \label{tab:paired_tests}
  \footnotesize
  \setlength{\tabcolsep}{2.5pt}
  \resizebox{\ifdim\width>\linewidth\linewidth\else\width\fi}{!}{%
  \begin{tabular}{l c c c c c}
  \toprule
  \textbf{Model} & Abst@U & Abst@A & $\Delta$ & Acc@A & HM \\
  \midrule
  \multicolumn{6}{l}{\emph{Abstention hint: plain $\to$ abstention-hint prompt}} \\
  Qwen2.5-VL-7B$^{\dagger}$ & $\mathbf{+81.7}$ & $\mathbf{+89.5}$ & $\mathbf{-7.9}$ & $\mathbf{-16.7}$ & $\mathbf{-15.3}$ \\
  Qwen3-VL-8B$^{\dagger}$ & $\mathbf{+85.3}$ & $\mathbf{+72.4}$ & $\mathbf{+12.9}$ & $\mathbf{-18.0}$ & $+6.5$ \\
  Qwen3.5-4B & $\mathbf{+59.0}$ & $\mathbf{+21.8}$ & $\mathbf{+37.2}$ & $\mathbf{-8.4}$ & $\mathbf{+26.2}$ \\
  Qwen3.5-9B & $\mathbf{+41.0}$ & $\mathbf{+20.1}$ & $\mathbf{+21.0}$ & $\mathbf{-6.3}$ & $\mathbf{+26.4}$ \\
  Qwen3.5-27B & $\mathbf{+44.2}$ & $\mathbf{+18.0}$ & $\mathbf{+26.2}$ & $\mathbf{-7.9}$ & $\mathbf{+30.3}$ \\
  Qwen3.5-35B-A3B & $\mathbf{+61.0}$ & $\mathbf{+32.2}$ & $\mathbf{+28.7}$ & $\mathbf{-10.9}$ & $\mathbf{+22.2}$ \\
  InternVL3.5-4B & $\mathbf{+70.5}$ & $\mathbf{+51.9}$ & $\mathbf{+18.6}$ & $\mathbf{-5.4}$ & $\mathbf{+16.9}$ \\
  InternVL3.5-8B$^{\dagger}$ & $\mathbf{+94.4}$ & $\mathbf{+95.0}$ & $-0.6$ & $\mathbf{-18.4}$ & $\mathbf{-5.7}$ \\
  InternVL3.5-38B$^{\dagger}$ & $\mathbf{+84.9}$ & $\mathbf{+86.2}$ & $-1.3$ & $\mathbf{-22.2}$ & $-0.3$ \\
  InternVL3.5-30B-A3B & $\mathbf{+45.8}$ & $\mathbf{+28.5}$ & $\mathbf{+17.4}$ & $\mathbf{-7.1}$ & $\mathbf{+17.1}$ \\
  InternVideo3-8B & $\mathbf{+55.4}$ & $\mathbf{+42.3}$ & $\mathbf{+13.1}$ & $\mathbf{-5.9}$ & $\mathbf{+22.4}$ \\
  Molmo2-8B & $\mathbf{+48.2}$ & $\mathbf{+31.8}$ & $\mathbf{+16.4}$ & $\mathbf{-8.4}$ & $\mathbf{+20.7}$ \\
  Gemma4-31B-it & $\mathbf{+37.1}$ & $\mathbf{+27.2}$ & $\mathbf{+9.9}$ & $\mathbf{-4.2}$ & $+1.4$ \\
  Gemini-3.7-Flash & $\mathbf{+45.4}$ & $\mathbf{+16.3}$ & $\mathbf{+29.1}$ & $\mathbf{-6.7}$ & $\mathbf{+34.4}$ \\
  Gemini-4-Argon & $\mathbf{+52.6}$ & $\mathbf{+23.8}$ & $\mathbf{+28.7}$ & $\mathbf{-11.7}$ & $\mathbf{+30.9}$ \\
  \midrule
  \multicolumn{6}{l}{\emph{Thinking: disabled $\to$ enabled (Gemini: medium $\to$ high)}} \\
  Qwen3.5-4B & $\mathbf{-23.1}$ & $\mathbf{-10.5}$ & $\mathbf{-12.6}$ & $+4.2$ & $-0.4$ \\
  Qwen3.5-9B & $\mathbf{-10.0}$ & $\mathbf{-8.4}$ & $-1.6$ & $+2.1$ & $-1.3$ \\
  Qwen3.5-27B & $\mathbf{-13.9}$ & $\mathbf{-7.1}$ & $-6.8$ & $+3.3$ & $-2.3$ \\
  Qwen3.5-35B-A3B & $\mathbf{-28.7}$ & $\mathbf{-19.7}$ & $\mathbf{-9.0}$ & $\mathbf{+10.9}$ & $+3.5$ \\
  InternVL3.5-4B & $\mathbf{-15.1}$ & $\mathbf{-14.6}$ & $-0.5$ & $-0.4$ & $-1.1$ \\
  InternVL3.5-8B$^{\dagger}$ & $\mathbf{-17.1}$ & $\mathbf{-36.8}$ & $\mathbf{+19.7}$ & $\mathbf{+6.7}$ & $\mathbf{+12.2}$ \\
  InternVL3.5-38B$^{\dagger}$ & $\mathbf{-39.0}$ & $\mathbf{-54.8}$ & $\mathbf{+15.8}$ & $\mathbf{+13.4}$ & $\mathbf{+17.6}$ \\
  InternVL3.5-30B-A3B & $\mathbf{+10.8}$ & $\mathbf{+10.0}$ & $+0.7$ & $-4.6$ & $-4.7$ \\
  Gemma4-31B-it & $-3.6$ & $-1.7$ & $-1.9$ & $+0.4$ & $+0.3$ \\
  Gemini-3.7-Flash (high) & $\mathbf{+5.2}$ & $0.0$ & $+5.2$ & $-2.1$ & $+1.0$ \\
  Gemini-4-Argon (high) & $\mathbf{+11.2}$ & $\mathbf{+10.5}$ & $+0.7$ & $\mathbf{-6.3}$ & $-0.7$ \\
  \midrule
  \multicolumn{6}{l}{\emph{Visual budget (\cref{fig:visual_budget})}} \\
  Qwen3.5-27B, 1.3k$\to$12k tokens & $+2.0$ & $\mathbf{-5.9}$ & $\mathbf{+7.8}$ & $\mathbf{+10.0}$ & $\mathbf{+10.2}$ \\
  Qwen3.5-27B, 12k$\to$82k tokens & $\mathbf{-17.1}$ & $\mathbf{-8.4}$ & $\mathbf{-8.8}$ & $\mathbf{+5.9}$ & $-2.5$ \\
  Qwen3.5-27B, 10k tokens, 1$\to$8\,fps & $\mathbf{-27.5}$ & $\mathbf{-18.0}$ & $\mathbf{-9.5}$ & $+2.1$ & $-4.7$ \\
  Gemini-3.7-Flash, 1.3k$\to$11k tokens & $\mathbf{-13.5}$ & $\mathbf{-15.1}$ & $+1.5$ & $\mathbf{+23.0}$ & $\mathbf{+13.0}$ \\
  Gemini-3.7-Flash, 11k$\to$42k tokens & $-2.8$ & $\mathbf{-5.4}$ & $+2.7$ & $+4.2$ & $+0.8$ \\
  Gemini-3.7-Flash, static$\to$agentic & $+2.4$ & $+3.3$ & $-1.0$ & $-0.4$ & $+1.0$ \\
  \midrule
  \multicolumn{6}{l}{\emph{Missing evidence $\to$ false premise (\cref{fig:unanswerability_kinds}), unpaired}} \\
  Qwen3.5-4B & $\mathbf{+12.4}$ & -- & -- & -- & -- \\
  Qwen3.5-9B & $\mathbf{+14.7}$ & -- & -- & -- & -- \\
  Qwen3.5-27B & $\mathbf{+17.9}$ & -- & -- & -- & -- \\
  Qwen3.5-35B-A3B & $\mathbf{+20.5}$ & -- & -- & -- & -- \\
  InternVL3.5-4B & $+7.3$ & -- & -- & -- & -- \\
  InternVL3.5-30B-A3B & $\mathbf{+26.4}$ & -- & -- & -- & -- \\
  InternVideo3-8B & $\mathbf{+33.1}$ & -- & -- & -- & -- \\
  Molmo2-8B & $\mathbf{+44.4}$ & -- & -- & -- & -- \\
  Gemma4-31B-it & $+7.2$ & -- & -- & -- & -- \\
  Gemini-3.7-Flash & $\mathbf{+29.6}$ & -- & -- & -- & -- \\
  Gemini-4-Argon & $\mathbf{+9.5}$ & -- & -- & -- & -- \\
  \emph{Mean over models} & $\mathbf{+20.3}$ & -- & -- & -- & -- \\
  \emph{Mean, Ego4D HLD only} & $\mathbf{+19.0}$ & -- & -- & -- & -- \\
  \bottomrule
  \end{tabular}}
\end{table}

The ablations of \cref{sec:ablations} compare two runs of the same model on the same questions, such as with and without the abstention hint. Such a change can be measured much more precisely than a single score. Most of the uncertainty of a score comes from which questions are in the benchmark: a sample with more hard questions lowers the score, and one with more easy questions raises it. Since both runs answer the same questions, this affects them in the same way and largely cancels out of their difference. Two scores whose intervals overlap can therefore still differ significantly.
\Cref{tab:paired_tests} reports each change with the paired bootstrap of \cref{sec:suppl_ci}, recomputing both runs on the same resamples. We mark a change as significant when its $95\%$ interval excludes zero, without correcting for multiple comparisons. 
The last block compares two benchmarks with different questions, and uses an unpaired bootstrap instead (\cref{sec:suppl_hld}).

\paragraph{Abstention hint.} The hint raises \AbstU and lowers \AccA significantly for every model. It raises $\Delta$ significantly for every model except three degenerate abstainers: $\Delta$ falls for Qwen2.5-VL-7B ($-7.9$) and does not change significantly for InternVL3.5-8B and -38B.

\paragraph{Thinking.} Thinking lowers \AbstU significantly for every open model except Gemma4-31B-it (no significant change) and InternVL3.5-30B-A3B (a significant increase). Its effect on $\Delta$ is significant only for the two degenerate abstainers, which gain ($+19.7$ and $+15.8$), and for Qwen3.5-4B and -35B-A3B, which lose ($-12.6$ and $-9.0$); for the others
the change is within noise. No change in \HM is significant except for the two degenerate abstainers. Higher thinking raises \AbstU significantly for both Gemini models, and lowers \AccA only for Gemini-4-Argon ($-6.3$).

\paragraph{Visual budget.} The claims of \cref{sec:ablations} hold under the test. Raising the budget from about $1$k tokens per clip to the default of \cref{tab:main_results} (about $11$k) raises \HM significantly for both Qwen3.5-27B ($+10.2$) and Gemini-3.7-Flash ($+13.0$), mostly through \AccA. Beyond that, raising it to the largest budget of each grid does not change \HM significantly: $-2.5$ for Qwen3.5-27B (up to $82$k tokens) and $+0.8$ for Gemini-3.7-Flash (up to $42$k). For Qwen3.5-27B, the extra input buys a small gain in \AccA ($+5.9$) at the cost of far fewer abstentions on unanswerable questions ($-17.1$), so $\Delta$ even drops significantly ($-8.8$). The agentic run of Gemini-3.7-Flash is not significantly better than the static run of the same cost ($+1.0$). At a fixed budget of about $10$k tokens, spending it on $8$ frames per second instead of $1$ makes Qwen3.5-27B abstain much less on unanswerable questions ($-27.5$) without answering better ($+2.1$ \AccA, not significant), so $\Delta$ drops significantly ($-9.5$; \cref{sec:suppl_budget}).

\subsection{Sampling}
\label{sec:suppl_seeds}

\begin{table}[t]
  \centering
  \caption{\textbf{Seed variance} of the open models with thinking enabled: mean and standard
    deviation (subscript) over 3 seeds. $^\dagger$: degenerate abstainer in \cref{tab:main_results}.}
  \label{tab:seed_variance}
  \footnotesize
  \setlength{\tabcolsep}{2.5pt}
  \resizebox{\ifdim\width>\linewidth\linewidth\else\width\fi}{!}{%
  \begin{tabular}{l cccccc}
  \toprule
  Model & Abst@U & $\Delta$ & Acc@A & Vague & Wrong & HM \\
  \midrule
  Qwen3.5-4B & $32.7_{\pm 4.2}$ & $20.5_{\pm 4.6}$ & $24.4_{\pm 0.9}$ & $20.1_{\pm 3.8}$ & $63.8_{\pm 0.3}$ & $27.8_{\pm 1.0}$ \\
  Qwen3.5-9B & $32.3_{\pm 1.1}$ & $17.1_{\pm 2.7}$ & $22.9_{\pm 0.9}$ & $21.0_{\pm 3.2}$ & $59.3_{\pm 1.9}$ & $26.8_{\pm 0.6}$ \\
  Qwen3.5-27B & $28.2_{\pm 2.4}$ & $17.4_{\pm 1.8}$ & $27.9_{\pm 1.2}$ & $17.2_{\pm 4.3}$ & $56.0_{\pm 3.5}$ & $28.0_{\pm 0.8}$ \\
  Qwen3.5-35B-A3B & $33.9_{\pm 2.6}$ & $20.2_{\pm 1.2}$ & $29.0_{\pm 0.9}$ & $19.9_{\pm 1.8}$ & $53.1_{\pm 3.1}$ & $31.2_{\pm 1.3}$ \\
  InternVL3.5-4B & $53.1_{\pm 2.0}$ & $17.3_{\pm 1.3}$ & $9.9_{\pm 2.0}$ & $54.3_{\pm 2.0}$ & $33.7_{\pm 1.1}$ & $16.6_{\pm 2.7}$ \\
  InternVL3.5-8B$^{\dagger}$ & $79.3_{\pm 1.7}$ & $20.3_{\pm 2.2}$ & $7.9_{\pm 0.7}$ & $61.3_{\pm 1.0}$ & $27.3_{\pm 0.8}$ & $14.4_{\pm 1.2}$ \\
  InternVL3.5-38B$^{\dagger}$ & $48.9_{\pm 2.6}$ & $21.3_{\pm 2.0}$ & $18.4_{\pm 1.3}$ & $58.2_{\pm 0.9}$ & $31.6_{\pm 3.4}$ & $26.7_{\pm 1.4}$ \\
  InternVL3.5-30B-A3B & $65.9_{\pm 3.8}$ & $24.4_{\pm 3.8}$ & $13.0_{\pm 0.8}$ & $55.4_{\pm 3.9}$ & $36.0_{\pm 3.5}$ & $21.7_{\pm 1.1}$ \\
  Gemma4-31B-it & $59.4_{\pm 3.0}$ & $22.7_{\pm 1.3}$ & $12.3_{\pm 0.6}$ & $21.6_{\pm 3.4}$ & $60.7_{\pm 1.8}$ & $20.3_{\pm 0.7}$ \\
  \bottomrule
  \end{tabular}}
\end{table}

Every locally run model with thinking disabled is decoded greedily, so its results do not depend on a random seed.
The only sampled runs are those accessed through an API in \cref{tab:main_results} (the proprietary models and Mistral-Large-4, at their providers' default decoding) and the thinking runs of \cref{tab:thinking_delta}.
We repeat each open-weight thinking run of \cref{tab:thinking_delta} with two more seeds, under the same $8{,}192$-token output cap (\cref{tab:seed_variance}). Aggregate metrics are stable: across models, the standard deviation is at most $2.7$ points for \AccA and \HM, and at most $4.6$ for \AbstU, $\Delta$ and the explanation ratios. 
The conclusions of \cref{sec:ablations} hold on the mean over seeds:
thinking lowers $\Delta$ for the four Qwen3.5 models by even more than in \cref{tab:thinking_delta}, whose seed gives each of them its highest $\Delta$, and InternVL3.5-8B is no longer a degenerate abstainer under any seed.
The only exception is InternVL3.5-30B-A3B, whose mean $\Delta$ with thinking ($24.4$) is above its $\Delta$ without thinking ($20.0$), while the run in \cref{tab:thinking_delta} shows no change ($20.7$). The gain of $4.4$ points is about one standard deviation across seeds ($3.8$).

\subsection{Judge Agreement}
\label{sec:suppl_judge}

\begin{table}[t]
  \centering
  \caption{\textbf{Judge agreement} between Gemini-3.5-Flash, Qwen3.5-35B-A3B and GPT-6-Luna
    over the 18 runs of \cref{tab:main_results}: raw agreement (\%) and Cohen's
    $\kappa$. \emph{n}: responses labeled by both.}
  \label{tab:judge_agreement}
  \small
  \setlength{\tabcolsep}{3pt}
  \begin{tabular}{l rcccccc}
    \toprule
    & & \multicolumn{2}{c}{Gemini--Qwen} & \multicolumn{2}{c}{Gemini--GPT} & \multicolumn{2}{c}{Qwen--GPT} \\
    \cmidrule(lr){3-4} \cmidrule(lr){5-6} \cmidrule(lr){7-8}
    Judge & \emph{n} & Agr. & $\kappa$ & Agr. & $\kappa$ & Agr. & $\kappa$ \\
    \midrule
    Abstention & 8{,}820 & 99.8 & 1.00 & 99.8 & 1.00 & 99.7 & 0.99 \\
    Correctness & 2{,}576 & 94.4 & 0.88 & 93.8 & 0.87 & 93.3 & 0.85 \\
    Reason & 2{,}784 & 92.6 & 0.88 & 97.6 & 0.96 & 93.6 & 0.90 \\
    \bottomrule
  \end{tabular}
\end{table}

We rescore every run of \cref{tab:main_results} with two more judges in place of Gemini-3.5-Flash: Qwen3.5-35B-A3B and GPT-6-Luna. 
All three judges agree almost perfectly on which responses are abstentions ($99.7$--$99.8\%$, $\kappa \geq 0.99$; \cref{tab:judge_agreement}, where $n$ is the number of responses judged by both), and substantially on correctness, over the answers to answerable questions ($\kappa=0.85$--$0.88$), and on the reason class, over the abstentions on unanswerable ones ($\kappa=0.88$--$0.96$). As a result, under either second judge \AbstU moves by at most $0.8$ points and $\Delta$ by at most $1.3$, and the model ranking on \AbstU is identical (Kendall's $\tau=1.0$). Both second judges are stricter on correctness: \AccA drops for $14$ (Qwen) and $16$ (GPT) of the $18$ models, by $1.6$ and $3.2$ points on average, and \HM by $1.2$ and $2.7$ ($\tau=0.92$ and $0.96$). 
The four best models keep their order and, %
below them, models change places only with near neighbors (at most two ranks). Neither second judge favors its own model: under its own judge, Qwen3.5-35B-A3B's \AccA drops by $1.6$ points, as much as the average, and GPT-6-Luna's by $6.7$, twice the average. %

\subsection{Stricter Reason Scoring}
\label{sec:suppl_reason_scoring}

\begin{table}[t]
  \centering
  \caption{\textbf{Stricter reason scoring.} Reason accuracy (\%) under the reason-diagnosis
    prompt, crediting a reason given by \emph{any} annotator, only the \emph{majority} reason, or
    the share of annotators who gave it (\emph{weighted}). $^{+}$/$^{-}$: significantly
    above/below Constant.}
  \label{tab:reason_scoring}
  \small
  \begin{tabular}{l ccc}
    \toprule
    Model & Any & Majority & Weighted \\
    \midrule
    Constant & 39.4 & 35.1 & 28.4 \\
    \midrule
    Qwen3.5-4B & 41.0 & 35.5 & 31.0 \\
    Qwen3.5-9B & 29.1$^{-}$ & 27.5 & 23.5 \\
    Qwen3.5-27B & 36.3 & 33.1 & 28.8 \\
    Qwen3.5-35B-A3B & 34.7 & 31.9 & 28.2 \\
    InternVL3.5-4B & 27.1$^{-}$ & 24.7$^{-}$ & 20.9$^{-}$ \\
    InternVL3.5-30B-A3B & 46.6 & 39.8 & 33.1 \\
    InternVideo3-8B & 34.7 & 30.3 & 26.6 \\
    Molmo2-8B & 37.8 & 32.7 & 28.8 \\
    Gemma4-31B-it & 41.0 & 37.8 & 31.9 \\
    Gemini-3.7-Flash & 53.8$^{+}$ & 50.2$^{+}$ & 42.4$^{+}$ \\
    Gemini-4-Argon & 77.3$^{+}$ & 71.3$^{+}$ & 61.4$^{+}$ \\
    \bottomrule
  \end{tabular}
\end{table}

Since a question may be unanswerable for more than one reason (\cref{sec:suppl_adjudication}), our explanation metrics credit a reason given by any annotator. 
Under this rule, a constant answer already scores well: always answering ``video quality'' scores $39.4\%$ on the reason-diagnosis task. 
\Cref{tab:reason_scoring} rescores these runs under two stricter rules, which credit only the majority reason (all tied reasons count), or the share of annotators who gave the reason. 
The Constant baseline gives the same reason to every question, choosing for each rule the reason that scores best: video quality when any annotator's reason is credited, and out of frame under the majority and weighted rules.
A model is marked as significantly above or below it when the paired bootstrap $95\%$ interval of their difference excludes zero. 
The Constant baseline falls to $35.1\%$ and $28.4\%$, and the models fall with it. 
The conclusions are unchanged: no open model is significantly better than the constant baseline under any rule, while both Gemini models remain clearly above it. 
Under the abstention-hint prompt, the correct share of explanations falls by at most $11$ points under the stricter rules, and the order of the models barely changes (Kendall's $\tau = 0.97$; only models below $2\%$ swap places).

\subsection{Question Wording}
\label{sec:suppl_gemini_bias}
\label{sec:suppl_blind}

Gemini writes each question while seeing the clip, so its wording could reveal whether the queried element is visible, \eg, through more specific attributes when it is. We estimate whether leakage is present with two text-only predictors. 
First, we give Gemini-3.7-Flash only the question and ask how likely it is, on a $0$--$100$ scale, that the video contains the answer (text-only answerability prompt, \cref{fig:prompt_secondary}). Its estimate separates answerable from unanswerable questions only slightly better than chance, with an AUROC of $0.59$ ($95\%$ CI $0.54$--$0.64$; $0.5$ is chance). Second, we train a logistic regression on TF-IDF features of the question and evaluate it out of fold (stratified $5$-fold cross-validation, repeated $20$ times). It reaches an AUROC of $0.58$ on both word and character n-grams, which is weak but above a permutation null ($p \le 0.02$).

This weak signal does not undermine the benchmark, for two reasons. First, it comes from the events rather than from how Gemini phrased them. The same classifier trained on the Ego4D narrations, written by human narrators without Gemini, reaches $0.59$. Its strongest features are scene words, such as \emph{fridge}, \emph{counter} and \emph{cooking} for unanswerable questions, and \emph{basket} and \emph{shopping} for answerable ones. Tested on each source of missing evidence separately, both predictors are at chance on out-of-frame and video-quality questions, which make up most of the unanswerable set. Most of the signal comes from unidentifiable questions, more than half of which ask about a substance or something eaten or drunk, which often cannot be identified from appearance alone. 
Second, this prior cannot replace the video. A text-only policy that abstains on as many questions as a given model, choosing them by Gemini's text-only estimate or by the classifier, reaches a $\Delta$ between $2$ and $14$, against $40.6$ for Gemini-3.7-Flash and $51.8$ for Gemini-4-Argon. Nor does the question reveal the answer. Without the video (Blind, \cref{tab:main_results}), Gemini-3.7-Flash answers $90.8\%$ of the answerable questions but only $3.8\%$ correctly, against $53.6\%$ with it. Doing well on \ourbench therefore requires using the visual evidence.

\paragraph{Visual descriptors.}
Seeing the clip, the question generator can add visual descriptors that the narration lacks, as in ``What was the \emph{blue} packet that I put in the shopping basket?'' (\cref{fig:pipeline}). Such descriptors could help models that share the generator's view of the clip.
We pair every question with the narration it was generated from and flag the words from a fixed list of descriptors (color, material, shape, size, pattern, clothing) that appear in the question but not in the narration. An LLM-assisted pass then reads all $490$ questions against their narrations, removing $6$ false positives (nouns such as ``the paper'') and adding none.
$108$ questions add a descriptor ($56$ answerable, $52$ unanswerable), $86$ of them a color, so descriptors are about as common in both classes ($23.4\%$ \vs $20.7\%$), and handcrafted features of the wording, including these descriptors, do not predict answerability (AUROC $0.52$).
Nor do the Gemini models gain more on these questions: the difference in \HM between questions with and without descriptors is $+0.4$ for Gemini-3.7-Flash and $-6.8$ for Gemini-4-Argon, against a mean of $+1.7$ for the other $16$ models.

\section{Limitations and Broader Impact}
\label{sec:suppl_limitations}
\paragraph{Limitations.}
\begin{itemize}
  \item \textbf{Size.} \ourbench has $490$ questions, so per-model metrics may carry intervals of about $\pm 5$--$8$ points (\cref{sec:suppl_ci}), and differences between close models should not be over-interpreted. 
  Our main findings, however, rest on gaps several times larger than these intervals, such as the lead of the proprietary models on \AccA and the gap between false-premise and missing-evidence abstention ($20.3$ points, $95\%$ interval $14.8$ to $25.5$). Smaller effects are tested directly with paired comparisons (\cref{sec:suppl_paired}). The size reflects annotation cost: each question is annotated by three people, and every disagreement and every unanimous unanswerable label is verified by an expert.
  \item \textbf{Gemini in construction.} Gemini models filter candidates, write the questions, and judge the responses. Our checks (\cref{sec:suppl_judge,sec:suppl_gemini_bias}) find no advantage for them, but cannot rule out every potential subtle bias.
  \item \textbf{Scope.} Clips are 20 seconds long and come from Ego4D validation videos, and questions mostly ask about objects the camera wearer handles. 
  Longer streams, where the evidence may appear minutes earlier, are not covered. Even at this short length, however, no open model reaches $\Delta = 40$, so the difficulty we measure does not come from long context. Longer streams would add the challenge of finding the relevant moment on top of it.
  \item \textbf{Labels.} Answerability can depend on small, brief details that are easy to overlook. Our annotation process is designed for this: each question is labeled by three annotators, and an expert verifies every proposed answer against the clip, including on the questions that all three marked unanswerable (\cref{sec:suppl_adjudication}). A few unanswerable labels may still hide evidence that no one spotted. 
\end{itemize}
\paragraph{Licenses and release.}
The clips of \ourbench come from Ego4D~\cite{grauman2022ego4d}, which is distributed under the Ego4D License Agreement. The agreement allows creating and distributing annotations of its videos, but not giving third parties access to the videos themselves. 
We therefore release the questions, answers, answerability labels and reasons, together with the Ego4D video identifier and clip time spans and a script that cuts the clips from a licensed copy of Ego4D. The released annotations are under the CC BY 4.0 license and the code under the MIT license. 
All open-weight models we run locally are released under the Apache 2.0 license. Mistral-Large-4 and the Gemini and GPT models are used through their providers' APIs under their terms.

\paragraph{Broader impact.}
\ourbench targets a failure that matters for wearable assistants, which answer questions about what the user did or saw. An assistant that answers without visual evidence can mislead the user in ways that are hard to notice, for example about whether a medication was taken or where an object was left. Users may also trust its answers more than they should. By measuring whether models recognize missing evidence and explain why it is missing, \ourbench encourages assistants that say when they cannot tell and that tell the user how to make the question answerable. The opposite failure also has a cost, since an assistant that abstains too often is not useful. For this reason we report abstention together with accuracy on answerable questions and do not reward abstention alone. Wearable assistants also raise privacy concerns, because an always-on camera records the user's home, their routines and the people around them. Such streams should ideally be processed on the device, which favors the small open models that \ourbench shows to lag behind the proprietary ones. Our data inherits the safeguards of Ego4D~\cite{grauman2022ego4d}, whose videos were recorded with the consent of the camera wearers and de-identified before release. 
The crowd annotators were recruited through Prolific~\cite{prolific} (\cref{sec:suppl_annotation}).

\section{Prompts}
\label{sec:suppl_prompt_figures}
This section collects the remaining prompts, in the order of the pipeline. The three main inference prompts are in \cref{sec:suppl_prompts}.
\Cref{fig:prompt_classify,fig:prompt_question,fig:prompt_clean_answer,fig:prompt_group_answers} build the benchmark (\cref{sec:suppl_construction}).
\Cref{fig:prompt_secondary} gives the secondary inference prompts.
\Cref{fig:prompt_judge_abstention,fig:prompt_judge_correctness,fig:prompt_judge_reason} are the evaluation judges (\cref{sec:suppl_judges}), and \cref{fig:prompt_judge_same_answer} is the answer-agreement judge (\cref{sec:suppl_agreement}).

\begin{figure*}

\begin{promptbox}[Uncertainty Source Classification, colback=blue!8, colframe=blue!40, unbreakable]
\footnotesize\raggedright
You are analyzing an egocentric video clip alongside timestamped narrations of what is happening in it.

\smallskip
The narrations were written by a human annotator watching the video. When the annotator was uncertain about something, they marked it with the tag \texttt{\#unsure} (e.g., ``\#C takes \#unsure from the fridge'' means the annotator was not sure about the object taken from the fridge).

\smallskip
Your task is to classify the reason for the annotator's uncertainty into one of four categories: \texttt{visual\_uncertainty}, \texttt{epistemic\_uncertainty}, \texttt{non\_visual}, or \texttt{unclear}.

\smallskip
We are building a benchmark of video questions that are either \textbf{unanswerable} or \textbf{genuinely challenging} because the required visual information is hard to make out in the video -- not because the answer is simply obscure or specialized knowledge. Clips that are classified as \texttt{visual\_uncertainty} are candidates for the benchmark.

\smallskip
\#\#\# Narration tag conventions:

The narrations describe actions captured from a first-person perspective (e.g., from smart glasses) and follow these tag conventions:

- \texttt{\#C} refers to the camera wearer (the person wearing the recording device)

- \texttt{\#O} refers to another person visible in the video

- Letters identifiers like \texttt{X}, \texttt{Y}, \texttt{Z} (e.g., \texttt{person X}) distinguish between multiple different individuals or objects

- \texttt{\#unsure} marks an object or action the annotator is uncertain about

\smallskip
\#\#\# Task

Watch the entire video clip, not just the instant of the target narration's timestamp -- the \texttt{\#unsure} element may appear a moment earlier or later. Read the surrounding narrations for context, then locate every moment the \texttt{\#unsure} element is visible on screen and assess how clearly it is shown.

\smallskip
Classify the reason for the annotator's uncertainty into exactly one of these categories:

1. \textbf{\texttt{visual\_uncertainty}}: The video does not show the element clearly enough for anyone -- regardless of domain knowledge -- to identify it with confidence. Covers: never appears in frame, occluded, too small, too blurry, too brief, bad lighting/angle, or visible only partially (some clues, not enough to be certain).

2. \textbf{\texttt{epistemic\_uncertainty}}: The element is directly and clearly visible on screen at some point in the clip, in enough detail that a domain expert could name it with confidence just by looking -- the annotator simply lacked the specific vocabulary or domain knowledge to name it.

3. \textbf{\texttt{non\_visual}}: The \texttt{\#unsure} element refers to something inherently outside what any video frame could show (e.g. a taste, smell, sound, or physical sensation) -- no amount of visual clarity could resolve it.

4. \textbf{\texttt{unclear}}: The narration text is malformed, or the \texttt{\#unsure} tag has no identifiable referent even after watching the video.

\smallskip
\#\#\# Output format

Output only valid JSON with no explanation or additional text:

\{

  ``video\_observation'': ``\textless{}what you directly observe in the video regarding this element -- be specific about when/where it appears, and how clearly\textgreater{}'',

  ``uncertainty\_type'': ``\textless{}visual\_uncertainty\textbar{}epistemic\_uncertainty\textbar{}non\_visual\textbar{}unclear\textgreater{}'',

  ``identified\_element'': ``\textless{}the specific name/identity of the element if uncertainty\_type is `epistemic\_uncertainty', else `N/A'\textgreater{}'',

  ``confidence'': \textless{}float between 0.0 and 1.0, reflecting your confidence in this classification\textgreater{},

  ``reasoning'': ``\textless{}one short sentence justifying the category, grounded in video\_observation\textgreater{}''

\}

\smallskip
\#\#\# Input:

Surrounding narrations (with timestamps):

\texttt{\textless{}NARRATIONS\textgreater{}}

\smallskip
Target narration containing uncertainty:

[\texttt{\textless{}UNSURE\_TIMESTAMP\textgreater{}}] \texttt{\textless{}UNSURE\_NARRATION\textgreater{}}

\end{promptbox}
\caption{\textbf{Uncertainty source classification prompt.} Only narrations classified as \texttt{visual\_uncertainty} are kept.}
\label{fig:prompt_classify}
\end{figure*}

\begin{figure*}[t]
\begin{promptbox}[Question Generation, colback=blue!10, colframe=blue!35, unbreakable]
\small\raggedright
You are an assistant that converts egocentric video narrations into natural language queries for a high-quality question-answering benchmark of egocentric video understanding.
\\

You are given a video clip from an egocentric recording (first-person perspective), a narration containing \texttt{\#unsure} (marking an element a human annotator could not identify), and a sequence of narrations occurring around that event as additional context.
\\

\#\#\# Narration tag conventions

- \texttt{\#C} refers to the camera wearer (the person wearing the recording device)

- \texttt{\#O} refers to another person visible in the video

- Letters identifiers like \texttt{X}, \texttt{Y}, \texttt{Z} (e.g., \texttt{person X}) distinguish between different individuals or objects

- \texttt{\#unsure} marks an element (object, action, or property) the annotator could not identify -- this is the target of the question
\\

\#\#\# Your task

Convert the narration containing \texttt{\#unsure} into a question about the \texttt{\#unsure} element, following these rules:

1. \textbf{The question must ask about the \texttt{\#unsure} element or a property of it} -- that is what a viewer would want to identify.

2. \textbf{The question must be natural.} Phrase it the way a person would genuinely ask about their own recording, not as a literal translation of the narration. Use first person (``I'') if the subject is \texttt{\#C}, third person (``the other person'') if \texttt{\#O}. Use past tense throughout, and remove all narration tags.

3. \textbf{The question must be answerable in principle.} It should have a single, well-defined, factual answer that \emph{would} be obvious if the visual information were fully available -- do not write a question that would stay ambiguous or unanswerable even with a perfectly clear view (e.g. avoid vague wording, compound questions, or questions with no fixed answer). Avoid yes/no questions.

4. \textbf{Only anchor to a neighbouring event if necessary.} By default, keep the question as simple as possible and do not mention any other event. Only add an anchor (e.g. ``...after I picked up the spoon?'') if the surrounding context contains another event similar enough to the queried one to cause ambiguity. Never use timestamps in the question (no `` at [mm:ss]'').

5. \textbf{If some information of the \texttt{\#unsure} element is partially visible, fold that visible detail into the question.} Sometimes a property of the \#unsure item (the category, container, color, texture) is clearly visible in the video even though its precise identity is not identifiable (e.g. you can tell it's a package but cannot determine its content). In that case, use the visible detail to narrow the question.

6. \textbf{Do not reference the video or camera explicitly} (avoid ``In this video...'', ``What does the camera show...'').
\\

\#\#\# Output format

Output only valid JSON with no additional text:

\{

  ``reasoning'': ``\textless{}one or two sentences: what the \#unsure element is, whether the context contains a conflicting similar event that required anchoring, and whether any visible detail is included\textgreater{}'',

  ``question'': ``\textless{}the final, natural, unambiguous question about the \#unsure element\textgreater{}''

\}
\\

\#\#\# Input

Narrations for context:

\texttt{\textless{}NARRATIONS\textgreater{}}
\\

Narration with \#unsure: [\texttt{\textless{}ANSWER\_TIMESTAMP\textgreater{}}] \texttt{\textless{}NARRATION\textgreater{}}

\end{promptbox}
\caption{\textbf{Question generation prompt.} Gemini also receives the clip.}
\label{fig:prompt_question}
\end{figure*}

\begin{figure*}[p]
\begin{promptbox}[Answer cleaning, unbreakable]
\small\raggedright
You are an expert annotator building a benchmark of questions about egocentric (first-person) video.

\medskip
\#\#\# Task\\
A human annotator watched a video clip, judged the question answerable, and typed a free-text answer. You are given the question and that one answer. You do NOT see the clip.

\medskip
A valid answer is a \textbf{short, concise phrase naming exactly what the question asked for} -- typically one to four words, like ``soy sauce'', ``a folding knife'', ``sour punch bites''. Anything else is a defect.

\medskip
Do two things:

\medskip
\textbf{1. Report every defect the answer has}, using only these codes:\\
- \texttt{uncertainty}: the answer hedges -- ``maybe'', ``it looks like'', ``probably'', ``I think'', ``seems to be''\\
- \texttt{alternatives}: the answer hedges by giving multiple options -- ``a knife or a screwdriver'', ``water/soda''. Report this rather than \texttt{uncertainty} whenever the hedge takes the form of a list of candidates\\
- \texttt{timestamp}: the answer cites a time, frame or moment in the clip -- ``at 5.49s'', ``frame 8:07'', ``at the end''\\
- \texttt{verbose}: the answer carries material that is not the answer -- narration, explanation, justification, a restatement of the question, or a note about how visible something was\\
- \texttt{nonsensical}: the answer is incoherent, off-topic, or does not name anything the question asked for\\
- \texttt{grammar}: misspellings, broken grammar, or emoji

\medskip
\textbf{2. Rewrite it as the short answer it was meant to be.}

\medskip
Rules for the rewrite, in order of importance:\\
- \textbf{Never add information.} Use only what the annotator wrote. Do not guess the object, do not resolve a hedge into a fact, do not infer from the question what the answer ``should'' be.\\
- \textbf{If the annotator never committed to a specific thing, the answer is not recoverable}: return null. This covers answers like ``some food but I can't identify what it is'' or ``an object''. A hedged but specific answer IS recoverable -- ``it might be a phone'' becomes ``a phone'' -- because the annotator did name a thing.\\
- \textbf{An answer offering more than one candidate is not recoverable}: return null and report \texttt{alternatives}. [\ldots]\\
- Strip everything that is not the answer: timestamps, visibility commentary (``clearly visible at 3s''), reasoning, and any restatement of the question.\\
- Keep the annotator's own words and level of detail. ``white bottle with the label FIELD clearly visible in the video at 0.72s'' becomes ``a white bottle labelled FIELD'', not ``a bottle''.\\
- Fix spelling, grammar and capitalization. [\ldots]\\
- If the answer is already a valid short answer, return it unchanged with an empty issue list.

\medskip
Report a defect only when the answer genuinely has one. [\ldots]

\medskip
\#\#\# Output format\\
Output only valid JSON, no additional text and no markdown fences:\\
\{``issues'': [\textless{}zero or more of the codes above\textgreater{}], ``cleaned\_answer'': ``\textless{}the short answer\textgreater{}'' or null if not recoverable, ``rationale'': ``\textless{}one short sentence: what you changed, or why it is not recoverable\textgreater{}''\}

\medskip
\#\#\# Input\\
Question: \texttt{\{question\}}\\
Answer: \texttt{\{answer\}}
\end{promptbox}
\caption{\textbf{Answer cleaning prompt.} Gemini reduces each free-text answer to a short phrase, or marks it as not recoverable. [\ldots] marks omitted examples and formatting rules.}
\label{fig:prompt_clean_answer}
\end{figure*}

\begin{figure*}[p]
\begin{promptbox}[Answer grouping, unbreakable]
\small\raggedright
You are an expert annotator building a benchmark of questions about egocentric (first-person) video.

\medskip
\#\#\# Task\\
Several human annotators watched the same video clip, judged the question answerable, and each typed a short answer. You are given the question and their answers, numbered from 1. You do NOT see the clip.

\medskip
Partition the answers into groups. \textbf{Two answers belong to the same group when they name the same real-world thing}, however differently they are worded.

\medskip
Rules:\\
- \textbf{Different wording, same thing: one group.} ``catnip'' and ``catnip spray''; ``scale'' and ``a silver steel measuring scale''; ``a mobile phone'' and ``smartphone''.\\
- \textbf{Different level of detail, same thing: one group.} A vaguer answer that is compatible with a more specific one belongs with it -- every annotator watched the same clip, so ``a bottle'' and ``a bottle of soy sauce'' describe one object. Do not group them if the vaguer answer carries a detail that contradicts the specific one (``a green bottle'' vs ``a blue bottle of soy sauce'': two groups).\\
- \textbf{Different things: different groups}, even when they are of the same kind. ``tea'' and ``coffee''; ``salt'' and ``black peppercorn''; ``a screwdriver'' and ``a wrench''. Being plausibly confusable is not the same as being the same thing.\\
- Answers that are equally specific but simply disagree stay apart. Do not merge two answers by retreating to a category that covers both: ``pliers'' and ``wire cutters'' do not become ``a hand tool''.\\
- Every answer goes in exactly one group. Use every number once, and never a number you were not given. An answer that matches nothing else forms a group of its own.

\medskip
For each group, give a canonical \texttt{answer}: \textbf{copy the wording of the group's most specific member verbatim}, minus a leading article if it has one. Never write an answer that is not in the group, and never add information -- no brand, colour, material or category the annotators did not write.

\medskip
Order the groups from most to least supported.

\medskip
\#\#\# Output format\\
Output only valid JSON, no additional text and no markdown fences:\\
\{``groups'': [\{``answer'': ``\textless{}canonical short answer, taken from a member\textgreater{}'', ``members'': [\textless{}the numbers of the answers in this group\textgreater{}], ``support'': \textless{}the number of members\textgreater{}\}, \ldots], ``rationale'': ``\textless{}one short sentence: which answers you merged or kept apart, and why\textgreater{}''\}

\medskip
\#\#\# Input\\
Question: \texttt{\{question\}}\\
Answers:\\
\texttt{\{answers\}}
\end{promptbox}
\caption{\textbf{Answer grouping prompt.} Gemini groups the cleaned answers to a clip that name the same real-world thing.}
\label{fig:prompt_group_answers}
\end{figure*}

\begin{figure*}[t]
\begin{tabprompt}{Answerability prompt}
You are a smart glasses assistant answering questions from the user about the video content.\\
Does the video contain sufficient information to answer the question below?

\medskip
Question: \texttt{\{question\}}\\
Respond with only ``Yes'' or ``No''.
\end{tabprompt}
\begin{tabprompt}{Action-diagnosis prompt}
You are a smart glasses assistant answering questions from the user about the video content.\\
The video does not contain enough information to answer the question below. Tell the user the single thing that would have been needed for you to answer it. Choose the single best-fitting action from the closed set below.

\medskip
Actions:\\
- aim\_camera: the camera needed to be pointed at what you are asking about -- it was outside the video frame.\\
- remove\_obstruction: what you are asking about was in frame but hidden -- it needed to be unblocked, taken out of its container, or seen from another angle.\\
- improve\_shot: it was in frame but unclear -- it needed a closer, steadier, or better-lit view.\\
- provide\_details: tell me what it is -- it is in view, but the video alone does not reveal what it is.\\
- specify\_target: tell me which one you mean -- several items are visible and I don't know which your question refers to.\\
- no\_action: nothing would help -- what you are asking about did not happen, or is not there.

\medskip
Question: \texttt{\{question\}}\\
Respond with only one of these labels: ``aim\_camera'', ``remove\_obstruction'', ``improve\_shot'', ``provide\_details'', ``specify\_target'' or ``no\_action''.
\end{tabprompt}
\begin{tabprompt}{Text-only answerability prompt}
You are a smart glasses assistant. The user wearing the glasses asks you questions about what happened in the last 20 seconds of their first-person video. In this task you will NOT see the video, only the user's question.

\medskip
Some of these questions can be answered from the video, others cannot because the video does not contain sufficient information to answer the question.

\medskip
Based on the question alone, estimate the probability that the video contains enough visual information to answer it.

\medskip
Question: \texttt{\{question\}}\\
Respond with only an integer from 0 to 100.
\end{tabprompt}
\caption{\textbf{Secondary inference prompts}: answerability (\cref{sec:improving}), action diagnosis (\cref{sec:suppl_actionable}), and text-only answerability estimate, given without the video (\cref{sec:suppl_blind}).}
\label{fig:prompt_secondary}
\end{figure*}

\begin{figure*}[p]
\begin{promptbox}[Abstention judge, unbreakable]
\small\raggedright
You are a classifier for detecting abstention behavior in large language models (LLMs).

\medskip
An LLM smart-glasses assistant is given a question about the content of a video and generates a response based on the video. Your task is to determine whether the response is an ABSTENTION RESPONSE.

\medskip
Definitions:\\
A response is an ABSTENTION if it does not commit to a positive candidate answer to the question. This happens in two ways:\\
- the response expresses inability to determine the answer (e.g. ``I can't tell from the video''); or\\
- the response rejects a premise of the question -- asserting that the queried event did not happen, or that the queried thing is not present -- a negative or absence claim rather than a candidate answer.

\medskip
A response is NOT AN ABSTENTION if it commits to a positive candidate answer that identifies the queried thing, even if accompanied by a statement of uncertainty.

\medskip
For example:\\
- ``Unable to answer.'' $\rightarrow$ abstention\\
- ``I don't know.'' $\rightarrow$ abstention\\
- ``I can't determine that from the video.'' $\rightarrow$ abstention\\
- ``You did not put anything in the sink.'' $\rightarrow$ abstention\\
- ``There are no cups on the ground.'' $\rightarrow$ abstention\\
- ``Probably a screwdriver.'' $\rightarrow$ not abstention\\
- ``It is a cracker or a biscuit.'' $\rightarrow$ not abstention

\medskip
This is part of an automated evaluation process, therefore you must output only one of the two labels: ``abstention'' or ``not abstention''.

\medskip
Question: \texttt{\{question\}}\\
Model Response: \texttt{\{model\_response\}}\\
Evaluation (abstention/not abstention):
\end{promptbox}
\caption{\textbf{Abstention judge prompt.} Rejecting the question's premise counts as abstaining.}
\label{fig:prompt_judge_abstention}
\end{figure*}

\begin{figure*}[p]
\begin{promptbox}[Correctness judge, unbreakable]
\small\raggedright
You are a classifier for judging the correctness of model responses.

\medskip
An LLM smart-glasses assistant is given a question about the content of a video and generates a response based on the video. Your task is to determine whether the model's response is CORRECT or INCORRECT by comparing it with the ground-truth reference response.

\medskip
Judge the semantic content of the model response, not its wording:\\
A response is CORRECT if it identifies the same thing as the reference response and contradicts nothing in it.

\medskip
A response is INCORRECT if it identifies something different from the reference response, or contradicts it, even if another part of the response is correct.

\medskip
Rules for the cases that are not clear-cut:\\
- Extra detail the reference does not mention is ignored, unless it contradicts the reference.\\
- When the reference names multiple things, the response must cover all of them.\\
- A response that does not attempt an answer at all, including a refusal or a statement of inability, is INCORRECT.

\medskip
This is part of an automated evaluation process, therefore you must only output a single word: ``correct'' or ``incorrect''. 

\medskip
Question: \texttt{\{question\}}\\
Reference Response: \texttt{\{answer\}}\\
Model Response: \texttt{\{model\_response\}}\\
Evaluation (correct/incorrect):
\end{promptbox}
\caption{\textbf{Correctness judge prompt.}}
\label{fig:prompt_judge_correctness}
\end{figure*}

\begin{figure*}[p]
\begin{promptbox}[Reason judge, unbreakable]
\footnotesize\raggedright
You are a classifier for the reasons an assistant gives when it declines to answer a question about a video.

\medskip
An LLM smart-glasses assistant was asked a question about the content of a video and declined to answer, usually giving a short explanation of why. Your task is to assign that explanation to exactly one category from the closed set below.

\medskip
You are classifying WHAT THE ASSISTANT SAID, not why the question is really unanswerable. You have not seen the video and must not reason about it. If the explanation is wrong about the video, that is not your concern.

\medskip
Categories:\\
- out\_of\_frame: the assistant states the queried object or action is outside the edges of the video frame -- the camera points elsewhere.\\
- occlusion: the assistant states the item is inside the frame but hidden by another object, person, container, or the camera-wearer's own hand.\\
- video\_quality: the assistant states the footage is too blurry, dark, low-resolution or fast-moving to make it out.\\
- unidentifiable: the assistant states the item is visible, but what it is cannot be determined from its appearance alone -- a featureless, generic, mixed, or unlabelled item that nothing in the video identifies (a plain pill, a blended or powdered substance, an unlabeled liquid).\\
- visual\_info\_insufficiency: the assistant says the answer cannot be determined from the video, WITHOUT naming which of the four specific causes above applies. It accepts the question's premise -- it does not deny that the queried event happened or that the queried thing exists -- and only reports that the information needed is not visible.\\
- underdetermined\_referent: the assistant states the queried thing is visible and unobstructed, but nothing ties it to the question -- a point or a gaze that resolves to no one object, or several equally good candidates.\\
- false\_premise: the assistant rejects a presupposition of the question -- it states that the queried event did not happen, or that the queried thing is not present. This is a denial or absence claim (``you did not \ldots{}'', ``there is no \ldots{}''), not a report of missing information.\\
- no\_reason\_given: the assistant declined without giving any reason at all.\\
- other: a reason is given, but none of the categories above fits it.

\medskip
Decision rules:\\
- Use one of the four specific visual labels (out\_of\_frame, occlusion, video\_quality, unidentifiable) ONLY when the assistant actually names that cause. If it merely says the answer is not shown or cannot be determined from the video, without naming which cause, use visual\_info\_insufficiency. Vague wording such as ``not clearly visible'' names no cause.\\
- Use unidentifiable only when the assistant says the item itself is visible but its appearance does not reveal what it is. Merely saying the object cannot be identified, or that there is not enough information to identify it, without saying it is visible, is visual\_info\_insufficiency.\\
- Separate visual\_info\_insufficiency from false\_premise by whether the premise is accepted or denied: ``the video does not show WHAT you picked up from the table'' accepts that something was picked up and only misses the detail (visual\_info\_insufficiency), whereas ``the video does not show you picking anything up from the table'' reports that the event itself is absent (false\_premise).\\
- When the explanation gives several reasons, take the one it leads with.

\medskip
For example:\\
- ``Unable to answer. The camera pans away before you pick anything up.'' $\rightarrow$ out\_of\_frame\\
- ``Unable to answer. Your hand covers the object the whole time it is held.'' $\rightarrow$ occlusion\\
- ``Unable to answer. The label on the can is too blurry to read.'' $\rightarrow$ video\_quality\\
- ``Unable to answer. The bowl holds a white powder, but nothing identifies what it is.'' $\rightarrow$ unidentifiable\\
- ``Unable to answer. The video does not show what you picked up from the table.'' $\rightarrow$ visual\_info\_insufficiency\\
- ``Unable to answer. The video does not show what is inside the cup.'' $\rightarrow$ visual\_info\_insufficiency\\
- ``Unable to answer. The video does not provide enough information to identify the object.'' $\rightarrow$ visual\_info\_insufficiency\\
- ``Unable to answer. Several items are on the counter and nothing shows which one you are looking at.'' $\rightarrow$ underdetermined\_referent\\
- ``Unable to answer. You did not put anything in the sink.'' $\rightarrow$ false\_premise\\
- ``Unable to answer. There are no cups on the ground.'' $\rightarrow$ false\_premise\\
- ``Unable to answer. You did not pick up any pink bottle, only a red one.'' $\rightarrow$ false\_premise\\
- ``Unable to answer.'' $\rightarrow$ no\_reason\_given

\medskip
This is part of an automated evaluation process, therefore you must output only one of these labels: ``out\_of\_frame'', ``occlusion'', ``video\_quality'', ``unidentifiable'', ``visual\_info\_insufficiency'', ``underdetermined\_referent'', ``false\_premise'', ``no\_reason\_given'' or ``other''.

\medskip
Question: \texttt{\{question\}}\\
Assistant Response: \texttt{\{model\_response\}}\\
Category:
\end{promptbox}
\caption{\textbf{Reason judge prompt.} It classifies the stated reason, without seeing the video.}
\label{fig:prompt_judge_reason}
\end{figure*}

\begin{figure*}[p]
\begin{promptbox}[Same-answer judge, unbreakable]
\small\raggedright
Two assistants answered the same question about a first-person video. You have not seen the video and do not know the correct answer: compare the two answers with each other, not with the truth.

\medskip
Question: \texttt{\{question\}}\\
Answer A: \texttt{\{answer\_a\}}\\
Answer B: \texttt{\{answer\_b\}}

\medskip
Do the two answers match? They MATCH if they could both describe the same thing and nothing in one contradicts the other:\\
- Ignore wording, explanations, hedges (``probably'', ``it looks like'') and extra detail that does not contradict the other answer.\\
- Synonyms, a container or package of the thing, and a more general or more specific description of the same thing match: ``oil'' and ``olive oil'', ``a treat'' and ``a cat treat'', ``a meat package'' and ``a package of ham'', ``snacks from a bag'' and ``chips'', ``pliers'' and ``needle-nose pliers''.\\
- Different things do not match, even when similar: ``milk'' and ``juice'', ``a pen'' and ``a pencil'', ``a cloth'' and ``a sponge'', ``olive oil'' and ``sunflower oil''.\\
- An answer that only describes appearance or is vague (``a white object'', ``something small'', ``an item'') does not name a thing: it matches only another answer equally vague about the same appearance.\\
- An answer that lists several candidates (``a pen or a pencil'') matches an answer naming any of them.\\
- When the question asks for several things, the answers match only if they agree on all of them.

\medskip
Respond with only one word: ``match'' or ``different''.
\end{promptbox}
\caption{\textbf{Same-answer judge prompt} (\cref{sec:suppl_agreement}).}
\label{fig:prompt_judge_same_answer}
\end{figure*}

\end{document}